%% file: iclr2027_conference.tex
\documentclass{article} 
\usepackage{iclr2027_conference,times}
\usepackage{lipsum} 
\usepackage{kotex}
\usepackage{booktabs}
\usepackage{multirow}
\usepackage{graphicx} 
\usepackage{threeparttable}
\usepackage{bm}
\usepackage{amsmath,amssymb,amsthm}
\usepackage{kotex}       
\usepackage{verbatim}
\usepackage{tabularx}  
\usepackage{array}
\usepackage{wrapfig}
\usepackage{xspace}
\usepackage{arydshln}
\usepackage{paralist}
\usepackage{caption}
\usepackage{longtable}
\usepackage{makecell}
\usepackage{bbm}
\usepackage{tikz}
\definecolor{dqsblue}{HTML}{1F4E79}
\definecolor{qccrgreen}{HTML}{2E7D32}
\definecolor{avrpurple}{HTML}{5B2C91}
\newcommand{\figsec}[4]{%
  \node[inner sep=0pt] at (#1,#2)
    {\hyperref[#4]{\sffamily\bfseries\footnotesize\color{#3}\S\ref*{#4}}};}

\newcommand{\ours}{\textsc{VASIL}\xspace}

\newcolumntype{R}{>{\raggedright\arraybackslash}X}
\newtheorem{proposition}{Proposition}[section]

\theoremstyle{definition}

\theoremstyle{remark}

\input{math_commands.tex}

\usepackage{hyperref}
\usepackage{url}

\title{Zero-Shot Logical Reasoning for Arbitrarily Structured Queries on Knowledge Graphs}

\author{Seheon Kim, Jaejun Lee, Joyce Jiyoung Whang\thanks{corresponding author} \\
KAIST\\
Daejeon, South Korea \\
\texttt{\{jacobpower,jjlee98,jjwhang\}@kaist.ac.kr}
}

\iclrfinalcopy
\AddToHook{cmd/maketitle/after}{\lhead{Preprint}}

\begin{document}

\maketitle

\begin{abstract}
 Real-world complex logical query answering (CLQA) requires reasoning over arbitrarily structured existential first-order (EFO) queries on unseen knowledge graphs (KGs). However, existing methods are often restricted to tree-shaped queries or fixed KGs. Moreover, they often rely on link predictors designed to predict a missing entity for a single triplet, making them suboptimal for queries involving multiple atoms that form complex structures. We propose \ours, the first foundation model for CLQA designed to directly answer EFO queries with arbitrary structures in a zero-shot manner. Given an EFO query on a KG, \ours autoregressively infers probability distributions of the variables while jointly predicting mutually dependent variables. At each step, it labels the entities and relations in the KG based on the atoms involving the variables being resolved and performs message passing over the labeled KG. The resulting representations are used to resolve the variables, yielding predictions conditioned on both the KG and the query. To train \ours across diverse query structures, we construct queries by merging multiple random walks, a procedure that theoretically covers all conjunctive EFO query structures. Because variables are predicted based solely on the structures of the query and the labeled KG, \ours can perform CLQA on KGs containing unseen entities and relations. Experiments on 37 benchmarks show that \ours outperforms baselines in answering queries requiring reasoning beyond simple link prediction, including non-tree-shaped or multi-free-variable queries.
\end{abstract}

\section{Introduction}
\label{intro}

\begin{figure*}[t]
\begin{minipage}[t]{0.46\textwidth}\vspace{0pt}
    \centering
    \includegraphics[width=0.89\textwidth]{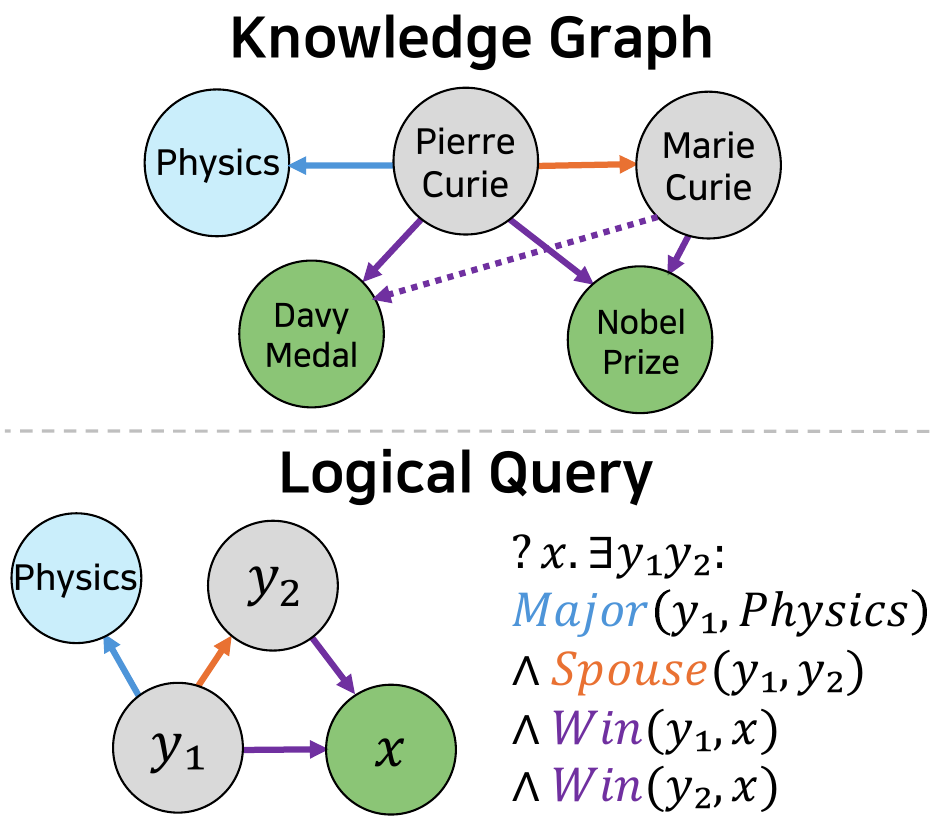}
    \caption{An example of CLQA over a KG $G$. $y_1$ and $y_2$ are existential variables and $x$ is the free variable. The dashed arrow indicates a missing link in $G$. The target answer $x$ can be \textit{Davy Medal} or \textit{Nobel Prize}.}
    \label{fig:intro}
\end{minipage}\hfill
\begin{minipage}[t]{0.52\textwidth}\vspace{0pt}
    \small
    \centering
    \captionof{table}{Comparison between \ours and existing CLQA methods. ``Mult." refers to queries with multiple free variables. ``Ent." and ``Rel." refer to entities and relations unseen during training, respectively.}
    \label{tab:comparison}
    \setlength{\tabcolsep}{2.8pt}
    \begin{tabular}{lccccc}
    \toprule
     & \multicolumn{3}{c}{Query Structure} & \multicolumn{2}{c}{Inductive} \\
    \cmidrule(lr){2-4} \cmidrule(lr){5-6}
    & Tree & Non-Tree & Mult. & Ent. & Rel. \\
    \midrule
    BetaE~\citeyearpar{betae}     & \checkmark & & & & \\
    CQD-Beam~\citeyearpar{cqd}       & \checkmark & & & & \\
    QTO~\citeyearpar{qto}       & \checkmark & & & & \\
    \noalign{\vspace{2.5pt}}
    \cdashline{1-6}[2.5pt/2.5pt]
    \noalign{\vspace{3pt}}
    NPQE~\citeyearpar{npqe}    & \checkmark & & &\checkmark& \\
    SAQE~\citeyearpar{saqe}      & \checkmark & & &\checkmark& \\
    UltraQuery~\citeyearpar{ultraquery} & \checkmark & & &\checkmark&\checkmark \\
    \noalign{\vspace{2.5pt}}
    \cdashline{1-6}[2.5pt/2.5pt]
    \noalign{\vspace{3pt}}
    LMPNN~\citeyearpar{lmpnn}     & \checkmark &\checkmark& & & \\
    FIT~\citeyearpar{fit}       & \checkmark &\checkmark&& & \\
    NS3~\citeyearpar{ns3}       & \checkmark &\checkmark&\checkmark& & \\
    \midrule
    \ours     & \checkmark &\checkmark&\checkmark&\checkmark&\checkmark\\
    \bottomrule
    \end{tabular}
\end{minipage}
\end{figure*}

Knowledge graphs (KGs) organize human knowledge as a set of triplets, each of which is composed of a head entity, a relation, and a tail entity. Complex logical query answering (CLQA) is the task of answering Existential First-Order (EFO) queries over KGs. Figure~\ref{fig:intro} shows an example query, $?x \,.\, \exists y_1y_2\!:\!Major(y_1,\!Physics)\wedge{Spouse}(y_1,\!y_2)\wedge Win(y_1,\!x)\wedge Win(y_2,\!x)$, which asks: Which award was won by a person who majored in physics and their spouse? Since KGs are often incomplete, CLQA requires inferring missing knowledge rather than simply traversing a KG.

Early CLQA approaches~\citep{gqe,q2b,betae} directly learn KG-specific query embeddings by composing learned logical operators, making them transductive and restricted to tree-shaped queries. Query graphs have been proposed to support a broader range of query structures under a transductive setting, including non-tree queries~\citep{lmpnn,fit} and queries with multiple free variables~\citep{ns3}. While other methods utilize inductive link predictors~\citep{npqe, saqe} or foundation models for link prediction to handle unseen entities or relations~\citep{ultraquery}, these methods are confined to tree-shaped queries with a single free variable. Consequently, as shown in Table~\ref{tab:comparison}, no existing CLQA method can answer queries with non-tree structures or multiple free variables over KGs containing unseen entities and relations. Moreover, many existing approaches rely on link predictors as their basic reasoning primitive, decomposing a complex query into multiple link prediction problems. Such decomposition scores individual atoms rather than directly modeling joint dependencies among multiple query variables, so it requires a search over a combinatorial assignment space to reason jointly over mutually dependent variables.

In this paper, we propose \ours (autoregressi\textbf{V}e query \textbf{A}n\textbf{S}wering via query-cond\textbf{I}tioned compositiona\textbf{L} reasoning), the first foundation model trained directly for CLQA and capable of answering EFO queries with arbitrary structures over KGs containing entities and relations unseen during training. To account for variable dependencies in arbitrarily structured queries, \ours resolves variables autoregressively while jointly predicting mutually dependent variables. At each step, our query-conditioned compositional reasoner labels entities and relations in a given KG using the components of relevant atoms. It represents entities and relations as compositions of triplets in the labeled KG, and variables as compositions of atoms in the query graph. These representations are used to predict query-conditioned distributions of the variables being resolved. Rather than training on a fixed set of predefined query structures, we introduce a dynamic query synthesizer that generates queries with diverse structures by merging multiple random walks. Theoretically, the proposed synthesizer can generate any positive conjunctive EFO query with a non-empty answer set on an input KG. Since \ours learns to answer complex logical queries solely from the query and labeled KG structures, it can be seamlessly applied to KGs with unseen entities and relations. Our main contributions are:

\begin{compactitem}
\item We propose \ours, the first CLQA foundation model that can answer EFO queries with arbitrary structures over KGs containing entities and relations unseen during training.
\item By modeling variable distributions conditioned solely on the structures of a query and a labeled KG, \ours can answer queries on unseen KGs without any KG-specific training.
\item We introduce a dynamic query synthesizer that provably generates any possible positive existential conjunctive query, allowing \ours to be trained on diverse query structures.
\item Experiments on 37 datasets show that \ours achieves the best performance on queries requiring reasoning beyond simple link prediction, without any dataset-specific training.
\end{compactitem}


\section{Related Work}
\label{rel_work}

\paragraph{Query Embedding for CLQA}
Query embedding methods compute query representations from learned entity embeddings through relation-specific transformations and logical operations, representing queries as geometric objects~\citep{gqe, q2b, cone, hype} or probability distributions~\citep{betae, gammae}. Because these methods learn parameters tied to specific entities and relations observed during training, they fail to generalize to KGs with unseen entities or relations. Moreover, they target tree-shaped queries with a single free variable and do not directly support more general query structures involving multi-edges, cycles, or multiple free variables.

\paragraph{Query Answering via Iterative Link Prediction}
Some methods answer complex queries by decomposing a query into multiple one-hop link prediction tasks and iteratively applying a link predictor~\citep{qto, gnnqe, npqe, saqe}. For example, CQD~\citep{cqd} uses a link predictor to score individual atoms and aggregates these scores using fuzzy operators. UnRavL \citep{unravl} extends link-predictor-based methods to non-tree queries by unraveling them into tree-shaped approximations, treating each revisit of a variable as an independent variable. To answer queries over KGs with unseen entities and relations, UltraQuery~\citep{ultraquery} iteratively applies Ultra~\citep{ultra}, a foundation model for link prediction. However, a link predictor can only make predictions for individual links and cannot jointly model atoms that share variables. This limits the ability of these methods to directly model dependencies among query variables when answering complex queries with non-tree structures.


\paragraph{CLQA using Query Graphs}
To handle non-tree structures or multiple free variables, some methods represent queries as graphs and use these graphs to infer answers~\citep{lmpnn, clmpt}. MPQE \citep{mpqe} represents a conjunctive query as a query graph, and applies a relational graph convolutional network to propagate information along the query’s relation edges. FIT~\citep{fit} performs fuzzy inference using query graphs to support structures such as multi-edges and cycles, and NS3~\citep{ns3} handles multiple free variables by selecting top-ranked entity candidates for each variable and then ranking their combinations. While these methods can handle complex query structures, they are developed for the transductive setting with fixed sets of entities and relations across training and inference.


\paragraph{Comparison with AnyCQ}
While AnyCQ~\citep{anycq} aims to answer any conjunctive query over any KG, it differs fundamentally from \ours in its inference mechanism and task formulation. First, AnyCQ learns a policy to search for satisfying variable assignments, but evaluating whether those assignments satisfy the query requires atom-level predictions from an external link predictor. In contrast, \ours directly learns to predict variable distributions conditioned on the query and KG, requiring neither an external link predictor nor explicit assignment search. Second, AnyCQ targets Boolean query evaluation, whereas \ours targets CLQA, a ranking task over candidate entities. Applying AnyCQ to CLQA requires a separate search for every candidate entity, which would take multiple GPU-years on a single standard benchmark, e.g., 13.5 GPU-years on FB15k-237-BetaE. This precludes a direct comparison with AnyCQ on CLQA. Despite these differences, we adapt \ours to the query answer classification task proposed by AnyCQ to provide a comparison and show that \ours outperforms AnyCQ (\S~\ref{subsec:qac}).

\section{Problem Definition}
\label{prob}
A KG $G = (\mathcal{V}, \mathcal{R}, \mathcal{E})$ consists of a set of entities $\mathcal{V}$, a set of relations $\mathcal{R}$, and a set of triplets $\mathcal{E} \subseteq \mathcal{V}\!\times \mathcal{R} \times \mathcal{V}$. A model is trained on a training KG $G_{\mathrm{tr}}=(\mathcal{V}_\mathrm{tr}, \mathcal{R}_\mathrm{tr}, \mathcal{E}_\mathrm{tr})$ and answers queries at test time on an inference KG $G_{\mathrm{inf}}=(\mathcal{V}_{\mathrm{inf}}, \mathcal{R}_{\mathrm{inf}}, \mathcal{E}_{\mathrm{inf}})$. The setting is \emph{transductive} if $G_{\mathrm{inf}} = G_{\mathrm{tr}}$, \emph{semi-inductive} if $\mathcal{V}_{\mathrm{inf}}\setminus\mathcal{V}_{\mathrm{tr}} \neq\emptyset$ and $\mathcal{R}_{\mathrm{tr}} = \mathcal{R}_{\mathrm{inf}}$, and \emph{fully-inductive} if $\mathcal{V}_{\mathrm{tr}} \cap \mathcal{V}_{\mathrm{inf}} = \emptyset$ and $\mathcal{R}_{\mathrm{tr}} \cap \mathcal{R}_{\mathrm{inf}} = \emptyset$.


A \emph{term} is either a constant $c \in \mathcal{V}$ or a variable, and an \emph{assignment} $\nu$ maps each term to an entity in $\mathcal{V}$, with constants mapped identically, i.e., $\nu(c) = c$. An \emph{atom} $r(o, o')$ with $r \in \mathcal{R}$ is satisfied under $\nu$ if $(\nu(o), r, \nu(o')) \in \mathcal{E}$. A \emph{literal} is an atom or its negation. An Existential First-Order (EFO) query is a first-order formula constructed from literals using conjunction, disjunction, and existential quantification. An EFO query $q$ with free variables $x_1,\dots,x_k$ and existential variables $y_1,\dots,y_m$ can be expressed in Disjunctive Normal Form (DNF) as:
\begin{equation}
q(x_1, \dots, x_k) = \exists y_1 \cdots \exists y_m . \bigvee_{i} \bigwedge_{j} \lambda_{ij},
\end{equation}
where each $\lambda_{ij}$ is a literal. Its answer set $A(q; G)$ is the set of tuples $(e_1, \dots, e_k) \in \mathcal{V}^k$ for which $q(e_1, \dots, e_k)$ holds on $G$ under some assignment of the existential variables.



\section{Methodology}
\label{metho}
\begin{figure}[t]
    \centering
    \begin{tikzpicture}
      \node[anchor=south west, inner sep=0] (img) at (0,0)
        {\includegraphics[width=1.0\textwidth]{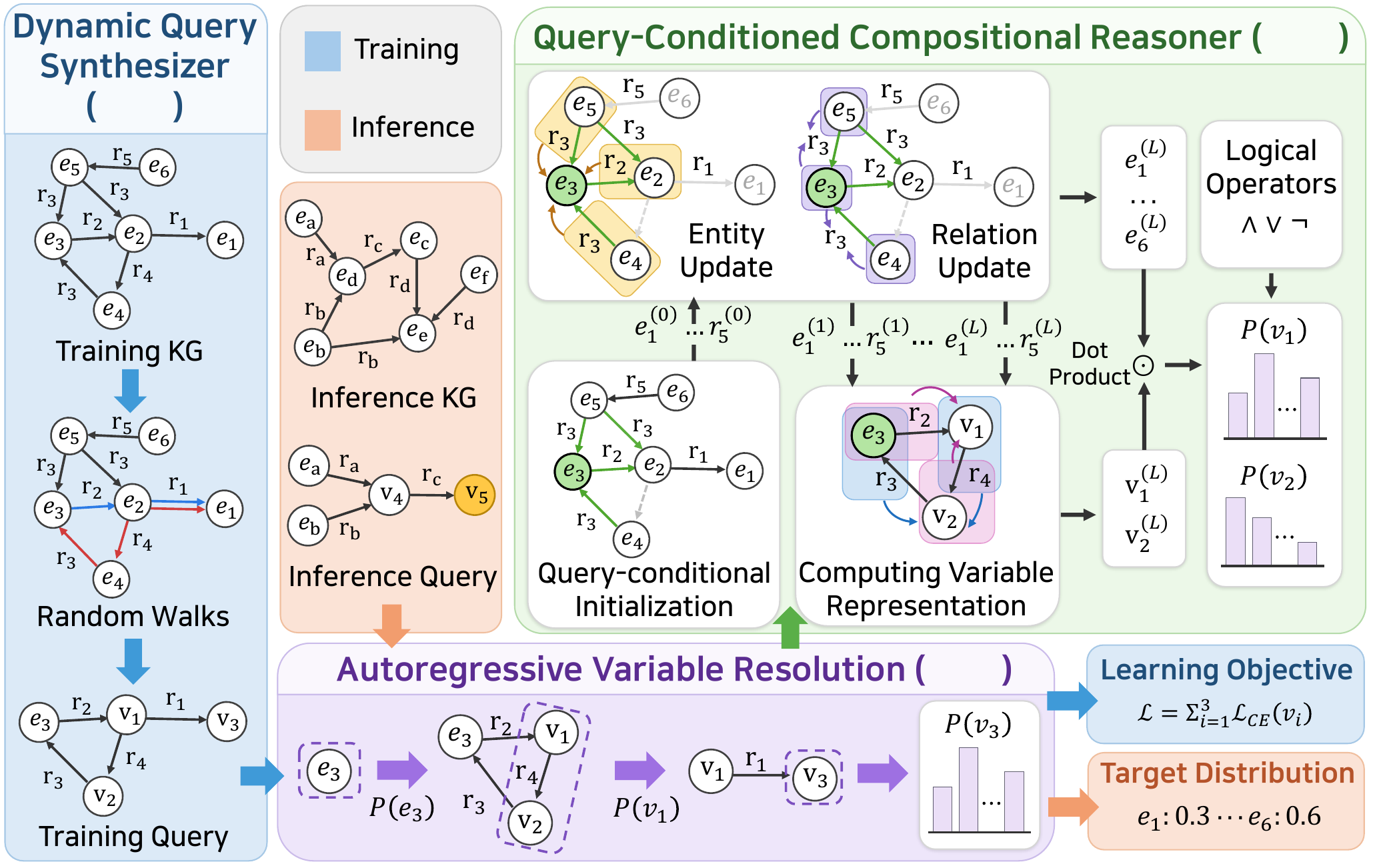}};
      \begin{scope}[x={(img.south east)}, y={(img.north west)}]
        \figsec{0.1}{0.875}{dqsblue}{sec:synthesis}
        \figsec{0.946}{0.956}{qccrgreen}{sec:encoder}
        \figsec{0.702}{0.228}{avrpurple}{sec:autoregressive}
      \end{scope}
    \end{tikzpicture}
    \caption{Overview of \ours. During training, the Dynamic Query Synthesizer generates diverse queries, while a query is provided as input during inference. Variables are resolved autoregressively based on their dependencies. At each step, the Query-Conditioned Compositional Reasoner predicts probability distributions of the variables conditioned on the query and the KG structure.}
    \label{fig:overview}
\end{figure}

Figure~\ref{fig:overview} illustrates the overall framework of \ours. During training, a dynamic query synthesizer merges random walks sampled from a training KG, generating queries with diverse structures without predefined query templates. During inference, queries over an inference KG are provided (\S~\ref{sec:synthesis}). Given an EFO query and a KG, \ours autoregressively resolves the query variables using representations conditioned on both the query and the input KG (\S~\ref{sec:autoregressive}). At each step, \ours predicts a set of variables using a query-conditioned compositional reasoner, which initializes entities and relations from the query-derived labels and updates their representations through message passing over the labeled KG. These conditional representations are used to compute variable representations and predict a probability distribution over entities for each variable (\S~\ref{sec:encoder}). By learning to model the distributions of the variables conditioned on the query and KG structure, \ours can be applied to KGs containing unseen entities and relations. 


\subsection{Dynamic Query Synthesizer}
\label{sec:synthesis}

To train \ours on diverse query structures, we propose a dynamic query synthesizer that generates queries directly from a KG $G$ by merging sampled random walks, without relying on predefined query templates. Each query is constructed from multiple random walks that start from a common seed entity. At each step of a walk, we select an incident triplet and move to the entity at its other end, regardless of the direction of the triplet. The direction and relation of each traversed triplet are preserved when constructing the query. After each step, the walk terminates with probability $\eta$, where $\eta$ is a hyperparameter that controls the expected walk length.

For each occurrence of an entity $e$ in the sampled walks, we independently map it to a query term by (1) retaining $e$ as a constant, or (2) mapping it to a variable, where we either reuse an existing variable assigned to $e$ (if available) or introduce a new variable for $e$. Thus, different occurrences of the same entity may be represented as a constant, a variable, or as distinct variables within the same query, while reusing an existing variable allows multiple atoms to share the same query variable. The mapped walks are then merged to form a query. For each variable, its associated entity provides an answer. Notably, every positive conjunctive EFO query with a non-empty answer set can be generated by this procedure, as formally stated in Proposition~\ref{prop:completeness}.


\begin{proposition}
\label{prop:completeness}
Given a KG $G$, the set of queries obtainable by the Dynamic Query Synthesizer is the class of positive conjunctive EFO queries that have a non-empty answer set on $G$.
\end{proposition}

Intuitively, if a query $q$ has an answer on $G$, there exists an assignment of its variables under which every atom corresponds to a triplet in $G$. Since there exist walks that collectively cover these triplets, $q$ can be generated by the dynamic query synthesizer. In practice, we bound both the number and the length of the sampled walks. Appendix~\ref{app:proof} provides the proof and discusses the coverage under these bounds, while Appendix~\ref{app:queries} shows examples of queries generated by our dynamic query synthesizer.

\paragraph{Training and Inference} During training, a training KG $G_\mathrm{tr}$ is given, and our dynamic query synthesizer generates diverse positive conjunctive queries from $G_\mathrm{tr}$. For each synthesized query, every variable is in turn treated as a free variable, and all valid assignments to that variable, including the associated entity, are used as supervision targets. When predicting a free variable, previously predicted variables are labeled with their predicted distributions. Consequently, a single synthesized query provides supervision not only for its full structure but also for the substructures corresponding to its individual variables. During inference, \ours answers a given query $q$ on a KG $G_\mathrm{inf}$, without using the dynamic query synthesizer. Note that VASIL handles negation and union probabilistically, and thus, it can resolve any EFO queries even when trained only on positive conjunctive queries.




\subsection{Autoregressive Variable Resolution}
\label{sec:autoregressive}

To account for variable dependencies in queries with complex structures, \ours decomposes an EFO query $q$ over a KG $G=(\mathcal{V},\mathcal{R},\mathcal{E})$ into a sequence of subproblems, where the goal of each subproblem is to jointly resolve a group of mutually dependent variables, and solves these subproblems autoregressively. Let $\mathcal{X}_q$ denote the set of free variables in $q$. We represent $q$ as a graph, with terms as nodes and atoms as edges, and define the distance of a variable $v$ to the free variables as $d_q(v)=\min_{u\in\mathcal{X}_q}\operatorname{dist}_q(v,u)$, where $\operatorname{dist}_q(v,u)$ is the shortest path distance between $v$ and $u$ in the query graph. The variables are resolved in decreasing order of $d_q$, such that variables farther from the free variables are resolved first, and their predicted distributions are used when resolving variables closer to the free variables. Consequently, the free variables are resolved in the final step. 

Variables at different distances belong to different subproblems. For variables with the same distance, we regard those connected through atoms as mutually dependent and group each connected component into a subproblem. Different subproblems with the same distance are solved in parallel. For each subproblem, we consider only atoms whose variable terms are either previously resolved or belong to the current subproblem; atoms involving variables assigned to later subproblems are deferred to the subproblems in which those variables are resolved.

\subsection{Query-Conditioned Compositional Reasoner}
\label{sec:encoder}

For each subproblem, the Query-Conditioned Compositional Reasoner (QCCR) predicts the variables in the subproblem by jointly considering all relevant atoms. QCCR labels $G$ using atoms that connect current variables to constants or previously resolved variables, constructing a labeled KG $G_a$ for each atom $a$. QCCR represents entities and relations as compositions of their incident triplets by aggregating messages in $G_a$. Using these atom-conditioned representations, it applies the same message-passing updates over the query graph, representing variables as compositions of their incident atoms. Since mutually dependent variables are connected through their incident atoms, the resulting variable representations reflect their dependencies. Finally, QCCR compares the variable and entity representations for each conditioning atom to obtain atom-conditioned predictions, which are combined across atoms into a query-conditioned distribution for each variable.



\paragraph{Atom-conditioned Labeling}
Consider an atom $a$ that connects a current variable $v$ to a term $o$ through relation $\rho$, where $o$ is a constant or a previously resolved variable. The term $o$ defines a distribution $\pi_a$ over entities, where $\pi_{a}(e)=\mathbbm{1}[e=o]$ if $o$ is a constant and $\pi_{a}(e)$ is the predicted probability of $e$ for $o$ if $o$ is a previously resolved variable. Each entity $e\in\mathcal{V}$ receives the label $w_a(e)={\pi_{a}(e)}/{\max_{e'\in\mathcal V}\pi_{a}(e')}$. Similarly, each relation $r\in\mathcal{R}$ receives the label $w_a(r)=\mathbbm{1}[r=\rho]$. In $G_a$, $\mathbf{e}_{a}^{(l)},\mathbf{r}_{a}^{(l)}\in\mathbb{R}^{D}$ denote the $D$-dimensional representations of an entity $e$ and a relation $r$, respectively, at layer $l\in\{0,\ldots,L\}$. These representations are initialized as:
\begin{equation}
\mathbf{e}_a^{(0)}=\boldsymbol{\theta}_{\mathrm{0}}+w_a(e)\left(\boldsymbol{\theta}_{\mathrm{1}}-\boldsymbol{\theta}_\mathrm{0}\right),\quad
\mathbf{r}_a^{(0)}=\boldsymbol{\theta}'_\mathrm{0}+w_a(r)\left(\boldsymbol{\theta}'_\mathrm{1}-\boldsymbol{\theta}'_\mathrm{0}\right)
\label{eq:init}
\end{equation}
where $\boldsymbol{\theta}_\mathrm{0}, \boldsymbol{\theta}_\mathrm{1}\in\mathbb{R}^{D}$ are learnable vectors for unlabeled and labeled entities, respectively, and $\boldsymbol{\theta}'_\mathrm{0}, \boldsymbol{\theta}'_\mathrm{1}\in\mathbb{R}^{D}$ are learnable vectors for unlabeled and labeled relations, respectively. 
Since our initialization strategy relies only on query-derived labels and the KG-agnostic parameters, $\boldsymbol{\theta}_\mathrm{0}, \boldsymbol{\theta}_\mathrm{1}, \boldsymbol{\theta}'_\mathrm{0}$, and $\boldsymbol{\theta}'_\mathrm{1}$, it can be applied to any KG, including those with unseen entities and relations.


\paragraph{Compositional Representation Update}
Given the labeled KG $G_a$ and initial representations $\mathbf{e}_a^{(0)}$ and $\mathbf{r}_a^{(0)}$, QCCR iteratively updates entity and relation representations by computing and aggregating messages from incident triplets. For each triplet $T=(h,r,t)\in\mathcal{E}$, $h$ receives a message $\mathbf{m}_\mathrm{head}^{}$ computed from $r$ and $t$, $t$ receives a message $\mathbf{m}_\mathrm{tail}$ computed from $h$ and $r$, while $r$ receives messages $\mathbf{m}_{h\rightarrow r}$ and $\mathbf{m}_{t\rightarrow r}$ from $h$ and $t$, respectively:
\begin{equation}
\mathbf{m}_\mathrm{head}^{(l)}=W_\mathrm{head}[{\mathbf t}_a^{(l)};{\mathbf r}_a^{(l)}],
\mathbf{m}_\mathrm{tail}^{(l)}=W_\mathrm{tail}[{\mathbf h}_a^{(l)};{\mathbf r}_a^{(l)}],
\mathbf{m}_{h\rightarrow r}^{(l)}=W_{h\rightarrow r}{\mathbf h}_a^{(l)},
\mathbf{m}_{t\rightarrow r}^{(l)}=W_{t\rightarrow r}{\mathbf t}_a^{(l)},
\label{eq:message}
\end{equation}
where $[;]$ denotes concatenation. The learnable projection matrices $W_\mathrm{head}, W_\mathrm{tail}\in\mathbb{R}^{D\times 2D}$ compute messages from a triplet to its head and tail entities, respectively, while $W_{h\to r}, W_{t\to r}\in\mathbb{R}^{D\times D}$ compute messages from head and tail entities to the relation, respectively. The entity representations are updated by aggregating the messages from their incident triplets using multi-head attention~\citep{attn}, followed by a feed-forward network. Relations are updated analogously by aggregating messages from the head and tail entities, using separate parameters. Since representations are computed using only the initialized representations, the KG structure, and parameters not tied to individual entities or relations, \ours can be applied to any KG.

\paragraph{Variable Representation and Prediction}
Given the atom-conditioned entity and relation representations obtained from $G_a$, QCCR computes variable representations on the query graph using the same message-passing operations and parameters used to update entity representations. Each variable $v$ in the current subproblem is initialized as $\mathbf{v}_{a}^{(0)}=\boldsymbol{\theta}_{\mathrm{0}}$. Consider an atom $b$ that connects a current variable to a term $o$, where $o$ is a constant or a previously resolved variable. We compute the layer-$l$ representation of $o$ conditioned on $a$ as $\mathbf{o}_{a}^{(l)}=\sum_{e\in\mathcal V}\pi_b(e)\mathbf e_a^{(l)}$, where $\pi_b$ is the distribution over entities defined by $o$. The relation in each atom uses its corresponding layer-wise representation from the labeled KG. Using these representations, QCCR compositionally updates the variables in the current subproblem with messages from the atoms. After $L$ layers, we obtain $\mathbf{v}_{a}^{(L)}$, the final representation of $v$ conditioned on $a$. QCCR compares it with each entity representation $\mathbf{e}_a^{(L)}$ to obtain the atom-conditioned probability distribution $p_{v\mid a}=\operatorname{softmax}_{e\in\mathcal{V}}\!\left(\left\langle\mathbf{v}_{a}^{(L)},\mathbf e_a^{(L)}\right\rangle/{\sqrt D}\right)$.


\paragraph{Logical Query Answering}
 For each atom $a$ used for conditioning, QCCR computes a probability distribution conditioned on $a$ and normalizes it. If $q$ contains the negative literal $\neg a$, the normalized prediction is adjusted with temperature $\tau$ and complemented. Let $\mathcal{A}^{+}_{v}$ and $\mathcal{A}^{-}_{v}$ denote the sets of conditioning atoms that appear without or with negation in $q$, respectively. These predictions are combined multiplicatively to obtain the final distribution for each variable $v$:
\begin{equation}
p_v(e) \;\propto\;
\prod_{a \in \mathcal{A}^{+}_{v}} \bar{p}_{v \mid a}(e)
\prod_{a' \in \mathcal{A}^{-}_{v}}
  \Big(1 - \bar{p}_{v \mid a'}(e)^{1/\tau}\Big)^{\beta},
\qquad
\bar{p}_{v \mid a}(e) = \frac{p_{v \mid a}(e)}{\max_{e' \in \mathcal{V}} p_{v \mid a}(e')},
\label{eq:combine}
\end{equation}
where $\tau$ and $\beta$ are hyperparameters that control the sharpness and contribution of the negative literals, respectively. Union is handled by converting the query into DNF, resolving each conjunctive clause independently, and taking the entity-wise maximum over their normalized predictions. For queries with multiple free variables, we obtain a factorized joint distribution by multiplying the predicted distributions of the free variables. 



\section{Experiments}
\label{exper}

We pre-train \ours on FB15k-237~\citep{fb15k-237}, CoDEx-M~\citep{codex-m}, NELL995~\citep{nell}, and WN18RR~\citep{wn18rr}, following the pre-training setup of UltraQuery~\citep{ultraquery}. During pre-training, our dynamic query synthesizer (\S~\ref{sec:synthesis}) generates training queries from these KGs at each epoch. We evaluate a single pre-trained model on 37 benchmarks: 25 evaluate CLQA on tree-shaped queries, 8 evaluate CLQA on queries with diverse structures, and 4 evaluate query answer classification. Rather than following their benchmark-specific inference settings, such as transductive or inductive settings, we evaluate the same pre-trained \ours model across all benchmarks without any benchmark-specific training.


We group CLQA methods into two categories: \emph{per-KG trained}, which are trained separately for each benchmark, and \emph{pre-trained}, which are evaluated in a zero-shot setting after pre-training. The latter category remains relatively underexplored, with UltraQuery as the only existing method. \ours belongs to this category. Following the standard evaluation protocol~\citep{betae}, we use filtered metrics and evaluate only on non-trivial answers that cannot be obtained by simply traversing a KG. The best and second-best performances are \textbf{boldfaced} and \underline{underlined}, respectively. ``-" indicates that a method is not applicable or its results are not publicly available. Unless otherwise stated, baseline results are taken from either the methods' original papers or the corresponding benchmark papers. Dataset statistics and implementation details are in Appendix~\ref{app:dataset} and Appendix~\ref{app:implement}, respectively. Appendix~\ref{app:scale} provides a comparison of training and inference costs with UltraQuery, showing that \ours requires substantially less training time with comparable inference time per query.



\begin{table}[t]
\centering
\caption{Comparison of \ours with baselines on benchmarks for tree-shaped queries across four inference settings. MRR (\%) is reported for all settings except Semi-Inductive, where Hits@10 (\%) is reported.  avg$_\text{p}$ and avg$_\text{n}$ denote performance for queries without and with negation, respectively.}
\label{tb:1}
\resizebox{\textwidth}{!}{%
\begin{tabular}{@{}lcccccccc@{}}
\toprule
&
\multicolumn{2}{c}{Transductive}
&
\multicolumn{2}{c}{Transductive+H}
&
\multicolumn{2}{c}{Semi-Inductive}
&
\multicolumn{2}{c}{Fully-Inductive}
\\
\cmidrule(lr){2-3}
\cmidrule(lr){4-5}
\cmidrule(lr){6-7}
\cmidrule(lr){8-9}
&
avg$_\text{p}$ &
avg$_\text{n}$ &
avg$_\text{p}$ &
avg$_\text{n}$ &
avg$_\text{p}$ &
avg$_\text{n}$ &
avg$_\text{p}$ &
avg$_\text{n}$
\\
\midrule
\multicolumn{9}{@{}l}{\textit{Per-KG trained}} \\
BetaE~\citeyearpar{betae}
& 22.8 & 5.7
& -- & --
& -- & --
& -- & --
\\
CQD-Beam~\citeyearpar{cqd}
& 25.5 & --
& 16.1 & 2.4
& -- & --
& -- & --
\\
CQD-Hybrid~\citeyearpar{realcomplex}
& -- & --
& 15.8 & 2.4
& -- & --
& -- & --
\\

ConE~\citeyearpar{cone}
& 25.3 & 6.2
& 11.2 & 3.4
& -- & --
& -- & --
\\
NPQE~\citeyearpar{npqe}
& -- & --
& -- & --
& 10.0 & --
& -- & --
\\
GNN-QE~\citeyearpar{gnnqe}
& 27.9 & 10.0
& 14.4 & \underline{4.5}
& \underline{46.9} & \textbf{29.7}
& -- & --
\\
QTO~\citeyearpar{qto}
& \underline{33.2} & \underline{14.2}
& 16.1 & \underline{4.5}
& -- & --
& -- & --
\\
LMPNN~\citeyearpar{lmpnn}
& 27.4 & 7.9
& -- & --
& -- & --
& -- & --
\\
CLMPT~\citeyearpar{clmpt}
& 28.5 & 7.4
& \underline{16.3} & 2.8
& -- & --
& -- & --
\\
FIT~\citeyearpar{fit}
& 30.4 & --
& -- & --
& -- & --
& -- & --
\\
SAQE~\citeyearpar{saqe}
& \textbf{34.3} & \textbf{15.1}
& -- & --
& -- & --
& -- & --
\\
\midrule
\multicolumn{9}{@{}l}{\textit{Pre-trained}} \\[1pt]
UltraQuery~\citeyearpar{ultraquery}
& 23.5 & 7.7
& 10.4 & 3.5
& 46.8 & 26.2
& \underline{31.3} & \underline{20.8}
\\
\ours
& 31.8 & 12.9
& \textbf{17.4} & \textbf{5.4}
& \textbf{52.5} & \underline{29.1}
& \textbf{41.4} & \textbf{31.2}
\\
\bottomrule
\end{tabular}%
}
\end{table}

\subsection{Evaluation on Tree-Shaped Queries}
\label{sec:canonical}

We evaluate \ours against 18 baselines on 25 benchmarks with tree-shaped queries: two Transductive~\citep{betae}, three Transductive+H~\citep{realcomplex}, nine Semi-Inductive~\citep{npqe}, and 11 Fully-Inductive~\citep{ultraquery} benchmarks. These categories reflect the original inference settings followed by per-KG-trained methods. Across all categories, we evaluate the same pre-trained \ours without benchmark-specific training. Because most queries in Transductive benchmarks can be reduced to simple link prediction, Transductive+H was proposed to reduce this bias and place greater emphasis on queries that require reasoning over multiple missing links~\citep{realcomplex}. Following standard practice~\citep{ultraquery}, we report MRR (\%) for Transductive, Transductive+H, and Fully-Inductive benchmarks, and Hits@10 (\%) for Semi-Inductive benchmarks. Table~\ref{tb:1} presents representative results for selected strong baselines. Detailed results by query type for all baselines are provided in Tables~\ref{tab:trans-p}--\ref{tab:fully-n} of Appendix~\ref{app:canonic}.


Table~\ref{tb:1} shows that a single pre-trained \ours outperforms all baselines, including per-KG-trained methods, on Transductive+H, Semi-Inductive, and Fully-Inductive benchmarks, while remaining competitive on Transductive benchmarks. Notably, \ours achieves these results with a single pre-trained model. It also consistently outperforms UltraQuery, the only pre-trained baseline, across all four benchmark groups. The leading performance of \ours on Transductive+H further supports its effectiveness on queries requiring reasoning beyond simple link prediction.



\subsection{Evaluation on Diverse Query Structures}
\label{sec:extended}
We evaluate \ours against 15 baselines on eight benchmarks originally designed for transductive CLQA with non-tree query structures or multiple free variables. \ours is evaluated in a zero-shot manner on all eight benchmarks, without benchmark-specific training. The four DAG benchmarks~\citep{dage} evaluate queries with shared intermediate variables and comprise two easier benchmarks (DAG-Easy) and two harder benchmarks (DAG-Hard). Two EFO$_\text{k}$-CQA~\citep{efok} benchmarks cover queries with one or two free variables, including multi-edge and cyclic structures, while two EFO$_3$-Small~\citep{ns3} benchmarks extend evaluation to queries with up to three free variables. Following standard practice~\citep{dage, efok, ns3}, we report Hits@10 (\%) for queries with two or more free variables and MRR (\%) otherwise. We run and evaluate UltraQuery, the only pre-trained baseline, as its results are unavailable. Since UltraQuery is restricted to tree-shaped queries, we decompose each query into all possible simple paths so that every atom is included in at least one path. Table~\ref{tab:main_new} compares \ours and selected competitive baselines. The comparison with all 15 baselines, more detailed results including breakdowns by query type, and details on running UltraQuery are available in Tables~\ref{tab:dag-easy}--\ref{tab:efo3-3} of Appendix~\ref{app:extend}.

Table~\ref{tab:main_new} shows that \ours outperforms all baselines, including per-KG-trained methods and the adapted UltraQuery, across all benchmarks. The only exception is EFO$_3$-Small with two free variables, where it remains competitive with NS3(J), the best-performing baseline. These results show that a single pre-trained \ours can effectively answer queries with diverse structures, including those with shared intermediate variables, cyclic structures, and multiple free variables.

\begin{table}[t]
\caption{Comparison of \ours with baselines on benchmarks for diverse query structures in the transductive setting. $k$ denotes the number of free variables. We report Hits@10 (\%) for $k=2$ and $k=3$, and MRR (\%) otherwise. $^\ddagger$ We use path decomposition to adapt UltraQuery to these datasets.}
  \label{tab:main_new}
  \begin{center}
  \begin{tabular}{@{}l cc cc cc cc@{}}
    \toprule
     & \multicolumn{2}{c}{DAG-Easy}
     & \multicolumn{2}{c}{DAG-Hard}
     & \multicolumn{2}{c}{EFO$_3$-Small}
     & \multicolumn{2}{c}{EFO$_\text{k}$-CQA} \\
    \cmidrule(lr){2-3} \cmidrule(lr){4-5} \cmidrule(lr){6-7} \cmidrule(l){8-9}
     & avg$_\text{p}$ & avg$_\text{n}$ & avg$_\text{p}$ & avg$_\text{n}$ & $k{=}2$ & $k{=}3$
     & $k{=}1$ & $k{=}2$ \\
    \midrule
    \multicolumn{9}{@{}l}{\textit{Per-KG trained}}\\[1pt]
BetaE~\citeyearpar{betae} & 12.0 & 15.9 & 8.3 & 16.3 & 9.9 & 6.8 & 27.2 & 11.7 \\
CQD~\citeyearpar{cqd} & 13.4 & -- & 7.1 & -- & 9.8 & 9.1 & 30.0 & 15.8 \\
ConE~\citeyearpar{cone} & 16.5 & 16.3 & 11.4 & 17.1 & 11.6 & 7.3 & 29.9 & 12.1 \\
Query2Box (DAGE)~\citeyearpar{dage} & \underline{25.5} & -- & 14.6 & -- & -- & -- & -- & -- \\
BetaE (DAGE)~\citeyearpar{dage} & 24.5 & \underline{20.7} & 15.5 & \underline{19.9} & -- & -- & -- & -- \\
ConE (DAGE)~\citeyearpar{dage} & 24.4 & 20.0 & \underline{17.9} & 19.7 & -- & -- & -- & -- \\
FIT~\citeyearpar{fit} & -- & -- & -- & -- & 12.2 & 10.8 & -- & -- \\
NS3(M)~\citeyearpar{ns3} & -- & -- & -- & -- & 12.8 & 13.2 & -- & -- \\
NS3(J)~\citeyearpar{ns3} & -- & -- & -- & -- & \textbf{26.8} & \underline{18.8} & -- & -- \\
    \midrule
    \multicolumn{9}{@{}l}{\textit{Pre-trained}}\\[1pt]
    UltraQuery$^\ddagger$~\citeyearpar{ultraquery}
     & 23.2 & 18.5 & 17.7 & 16.5 & 18.1 & 13.0
     & \underline{31.4} & \underline{18.5} \\
    \ours
     & \textbf{30.4} & \textbf{26.9}
     & \textbf{22.3} & \textbf{27.5}
     & \underline{26.1} & \textbf{20.9}
     & \textbf{39.0} & \textbf{28.3} \\
    \bottomrule
  \end{tabular}
  \end{center}
\end{table}

\subsection{Evaluation on Query Answer Classification}
\label{subsec:qac}
Although \ours is designed for ranking-based CLQA, we additionally evaluate it on Query Answer Classification (QAC). Given a query $q$ and a candidate assignment $\nu$ to its free variables, the goal of QAC is to determine whether $q$ is satisfied under $\nu$. We evaluate \ours against six baselines on four benchmarks~\citep{anycq}: two Small benchmarks containing tree-shaped queries and two Large benchmarks containing k-hub queries. To obtain binary predictions from the entity distributions produced by \ours, we select a threshold using the validation set of each dataset. A candidate entity is classified as \textsc{True} if its probability exceeds this threshold and \textsc{False} otherwise. Since results for UltraQuery are unavailable for the Large benchmarks, we run and evaluate it using path decomposition and a threshold selected on each dataset's validation set. We follow the evaluation protocol~\citep{anycq} and report F1. Table~\ref{tab:qac_avg} shows that \ours achieves the best performance on QAC. Detailed results are provided in Appendix~\ref{app:qac}.

\subsection{Ablation Studies and Qualitative Analysis}
\label{sec:ablation}
\paragraph{Ablation Studies} Table~\ref{tab:ablation} reports ablation results of \ours on NELL-EFO$_3$, which is an EFO$_3$-Small benchmark with diverse query structures and multiple free variables, and Award, which is a Fully-Inductive benchmark with tree-shaped queries. (i) replaces the diverse training queries generated by our dynamic query synthesizer (\S~\ref{sec:synthesis}) with simple 1-hop queries. This substantially reduces performance, highlighting the importance of complex query supervision for handling diverse structures and multiple free variables. (ii) replaces autoregressive variable resolution (\S~\ref{sec:autoregressive}) with simultaneous resolution of all variables, removing the sequential conditioning on earlier predictions. The substantial performance degradation shows the benefit of using previously resolved variables to guide subsequent predictions. (iii) removes atom-conditioned labels by setting $w_a(e)\!=\!w_a(r)\!=\!0$ for all $e\!\in\!\mathcal{V}, r\!\in\!\mathcal{R}$ (Eq.~\ref{eq:init}). This makes the entity and relation representations computed from a given KG independent of the conditioning atom. The resulting performance reduction highlights the importance of incorporating query-specific information into KG representations. (iv) replaces the soft labels of previously predicted variables with hard top-1 labels (Eq.~\ref{eq:init}), retaining only the most likely entity in each variable's labeling. This consistently lowers performance, suggesting that propagating predicted probability distributions is helpful for subsequent predictions. Finally, (v) replaces multi-head attention aggregation with mean pooling (\S~\ref{sec:encoder}), assigning equal weight to all incoming messages. The resulting performance decline supports that adaptive message weighting is beneficial for computing atom-conditioned representations. Overall, these results show that each component of \ours significantly contributes to its CLQA performance.

\begin{table}[t]
\centering
\small
\begin{minipage}[t]{0.47\textwidth}
\centering
\caption{Average F1-scores on the QAC task. $^\ddagger$ We use path decomposition to adapt UltraQuery to Large benchmark.}
\label{tab:qac_avg}
\begin{tabular}{lcc}
\toprule
 & \textbf{Small} & \textbf{Large} \\
\midrule
\textit{Per-KG trained}\\
QTO \citeyearpar{qto}       & 69.3 & --   \\
FIT \citeyearpar{fit}       & 69.6 & --   \\
GNN-QE \citeyearpar{gnnqe}     & 74.9 & --   \\
AnyCQ \citeyearpar{anycq}      & \underline{76.3} & 53.7 \\
\midrule
\textit{Pre-trained}\\
UltraQuery \citeyearpar{ultraquery} & 73.2 & \underline{59.4}$^\ddagger$   \\
\ours      & \textbf{77.4} & \textbf{69.4} \\
\bottomrule
\end{tabular}
\end{minipage}%
\hfill
\begin{minipage}[t]{0.5\textwidth}
\centering
\caption{Ablation studies of \ours on NELL-EFO$_3$ and Award datasets. We report Hits@10 (\%) for NELL-EFO$_3$ and MRR (\%) for Award.}
\label{tab:ablation}
\setlength{\tabcolsep}{2.9pt}
\begin{tabular}{clcccc}
\toprule
& & \multicolumn{2}{c}{NELL-EFO$_3$} & \multicolumn{2}{c}{Award} \\
\cmidrule(lr){3-4} \cmidrule(lr){5-6}
& & $k{=}2$ & $k{=}3$ & $\text{avg}_\text{p}$ & $\text{avg}_\text{n}$ \\
\midrule
(i)   & 1-hop queries only   & 14.8 & 11.7 & 28.1 & 22.1 \\
(ii)  & w/o autoregression   & 22.3 & 16.6 & 25.0 & 9.4  \\
(iii) & w/o labeling         & 17.4 & 11.7 & 23.8 & 16.6 \\
(iv)  & hard top-1 labels    & 31.4 & 26.1 & 30.7 & 21.3 \\
(v)   & mean aggregation     & 28.2 & 21.7 & 29.7 & 20.4 \\
\midrule
\multicolumn{2}{l}{\ours} & \textbf{31.9} & \textbf{27.2} & \textbf{32.6} & \textbf{24.5} \\
\bottomrule
\end{tabular}
\end{minipage}
\end{table}

\begin{table}[t]
\caption{Top-three predictions of \ours for a conjunctive query with two atoms and its two relaxed variants. Ground-truth answers for each query are \textbf{boldfaced}.}
\label{tab:answerset}
\centering
\small
\renewcommand{\arraystretch}{0.9}
\setlength{\tabcolsep}{2.3pt}
\begin{tabular}{llll}
\toprule
\multicolumn{1}{c}{\bf Query} &
\multicolumn{3}{c}{\bf Top-3 predictions} \\
\midrule
$?x:\textit{received}(x,\text{Golden Bear})
\wedge \textit{winner}(\text{L. Delluc Prize},x)$
&
1. \textbf{P. Chéreau} & 2. \textbf{J. Godard} & 3. \textbf{C.Gavras}\\
\midrule
$?x.\exists y_1:
\textit{received}(x,\text{Golden Bear})
\wedge \textit{winner}(y_1,x)$
&
1. \textbf{H. Miyazaki} & 2. \textbf{M. Forman} & 3. \textbf{I. Bergman}\\ 
\midrule
$?x:\textit{received}(x,\text{Golden Bear})$
&
1. \textbf{Grbavica} & 2. \textbf{P. Chéreau} & 3. \textbf{D. Hare}\\
\bottomrule
\end{tabular}
\end{table}

\paragraph{Qualitative Analysis} Table~\ref{tab:answerset} compares the top-three predictions of \ours for a conjunctive query with two atoms and its two relaxed variants. Both variants retain the first atom: one replaces the constant in the second atom with an existential variable, and the other removes the second atom entirely. While the top-three predictions vary across the queries, all predictions are correct. These results suggest that \ours combines information across atoms to rank candidate answers according to the query as a whole, even for queries that share an atom.

We further present a case study on a tree-shaped query and a cyclic query in Table~\ref{tab:case_study}. Both are drawn from ICEWS18+H, which is unseen during the pre-training of \ours. These examples illustrate how \ours answers a query. Starting from the variables farthest from the target free variable, \ours first predicts each intermediate variable as a distribution over entities. In the cyclic query, intermediate variables that belong to the same subproblem are predicted jointly in a single step ($y_1$ and $y_2$ in Step~1). The predicted distributions serve as soft labels for predicting the target variable. Table~\ref{tab:case_study} lists the top-3 predicted entities for each intermediate variable and the target free variable, with predicted probabilities shown in parentheses. In both examples, the top three predictions are all ground-truth entities. The intermediate distributions retain multiple valid entities and are passed to the next prediction step as soft labels. These examples illustrate how \ours resolves variables sequentially to answer queries, jointly predicting mutually dependent ones as in the cyclic query.

\begin{table*}[t]
\centering
\small
\caption{Top-3 predictions of \ours for each variable on (a) a Tree-shaped Query and (b) a Cyclic Query from ICEWS18+H. Predicted probabilities are shown in parentheses. Correct entities for each variable are \textbf{boldfaced}.}
\label{tab:case_study}

\textbf{(a) Tree-shaped Query}\\[3pt]
$\begin{aligned}
?x.\exists y_1:\;
  & \textit{Express intent to cooperate}(y_1,\text{Uzbekistan}) \\
  \wedge\; & \textit{Consult}(x,y_1) \wedge \textit{Consult}(x,\text{Li Keqiang})
\end{aligned}$
\\[4pt]
\begin{tabular}{c l l}
\toprule
Rank & $y_1$ (Step 1) & $x$ (Step 2) \\
\midrule
1 & \textbf{Afghanistan} (0.214) & \textbf{Vladimir Putin} (0.275) \\
2 & \textbf{Kyrgyzstan} (0.200)  & \textbf{Nursultan Nazarbayev} (0.245) \\
3 & \textbf{Kazakhstan} (0.190)  & \textbf{Representatives (South Korea)} (0.142) \\
\bottomrule
\end{tabular}

\vspace{10pt}

\textbf{(b) Cyclic Query}\\[3pt]
$\begin{aligned}
?x.\exists y_1,y_2:\;
  & \textit{Consult}(\text{Brett McGurk},y_1) \wedge \textit{Demonstrate or rally}(\text{Protester (UK)},y_2) \\
  \wedge\; & \textit{Express intent to meet or negotiate}(y_1,y_2) \\
  \wedge\; & \textit{Express intent to cooperate}(y_1,x) \wedge \textit{Make statement}(x,y_2)
\end{aligned}$
\\[4pt]
\begin{tabular}{c l l l}
\toprule
Rank & $y_1$ (Step 1) & $y_2$ (Step 1) & $x$ (Step 2) \\
\midrule
1 & \textbf{Mohammed bin Salman} (0.385)          & \textbf{United Kingdom} (0.234) & \textbf{Emmanuel Macron} (0.288) \\
2 & \textbf{Royal Admin.} (0.318) & \textbf{Donald Trump} (0.214)   & \textbf{Boris Johnson} (0.199) \\
3 & \textbf{Jens Stoltenberg} (0.229)             & \textbf{Theresa May} (0.171)    & \textbf{Donald Trump} (0.160) \\
\bottomrule
\end{tabular}
\end{table*}

\section{Conclusion and Future Work}
\label{conclusion}
We present \ours, a foundation model for zero-shot CLQA over EFO queries with arbitrary structures on unseen KGs. We propose autoregressive variable resolution and a query-conditioned compositional reasoner to model variable dependencies and reason compositionally across atoms, alongside a dynamic query synthesizer for self-supervised CLQA training without predefined query templates. Experiments on 37 benchmarks show that a single pre-trained \ours achieves state-of-the-art performance on answering queries requiring reasoning beyond simple link prediction, including non-tree-shaped queries and queries with multiple free variables. These findings highlight the benefits of designing and training models directly for CLQA, rather than relying on link predictors. We plan to integrate \ours into diverse AI systems that require multi-hop relational reasoning and complex logical inference over KGs, such as knowledge-grounded QA and task-oriented dialogue systems. We also plan to develop a principled approach to modeling whether a query has any valid answers, enabling explicit predictions for queries with empty answer sets.

\subsection*{AI use statement}
In this work, we used generative AI tools for minor assistance with \textit{implementing methods} and for \textit{grammar corrections to improve writing}. We have not used generative AI tools for \textit{assist with translation}, \textit{interpret results}, \textit{assist in the writing of proofs}, \textit{help develop theoretical models or conceptual frameworks}, \textit{formulate mathematical claims}, \textit{provide critical ingredients for proving mathematical claims}, \textit{propose or refine hypotheses}, \textit{design or provide feedback on research methodology or experiments}, \textit{support qualitative} and \textit{thematic data analysis}. \textit{Generating synthetic data sets}, \textit{cleaning and reformatting dataset} are not applicable to this work. We have reviewed all AI-assisted work. We checked every AI-generated content ourselves. We take responsibility for the final content of this work, including text, claims or artifacts produced with the aid of generative AI.

\subsection*{Ethics statement}
This work studies CLQA using established KG benchmarks. Potential ethical concerns include biases in the underlying KGs that may affect model predictions. In applications involving personal or sensitive information, inferring unobserved relationships may also raise privacy concerns. Such applications should include appropriate validation of predicted answers and safeguards for sensitive information.

\subsection*{Reproducibility statement}
We describe the proposed model and training procedure in Section~\ref{metho}. The proof of Proposition~\ref{prop:completeness} is provided in Appendix~\ref{app:proof}. The experimental setup and implementation details are provided in Section~\ref{exper} and Appendix~\ref{app:implement}, respectively.



\bibliography{iclr2027_conference}
\bibliographystyle{iclr2027_conference}

\clearpage

\appendix
\section{Expressiveness of the Dynamic Query Synthesizer}
\label{app:proof}

We prove the expressiveness result in Proposition~\ref{prop:completeness} by allowing the number and length of random walks to be arbitrarily large but finite.

\paragraph{Notation and Background.}
Let $G=(\mathcal V,\mathcal R,\mathcal E)$ be a finite KG with
$\mathcal V\neq\emptyset$. We consider positive conjunctive EFO queries of the form

$$
q(\mathbf x)
=
\exists \mathbf y.\, C,
\qquad
C=\bigwedge_j r_j(o_j,o'_j),
$$

where $\mathbf x$ is a tuple of distinct free variables.
All variables range over $\mathcal V$, and terms are either variables or
constants $c\in\mathcal V$. For every assignment $\nu$, constants are
interpreted by $\nu(c)=c$.

A conjunction $C$ is \emph{satisfiable over $G$} if there exists an
assignment $\nu$ of its variables to entities in $\mathcal V$ such that
$(\nu(o),r,\nu(o'))\in\mathcal E$
for every atom $r(o,o')$ in $C$.

We assume that two conjunctions are equivalent if they differ only by variable renaming or the presence of duplicate atoms. Since each connected component of a disconnected conjunction can be treated as a separate query, we focus on conjunctions with connected query graphs, where the query graph has one node for each term and one directed, relation-labeled edge for each atom, with edge directions ignored when determining connectivity.

\paragraph{Random-walk-based Synthesis.}
Fix integers \(n,L\ge1\) and a stopping probability
\(\eta\in(0,1)\). During synthesis, we maintain an assignment \(\nu\) for the generated
variables and, for each \(e\in\mathcal V\),
\[
M(e)
=
\{o:\text{$o$ is a generated variable and }\nu(o)=e\}.
\]

\begin{enumerate}\itemsep0pt
\item
Choose a seed entity $e\in\mathcal V$ in $G$ and represent it either by the
constant $e$ or by a fresh variable $o$ with $\nu(o)=e$.
If a fresh variable is introduced, add it to $M(e)$.

\item
Run $n$ walks from the seed entity, each of length at most $L$.
After each step, terminate the walk with probability $\eta$, upon
reaching the length bound, or if the current entity has no incident KG
triplet. Otherwise, select an incident triplet and traverse it in either
direction to an entity $e'$. Represent this occurrence of $e'$ by the constant $e'$, by a fresh
variable $o'$ with $\nu(o')=e'$, or by an existing variable $o''\in M(e')$ if $M(e')\neq\emptyset$. Any fresh variable is added to
$M(e')$. Record the corresponding atom using the original relation
label and direction of the traversed KG triplet, and continue the walk
from $e'$.

\item
Return the conjunction of all recorded atoms.
\end{enumerate}

Thus, repeated occurrences of an entity may be represented by its
constant, by distinct variables, or by a shared variable. We now characterize the queries obtainable by this procedure as $n$ and $L$ range over all positive integers.

\textbf{Proposition~\ref{prop:completeness}}
Given a KG $G$, the set of queries obtainable by the Dynamic Query
Synthesizer is the class of positive conjunctive EFO queries that have
a non-empty answer set on $G$.

\begin{proof}
First, every synthesized query is a positive conjunctive EFO query.
Its query graph is connected, since all walks start from the same seed
entity and each recorded atom joins the current term to its destination.
Moreover, every recorded atom corresponds to a KG triplet between the
entities assigned to its terms. Hence the assignment $\nu$, with
$\nu(c)=c$ for constants, satisfies the generated conjunction, so its
answer set on $G$ is non-empty.

Conversely, let

$$
q(\mathbf x)=\exists\mathbf y.\,C
$$

be a positive conjunctive EFO query with a non-empty answer set on $G$,
and let $\nu^\star$ be an assignment satisfying $C$.
By assumption, the query graph of $C$ is finite and connected.
Choose any term $z$ as a root. Then finitely many walks starting from
$z$ can collectively traverse every atom of $C$; let $n$ be their number
and $L$ their maximum length.

Choose the seed entity $\nu^\star(z)$ and replay these walks through the
entities assigned by $\nu^\star$. Represent each constant by itself.
For each variable $o$ of $C$, choose a fresh generated variable on its
first occurrence, assign it to $\nu^\star(o)$, and reuse the same
generated variable on subsequent occurrences. Thus, distinct query
variables remain distinct even when $\nu^\star$ maps them to the same
entity, while repeated occurrences of the same variable are represented
consistently.

Since $\nu^\star$ satisfies every atom of $C$, each prescribed traversal
corresponds to an available KG triplet. Recording its original relation
and direction therefore reproduces the corresponding atom of $C$.
Hence the generated conjunction is $C$ up to repeated atoms and
consistent variable renaming.

Finally, designate the generated variables corresponding to $\mathbf x$
as free and existentially quantify the remaining variables. Only
finitely many prescribed traversal, representation, and stopping choices
are required. Thus $q$ is obtainable by the synthesizer for some finite
$n$ and $L$.
\end{proof}

\paragraph{Union and Negation.}
Union queries can be constructed by disjoining independently synthesized
positive conjunctive EFO queries with the same free variables, while
keeping their existential variables distinct. Under this construction,
each constituent conjunctive query is required to have a non-empty answer
set on $G$. Negated queries can be
constructed by negating recorded positive atoms. However, the assignment
used during generation need not satisfy the resulting query, which may
therefore have an empty answer set.

\paragraph{Training Configuration.}
Proposition~\ref{prop:completeness} allows any finite walk length and number of walks.
In practice, however, we limit the walk length and the number of walks
to keep query generation and training computationally tractable. \ours uses at most four random walks, each of length at most four, with $\eta=0.5$ to generate a single
connected conjunction containing exactly one constant.
 To ensure that each generated query contains
exactly one constant, once the first constant has been introduced,
all subsequent terms are represented by variables. This single-constant constraint focuses training on minimally
grounded queries, which constitute the most challenging setting
for query answering. Every variable is in turn treated as a free variable, and all valid assignments to that variable, including the associated entity, are used as supervision targets.

\section{Qualitative Examples of the Synthesized Queries}
\label{app:queries}

Table~\ref{tab:query-shape-examples} presents six example queries generated by the dynamic query synthesizer (\S~\ref{sec:synthesis}) from CoDEx-M~\citep{codex-m}, one of the pre-training KGs used by \ours.

The first three queries are tree-shaped. In the 3-way intersection, constraints from three constants converge directly at $x$. In the intersection-then-1-hop query, the constraints from two constants meet at an existential variable $y_1$, which connects to the answer variable $x$ via a single edge. The 3-hop chain connects $x$ to a single constant through three edges and two existential variables, $y_1$ and $y_2$.

The remaining three queries contain cycles. The multi-edge query links $x$ to a single constant through two distinct relations, forming the smallest cyclic structure considered here. The 3-node cycle forms a triangle among $x$, an existential variable $y_1$, and a constant. The 4-node cycle connects both $x$ and a constant to two shared existential variables, $y_1$ and $y_2$, forming a four-node cycle.

The six queries in Table~\ref{tab:query-shape-examples} illustrate some of the query structures the synthesizer can produce, rather than exhaustively covering its output space. The synthesizer constructs each query graph on the fly by merging multiple random walks, without relying on predefined query templates. This process allows both tree-shaped and cyclic structures to emerge within the same generation framework.

\begin{table*}[t]
\caption{
Example queries generated by Dynamic Query Synthesizer
}
\centering
\small
\renewcommand{\arraystretch}{1.15}
\setlength{\tabcolsep}{4pt}

\begin{tabular}{@{}
p{0.27\textwidth}
p{0.38\textwidth}
p{0.28\textwidth}
@{}}

\toprule
\textbf{Query Shape}
&
\textbf{FOL Query}
&
\textbf{Natural-Language Question}
\\
\midrule

\textbf{3-way intersection}
&
\(?x:{castMember}(\text{Blade Runner},x)\)\newline
\(\wedge{castMember}(\text{Stripes},x)\)\newline
\(\wedge{occupation}(x,\text{film actor})\)
&
Which film actor appeared in both Blade Runner and Stripes?
\\
\midrule

\textbf{Intersection-then-1-hop}
&
\(?x.\exists y_1:{castMember}(y_1,x)\)\newline
\(\wedge{castMember}(y_1,\text{Gary Oldman})\)\newline
\(\wedge{genre}(y_1,\text{action film})\)
&
Who appeared in an action film alongside Gary Oldman?
\\
\midrule

\raggedright\textbf{3-hop chain}
&
\(?x.\exists y_1 y_2:{spouse}(y_1,x)\)\newline
\(\wedge{castMember}(y_2,y_1)\)\newline
\(\wedge{genre}(y_2,\text{mystery film})\)
&
Who is married to someone who appeared in a mystery film?
\\
\midrule

\raggedright\textbf{Multi-edge}
&
\(?x:{director}(x,\text{Sylvester Stallone})\)\newline
\(\wedge{castMember}(x,\text{Sylvester Stallone})\)
&
Which film did Sylvester Stallone both direct and appear in?
\\
\midrule

\raggedright\textbf{3-node cycle}
&
\(?x.\exists y_1:{occupation}(x,\text{screenwriter})\)\newline
\(\wedge{spouse}(y_1,x)\)\newline
\(\wedge{occupation}(y_1,\text{screenwriter})\)
&
Which screenwriter is married to another screenwriter?
\\
\midrule

\raggedright\textbf{4-node cycle}
&
\(?x.\exists y_1 y_2:{influencedBy}(y_1,x)\)\newline
\(\wedge{influencedBy}(y_2,x)\)\newline
\(\wedge{influencedBy}(y_1,\text{E. Hemingway})\)\newline
\(\wedge{influencedBy}(y_2,\text{E. Hemingway})\)
&
Who influenced two people who were also influenced by Ernest Hemingway?
\\

\bottomrule
\end{tabular}
\label{tab:query-shape-examples}
\end{table*}

\section{Dataset Details}
\label{app:dataset}
Our evaluation spans 37 benchmarks across two tasks: 33 for CLQA, including 25 with tree-shaped queries and eight with diverse query structures, and four for QAC~\citep{anycq}. The tree-shaped benchmarks comprise two Transductive~\citep{betae}, three Transductive+H~\citep{realcomplex}, nine Semi-Inductive~\citep{npqe}, and 11 Fully-Inductive benchmarks~\citep{ultraquery}. The eight benchmarks with diverse query structures comprise four DAG benchmarks~\citep{dage}, two EFO$_\text{k}$-CQA benchmarks~\citep{efok}, and two EFO$_3$-Small benchmarks~\citep{ns3}. We exclude FB15k-based benchmarks because of known inverse-relation leakage~\citep{fb15k-237}. For reference, we also report statistics for the training queries associated with these benchmarks, although none of these queries are used to train \ours. Each query structure is named using abbreviations: ``p'' for multi-hop path (projection), ``i'' for intersection, ``n'' for negation, and ``u'' for union.

\subsection{Statistics of Training and Inference KGs}
Table~\ref{tab:prekg} summarizes statistics for the pre-training KGs, while Table~\ref{tab:transkg} summarizes the statistics of the KGs used in the Transductive benchmark and the additional benchmarks listed in its caption. Train, Valid, and Test denote the triplet counts in the corresponding splits. Tables~\ref{tab:semikg} and~\ref{tab:fullykg} summarize the statistics
of the KGs used in the Semi-Inductive and Fully-Inductive benchmarks, respectively. Validation KG and Test KG denote the inference KGs used during validation and testing.

\begin{table*}[t]
\centering
\small
\setlength{\tabcolsep}{5pt}
\caption{Statistics of the pre-training KGs. Train, Valid, and Test denote the triplet counts in the corresponding splits.
}
\label{tab:prekg}
\begin{tabular}{@{}lrrrrr@{}}
\toprule
KG & Entities & Relations & Train & Valid & Test \\
\midrule
FB15k-237 & 14,505 & 237 & 272,115 & 17,526 & 20,438 \\
NELL995   & 63,361 & 200 & 114,213 & 14,324 & 14,267 \\
CoDEx-M   & 17,050 &  51 & 185,584 & 10,310 & 10,311 \\
WN18RR    & 40,943 &  11 &  86,835 &  3,034 &  3,134 \\
\bottomrule
\end{tabular}
\end{table*}

\begin{table*}[t]
\centering
\small
\setlength{\tabcolsep}{5pt}
\caption{Statistics of the KGs used in the Transductive, Transductive+H, DAG, EFO$_\text{k}$-CQA, EFO$_3$-Small, and QAC benchmarks. Train, Valid, and Test denote the triplet counts in the corresponding splits. ICEWS18 is used only for the Transductive+H benchmark.
}
\label{tab:transkg}
\begin{tabular}{@{}lrrrrr@{}}
\toprule
KG & Entities & Relations & Train & Valid & Test \\
\midrule
FB15k-237 & 14,505 & 237 & 272,115 & 17,526 & 20,438 \\
NELL995   & 63,361 & 200 & 114,213 & 14,324 & 14,267 \\
ICEWS18   & 20,840 & 250 & 213,304 & 25,048 & 24,689 \\
\bottomrule
\end{tabular}
\end{table*}

\begin{table*}
\centering
\small
\caption{Statistics of the KGs used for the Semi-Inductive benchmark~\citep{npqe}. \textit{Valid} and \textit{Test} denote the number of missing triplets held out from the corresponding inference graph.}
\label{tab:semikg}
\begin{tabular}{cccccccccc}
\toprule
\multirow{2}{*}{} & \multirow{2}{*}{Relations} & \multicolumn{2}{c}{Training KG} & \multicolumn{3}{c}{Validation KG} & \multicolumn{3}{c}{Test KG} \\
\cmidrule(lr){3-4} \cmidrule(lr){5-7} \cmidrule(lr){8-10}
& & Entities & Triplets & Entities & Triplets & Valid & Entities & Triplets & Test \\
\midrule
106\% & 233 & 13,091 & 246,713 & 13,801 & 275,668 &  5,110 & 13,802 & 269,448 &  4,012 \\
113\% & 234 & 11,601 & 200,839 & 13,022 & 245,759 &  7,925 & 13,021 & 243,034 &  7,447 \\
121\% & 233 & 10,184 & 149,440 & 12,314 & 206,777 & 10,116 & 12,314 & 215,446 & 11,645 \\
133\% & 233 &  8,634 & 114,365 & 11,468 & 186,631 & 12,739 & 11,471 & 183,905 & 12,265 \\
150\% & 231 &  7,232 &  81,342 & 10,783 & 155,731 & 13,118 & 10,782 & 165,676 & 14,878 \\
175\% & 218 &  5,560 &  51,261 &  9,801 & 132,706 & 14,346 &  9,781 & 133,247 & 14,446 \\
217\% & 223 &  4,134 &  26,228 &  9,062 & 113,642 & 15,405 &  9,058 & 106,193 & 14,089 \\
300\% & 206 &  2,650 &  12,220 &  8,252 &  89,340 & 13,568 &  8,266 &  93,578 & 14,329 \\
550\% & 156 &  1,084 &   2,633 &  7,247 &  68,279 & 11,491 &  7,275 &  66,762 & 11,252 \\
\bottomrule
\end{tabular}
\end{table*}

\begin{table*}[t]
\centering
\small
\setlength{\tabcolsep}{3.5pt}
\caption{Statistics of the KGs used for the Fully-Inductive benchmark~\citep{ultraquery}. \textit{Valid} and \textit{Test} denote the number of missing triplets held out from the corresponding inference graph.
}
\label{tab:fullykg}
\begin{tabular}{lccccccccccc}
\toprule
\multirow{2}{*}{} & \multicolumn{3}{c}{Training KG} & \multicolumn{4}{c}{Validation KG} & \multicolumn{4}{c}{Test KG} \\
\cmidrule(lr){2-4} \cmidrule(lr){5-8} \cmidrule(lr){9-12}
& Entities & Rels & Triplets & Entities & Rels & Triplets & Valid & Entities & Rels & Triplets & Test \\
\midrule
Art            & 10,000 & 65 & 27,262 & 10,000 & 65 & 27,262 & 3,026 & 10,000 & 65 & 28,023 & 3,113 \\
Award          & 10,000 & 17 & 23,821 & 10,000 & 13 & 23,821 & 2,646 & 10,000 & 17 & 25,056 & 2,783 \\
Education      & 10,000 & 19 & 14,355 & 10,000 & 19 & 14,355 & 1,594 & 10,000 & 19 & 14,193 & 1,575 \\
Health         & 10,000 & 31 & 15,539 & 10,000 & 31 & 15,539 & 1,725 & 10,000 & 31 & 15,337 & 1,703 \\
Infrastructure & 10,000 & 37 & 21,990 & 10,000 & 37 & 21,990 & 2,443 & 10,000 & 37 & 21,646 & 2,405 \\
Location       & 10,000 & 62 & 85,063 & 10,000 & 62 & 85,063 & 9,451 & 10,000 & 62 & 80,269 & 8,917 \\
Organization   & 10,000 & 34 & 33,325 & 10,000 & 34 & 33,325 & 3,702 & 10,000 & 34 & 31,314 & 3,357 \\
People         & 10,000 & 40 & 55,698 & 10,000 & 40 & 55,698 & 6,188 & 10,000 & 40 & 58,530 & 6,503 \\
Science        & 10,000 & 66 & 12,576 & 10,000 & 66 & 12,576 & 1,397 & 10,000 & 66 & 12,516 & 1,388 \\
Sport          & 10,000 & 34 & 47,251 & 10,000 & 34 & 47,251 & 5,250 & 10,000 & 34 & 46,717 & 5,190 \\
Taxonomy       & 10,000 & 59 & 18,921 & 10,000 & 59 & 18,921 & 2,102 & 10,000 & 59 & 19,416 & 2,157 \\
\bottomrule
\end{tabular}
\end{table*}

\subsection{Statistics of Tree-Shaped Query Benchmarks}
Tables~\ref{tab:transq}--\ref{tab:newq-n} summarize query statistics for the Transductive~\citep{betae} and Transductive+H~\citep{realcomplex} benchmarks. Tables~\ref{tab:semiq-p} and~\ref{tab:semiq-n} provide the corresponding statistics for the Semi-Inductive benchmarks~\citep{npqe}, while Table~\ref{tab:fullyq} reports test query counts for the Fully-Inductive benchmarks~\citep{ultraquery}. In the Fully-Inductive table, values that are identical across query types are reported only once in the caption. Unavailable entries are marked as N/A or ``--''.

\begin{table*}
\centering
\caption{Statistics of the queries used for the Transductive benchmark~\citep{betae}.
Slash-separated query types show counts for each listed query type, not their combined total.}
\label{tab:transq}
\begin{tabular}{llcc}
\toprule
\textbf{Split} & \textbf{Query Type} & \textbf{FB15k-237-BetaE} & \textbf{NELL995-BetaE} \\
\midrule
\multirow{2}{*}{Train} & 1p/2p/3p/2i/3i     & 149,689 & 107,982 \\
                       & 2in/3in/inp/pin/pni &  14,968 &  10,798 \\
\midrule
\multirow{2}{*}{Valid} & 1p     & 20,094 & 16,910 \\
                       & Others &  5,000 &  4,000 \\
\midrule
\multirow{2}{*}{Test}  & 1p     & 22,804 & 17,021 \\
                       & Others &  5,000 &  4,000 \\
\bottomrule
\end{tabular}
\end{table*}

\begin{table*}[t]
\centering
\small
\setlength{\tabcolsep}{4pt}
\caption{Statistics of the positive queries used for the Transductive+H benchmark~\citep{realcomplex}.
}
\label{tab:newq-p}
\resizebox{\textwidth}{!}{%
\begin{tabular}{llrrrrrrrrrrr}
\toprule
 &  & \textbf{1p} & \textbf{2p} & \textbf{3p} & \textbf{4p} & \textbf{2i} & \textbf{3i} & \textbf{4i} & \textbf{pi} & \textbf{ip} & \textbf{2u} & \textbf{up} \\
\midrule
\multirow{3}{*}{FB15k-237+H}
 & training   &149,689&149,689&149,689&--&149,689&149,689&--&--&--&--&--\\
 & validation & 20,094 & 1,416 & 2,262 & 3,755 &  7,565 & 11,078 & 23,150 & 2,113 &   776 & 7,610 &   507 \\
 & test       & 22,804 &   936 & 1,461 & 2,670 &  6,692 &  9,615 & 20,189 & 1,586 &   604 & 6,695 &   473 \\
\midrule
\multirow{3}{*}{NELL995+H}
 & training   &107,982&107,982&107,982&--&107,982&107,982&--&--&--&--&--\\
 & validation & 16,910 &   944 & 1,953 & 2,070 &  8,286 & 14,108 & 24,479 & 2,114 & 1,264 & 8,169 &   995 \\
 & test       & 17,021 & 1,054 & 1,583 & 2,322 &  8,278 & 13,118 & 22,326 & 1,957 & 1,260 & 8,168 & 1,073 \\
\midrule
\multirow{3}{*}{ICEWS18+H}
 & training   &N/A&N/A&N/A&N/A&N/A&N/A&N/A&N/A&N/A&N/A&N/A\\
 & validation & 30,803 & 2,237 & 3,077 & 4,187 & 11,531 & 26,614 & 38,881 & 13,480 & 4,452 & 7,400 & 3,242 \\
 & test       & 30,605 & 2,125 & 3,582 & 4,338 & 11,918 & 27,252 & 38,767 & 14,746 & 5,140 & 7,516 & 3,855 \\
\bottomrule
\end{tabular}%
}
\end{table*}

\begin{table*}[t]
\centering
\small
\setlength{\tabcolsep}{4pt}
\caption{Statistics of the negative queries used for the Transductive+H benchmark~\citep{realcomplex}.
}
\label{tab:newq-n}
\begin{tabular}{llrrrrr}
\toprule
 &  & \textbf{2in} & \textbf{3in} & \textbf{inp} & \textbf{pin} & \textbf{pni} \\
\midrule
\multirow{3}{*}{FB15k-237+H}
 & training   &14,968&14,968&14,968&14,968&14,968\\
 & validation & 5,000 & 3,820 & 2,745 & 2,406 & 5,000 \\
 & test       & 5,000 & 3,057 & 2,663 & 2,093 & 5,000 \\
\midrule
\multirow{3}{*}{NELL995+H}
 & training   &10,798&10,798&10,798&10,798&10,798\\
 & validation & 4,000 & 5,100 & 2,459 & 2,214 & 4,000 \\
 & test       & 4,000 & 5,236 & 2,708 & 1,995 & 4,000 \\
\midrule
\multirow{3}{*}{ICEWS18+H}
 & training   &N/A&N/A&N/A&N/A&N/A\\
 & validation & 1,347 & 7,487 & 2,642 & 2,716 & 1,440 \\
 & test       & 1,548 & 7,811 & 2,875 & 2,919 & 1,508 \\
\bottomrule
\end{tabular}
\end{table*}

\begin{table*}[t]
\centering
\small
\setlength{\tabcolsep}{4pt}
\caption{Statistics of the positive queries used for the Semi-Inductive benchmark~\citep{npqe}.
}
\label{tab:semiq-p}
\begin{tabular}{llrrrrrrrrr}
\toprule
 &  & \textbf{1p} & \textbf{2p} & \textbf{3p} & \textbf{2i} & \textbf{3i} & \textbf{pi} & \textbf{ip} & \textbf{2u} & \textbf{up} \\
\midrule
\multirow{3}{*}{106\%}
 & training   & 135,613 & 50,000 & 50,000 & 50,000 & 50,000 & 50,000 & 50,000 & 50,000 & 50,000 \\
 & validation &   6,582 & 10,000 & 10,000 & 10,000 & 10,000 & 10,000 & 10,000 & 10,000 & 10,000 \\
 & test       &   5,446 & 10,000 & 10,000 & 10,000 & 10,000 & 10,000 & 10,000 & 10,000 & 10,000 \\
\midrule
\multirow{3}{*}{113\%}
 & training   & 115,523 & 50,000 & 50,000 & 50,000 & 50,000 & 50,000 & 50,000 & 50,000 & 50,000 \\
 & validation &  10,256 & 10,000 & 10,000 & 10,000 & 10,000 & 10,000 & 10,000 & 10,000 & 10,000 \\
 & test       &   9,782 & 10,000 & 10,000 & 10,000 & 10,000 & 10,000 & 10,000 & 10,000 & 10,000 \\
\midrule
\multirow{3}{*}{121\%}
 & training   &  91,228 & 50,000 & 50,000 & 50,000 & 50,000 & 50,000 & 50,000 & 50,000 & 50,000 \\
 & validation &  12,696 & 10,000 & 10,000 & 10,000 & 10,000 & 10,000 & 10,000 & 10,000 & 10,000 \\
 & test       &  14,458 & 10,000 & 10,000 & 10,000 & 10,000 & 10,000 & 10,000 & 10,000 & 10,000 \\
\midrule
\multirow{3}{*}{133\%}
 & training   &  75,326 & 50,000 & 50,000 & 50,000 & 50,000 & 50,000 & 50,000 & 50,000 & 50,000 \\
 & validation &  15,541 & 50,000 & 50,000 & 50,000 & 50,000 & 50,000 & 50,000 & 20,000 & 20,000 \\
 & test       &  15,270 & 50,000 & 50,000 & 50,000 & 50,000 & 50,000 & 50,000 & 20,000 & 20,000 \\
\midrule
\multirow{3}{*}{150\%}
 & training   &  56,114 & 50,000 & 50,000 & 50,000 & 50,000 & 50,000 & 50,000 & 50,000 & 50,000 \\
 & validation &  16,229 & 50,000 & 50,000 & 50,000 & 50,000 & 50,000 & 50,000 & 50,000 & 50,000 \\
 & test       &  17,683 & 50,000 & 50,000 & 50,000 & 50,000 & 50,000 & 50,000 & 50,000 & 50,000 \\
\midrule
\multirow{3}{*}{175\%}
 & training   &  38,851 & 50,000 & 50,000 & 50,000 & 50,000 & 50,000 & 50,000 & 50,000 & 50,000 \\
 & validation &  17,235 & 50,000 & 50,000 & 50,000 & 50,000 & 50,000 & 50,000 & 50,000 & 50,000 \\
 & test       &  17,476 & 50,000 & 50,000 & 50,000 & 50,000 & 50,000 & 50,000 & 50,000 & 50,000 \\
\midrule
\multirow{3}{*}{217\%}
 & training   &  22,422 & 30,000 & 30,000 & 50,000 & 50,000 & 50,000 & 50,000 & 50,000 & 50,000 \\
 & validation &  18,168 & 50,000 & 50,000 & 50,000 & 50,000 & 50,000 & 50,000 & 50,000 & 50,000 \\
 & test       &  16,902 & 50,000 & 50,000 & 50,000 & 50,000 & 50,000 & 50,000 & 50,000 & 50,000 \\
\midrule
\multirow{3}{*}{300\%}
 & training   &  11,699 & 15,000 & 15,000 & 40,000 & 40,000 & 50,000 & 50,000 & 50,000 & 50,000 \\
 & validation &  16,189 & 50,000 & 50,000 & 50,000 & 50,000 & 50,000 & 50,000 & 50,000 & 50,000 \\
 & test       &  17,105 & 50,000 & 50,000 & 50,000 & 50,000 & 50,000 & 50,000 & 50,000 & 50,000 \\
\midrule
\multirow{3}{*}{550\%}
 & training   &   3,284 & 15,000 & 15,000 & 40,000 & 40,000 & 50,000 & 50,000 & 50,000 & 50,000 \\
 & validation &  13,616 & 50,000 & 50,000 & 50,000 & 50,000 & 50,000 & 50,000 & 50,000 & 50,000 \\
 & test       &  13,670 & 50,000 & 50,000 & 50,000 & 50,000 & 50,000 & 50,000 & 50,000 & 50,000 \\
\bottomrule
\end{tabular}
\end{table*}

\begin{table*}[t]
\centering
\small
\setlength{\tabcolsep}{4pt}
\caption{Statistics of the negative queries used for the Semi-Inductive benchmark~\citep{npqe}.
}
\label{tab:semiq-n}
\begin{tabular}{llrrrrr}
\toprule
 &  & \textbf{2in} & \textbf{3in} & \textbf{inp} & \textbf{pin} & \textbf{pni} \\
\midrule
\multirow{3}{*}{106\%}
 & training   & 50,000 & 40,000 & 50,000 & 50,000 & 50,000 \\
 & validation &  1,000 &  1,000 &  1,000 &  1,000 &  1,000 \\
 & test       &  1,000 &  1,000 &  1,000 &  1,000 &  1,000 \\
\midrule
\multirow{3}{*}{113\%}
 & training   & 50,000 & 40,000 & 50,000 & 50,000 & 50,000 \\
 & validation &  1,000 &  1,000 &  1,000 &  1,000 &  1,000 \\
 & test       &  1,000 &  1,000 &  1,000 &  1,000 &  1,000 \\
\midrule
\multirow{3}{*}{121\%}
 & training   & 50,000 & 40,000 & 50,000 & 50,000 & 50,000 \\
 & validation &  5,000 &  5,000 &  5,000 &  5,000 &  5,000 \\
 & test       &  5,000 &  5,000 &  5,000 &  5,000 &  5,000 \\
\midrule
\multirow{3}{*}{133\%}
 & training   & 50,000 & 40,000 & 50,000 & 50,000 & 50,000 \\
 & validation &  5,000 &  5,000 &  5,000 &  5,000 &  5,000 \\
 & test       &  5,000 &  5,000 &  5,000 &  5,000 &  5,000 \\
\midrule
\multirow{3}{*}{150\%}
 & training   & 50,000 & 40,000 & 50,000 & 50,000 & 50,000 \\
 & validation &  5,000 &  5,000 &  5,000 &  5,000 &  5,000 \\
 & test       &  5,000 &  5,000 &  5,000 &  5,000 &  5,000 \\
\midrule
\multirow{3}{*}{175\%}
 & training   & 50,000 & 40,000 & 50,000 & 50,000 & 50,000 \\
 & validation & 10,000 & 10,000 & 10,000 & 10,000 & 10,000 \\
 & test       & 10,000 & 10,000 & 10,000 & 10,000 & 10,000 \\
\midrule
\multirow{3}{*}{217\%}
 & training   & 30,000 & 30,000 & 50,000 & 50,000 & 50,000 \\
 & validation & 10,000 & 10,000 & 10,000 & 10,000 & 10,000 \\
 & test       & 10,000 & 10,000 & 10,000 & 10,000 & 10,000 \\
\midrule
\multirow{3}{*}{300\%}
 & training   & 15,000 & 15,000 & 50,000 & 40,000 & 50,000 \\
 & validation & 10,000 & 10,000 & 10,000 & 10,000 & 10,000 \\
 & test       & 10,000 & 10,000 & 10,000 & 10,000 & 10,000 \\
\midrule
\multirow{3}{*}{550\%}
 & training   & 10,000 & 10,000 & 30,000 & 30,000 & 30,000 \\
 & validation & 10,000 & 10,000 & 10,000 & 10,000 & 10,000 \\
 & test       & 10,000 & 10,000 & 10,000 & 10,000 & 10,000 \\
\bottomrule
\end{tabular}
\end{table*}

\begin{table*}[t]
\centering
\small
\setlength{\tabcolsep}{7pt}
\caption{Statistics of the test queries used for the Fully-Inductive benchmark~\citep{ultraquery}. ``Other positive'' indicates the count for each of 2i, 3i, pi, ip, 2u, and up, while ``Negative'' indicates the count for each of 2in, 3in, inp, pin, and pni. Grouped counts are reported per query type rather than as totals.
}
\label{tab:fullyq}
\begin{tabular}{@{}lrrrrr@{}}
\toprule
Dataset & 1p & 2p & 3p & Other positive & Negative \\
\midrule
Art            & 3,113 & 10,000 & 10,000 & 10,000 & 1,000 \\
Award          & 2,783 & 10,000 & 10,000 & 10,000 & 1,000 \\
Education      & 1,575 & 10,000 & 10,000 & 10,000 & 1,000 \\
Health         & 1,703 & 10,000 & 10,000 & 10,000 & 1,000 \\
Infrastructure & 2,405 & 10,000 & 10,000 & 10,000 & 1,000 \\
Location       & 8,917 &  8,000 &  4,000 &  8,000 & 1,000 \\
Organization   & 3,357 &  8,000 &  4,000 &  8,000 & 1,000 \\
People         & 6,503 & 10,000 & 10,000 & 10,000 & 1,000 \\
Science        & 1,388 & 10,000 & 10,000 & 10,000 & 1,000 \\
Sport          & 5,190 &  8,000 &  4,000 &  8,000 & 1,000 \\
Taxonomy       & 2,157 &  8,000 &  8,000 &  8,000 & 1,000 \\
\bottomrule
\end{tabular}
\end{table*}

\subsection{Statistics of Diverse Query Structure Benchmarks}
Tables~\ref{tab:dagq}, \ref{tab:ns3q}, and~\ref{tab:efoxf1q} summarize query statistics for the DAG~\citep{dage}, EFO$_3$-Small~\citep{ns3}, and EFO$_\text{k}$-CQA~\citep{efok} benchmarks, respectively. For EFO$_\text{k}$-CQA, queries are further categorized by the number of free variables, existential variables ($e$), and constants ($c$), as well as by graph structure: simple directed acyclic graphs (SDAG), multi-edge structure (Multi), and cyclic graphs (Cyclic).

\begin{table*}[t]
\centering
\caption{Statistics of queries for DAG benchmarks~\citep{dage}. The label ``s'' indicates a multi-edge in the query structure.}
\label{tab:dagq}
\begin{tabular}{llrrrrrr}
\toprule
Dataset & Split & \textbf{p2s} & \textbf{p3s} & \textbf{p2sp} & \textbf{i2s} & \textbf{in2s} & \textbf{u2s} \\
\midrule
\multirow{2}{*}{FB15k-237-DAG-Easy} & valid & 1,000 & 1,000 & 1,000 & 1,000 & 1,000 & 1,000 \\
                                    & test  & 5,000 & 5,000 & 5,000 & 5,000 & 5,000 & 5,000 \\
\midrule
\multirow{2}{*}{FB15k-237-DAG-Hard} & valid & 1,000 & 1,000 & 1,000 & 1,000 & 1,000 & 1,000 \\
                                    & test  & 4,700 & 4,700 & 4,700 & 4,700 & 4,700 & 4,700 \\
\midrule
\multirow{2}{*}{NELL-DAG-Easy}      & valid & 1,000 & 1,000 & 1,000 & 1,000 & 1,000 & 1,000 \\
                                    & test  & 1,000 & 1,000 & 1,000 & 1,000 & 1,000 & 1,000 \\
\midrule
\multirow{2}{*}{NELL-DAG-Hard}      & valid & 1,000 & 1,000 & 1,000 & 1,000 & 1,000 & 1,000 \\
                                    & test  & 1,500 & 1,500 & 1,500 & 1,500 & 1,500 & 1,500 \\
\bottomrule
\end{tabular}
\end{table*}

\begin{table*}[t]
\centering
\caption{Statistics of test queries for EFO$_3$-Small benchmarks~\citep{ns3}. $k$ denotes the number of free variables. ``p'' denotes multi-hop projection, ``n'' denotes negation, ``f'' denotes free variables, ``d'' denotes a disconnected dependency pattern among free variables, ``m'' denotes a multi-edge structure, and ``c'' denotes a cyclic structure.}
\label{tab:ns3q}
\begin{tabular}{lrrrrrrr}
\toprule
& \textbf{fp} & \textbf{fpn} & \textbf{fpm} & \textbf{fd} & \textbf{fdm} & \textbf{fc} & \textbf{fcn} \\
\midrule
\multicolumn{8}{l}{\textit{$k=2$}} \\
FB15k-237-EFO$_3$ & 1,000 & 1,000 & 1,000 & 1,000 & 1,000 & 1,000 & 1,000 \\
NELL-EFO$_3$      &  420 &  100 &  400 &  400 &  400 &  400 &  100 \\
\midrule
\multicolumn{8}{l}{\textit{$k=3$}} \\
FB15k-237-EFO$_3$ & 1,000 & 1,000 & 1,000 & 1,000 & 1,000 & 1,000 & 1,000 \\
NELL-EFO$_3$      & 1,000 & 1,000 & 1,000 &  100 & 1,000 & 1,000 &  200 \\
\bottomrule
\end{tabular}
\end{table*}

\begin{table*}[t]
\centering
\small
\setlength{\tabcolsep}{4pt}
\caption{Statistics of test queries for EFO$_\text{k}$-CQA benchmarks~\citep{efok}. Columns group the number of existential variables $e$ and structural category; $c$ is the number of constants. $k$ denotes the number of free variables.}
\label{tab:efoxf1q}
\label{tab:efoxf2q}
\textit{(a) $k=1$}\par\smallskip
\begin{tabular}{llrrrrrr}
\toprule
& & $e{=}0$ & \multicolumn{2}{c}{$e{=}1$} & \multicolumn{3}{c}{$e{=}2$} \\
\cmidrule(lr){3-3}\cmidrule(lr){4-5}\cmidrule(lr){6-8}
Dataset & $c$ & SDAG & SDAG & Multi & SDAG & Multi & Cyclic \\
\midrule
\multirow{3}{*}{FB15k-237-EFO$_\text{k}$}
 & 1 & 1,000 & 2,000 & 3,000 &  4,000 & 12,000 & 3,000 \\
 & 2 & 1,500 & 4,500 & 4,500 & 15,000 & 30,000 & 6,000 \\
 & 3 & 1,500 & 6,000 & 6,000 & 27,000 & 54,000 & 9,000 \\
\midrule
\multirow{3}{*}{NELL-EFO$_\text{k}$}
 & 1 & 400 &  800 & 1,000 & 1,600 &  4,000 & 1,000 \\
 & 2 & 500 & 1,500 & 1,500 & 5,000 & 10,000 & 2,000 \\
 & 3 & 500 & 2,000 & 2,000 & 9,000 & 18,000 & 3,000 \\
\bottomrule
\end{tabular}
\par\medskip
\textit{(b) $k=2$}\par\smallskip
\begin{tabular}{llrrrrrrrr}
\toprule
& & \multicolumn{2}{c}{$e{=}0$} & \multicolumn{3}{c}{$e{=}1$} & \multicolumn{3}{c}{$e{=}2$} \\
\cmidrule(lr){3-4}\cmidrule(lr){5-7}\cmidrule(lr){8-10}
Dataset & $c$ & SDAG & Multi & SDAG & Multi & Cyclic & SDAG & Multi & Cyclic \\
\midrule
\multirow{3}{*}{FB15k-237-EFO$_\text{k}$}
 & 1 & 2,000 & 3,000 & 12,000 & 27,000 &  6,000 & 12,000 &  48,000 & 39,000 \\
 & 2 & 6,000 & 6,000 & 30,000 & 54,000 & 12,000 & 57,000 & 162,000 & 96,000 \\
 & 3 & 6,000 & 6,000 & 48,000 & 90,000 & 18,000 & 0    & 0     & 0    \\
\midrule
\multirow{3}{*}{NELL-EFO$_\text{k}$}
 & 1 &  800 & 1,000 &  4,400 &  9,000 & 2,000 &  4,800 & 16,000 & 13,000 \\
 & 2 & 2,000 & 2,000 & 10,000 & 18,000 & 4,000 & 19,000 & 54,000 & 32,000 \\
 & 3 & 2,000 & 2,000 & 16,000 & 30,000 & 6,000 & 0    & 0    & 0    \\
\bottomrule
\end{tabular}
\end{table*}

\subsection{Statistics of QAC Benchmarks}
Table~\ref{tab:qacq} summarizes the query statistics for the QAC benchmark~\citep{anycq}. 3-hub, 4-hub, and 5-hub denote hub queries constructed from the corresponding number of hub entities. \%easy, \%hard, and \%neg denote the proportions of easy answers, hard answers, and incorrect proposals in each split, respectively.

\begin{table}[t]
\centering
\caption{Statistics of test queries for QAC benchmarks~\citep{anycq}}
\label{tab:qacq}
\resizebox{\textwidth}{!}{%
\begin{tabular}{lccccccccc}
\toprule
 & \textbf{2p} & \textbf{3p} & \textbf{pi} & \textbf{ip} & \textbf{inp} & \textbf{pin} & \textbf{3-hub} & \textbf{4-hub} & \textbf{5-hub} \\
\midrule
\multicolumn{10}{c}{FB15k-237-QAC} \\
\midrule
queries & 500 & 500 & 500 & 500 & 500 & 500 & 300 & 300 & 300 \\
answers & 9,818 & 9,828 & 9,632 & 9,358 & 9,808 & 9,898 & 2,036 & 1,988 & 2,028 \\
\%easy & 26.5\% & 24.0\% & 27.5\% & 28.7\% & 35.8\% & 32.9\% & 18.7\% & 16.6\% & 17.0\% \\
\%hard & 23.5\% & 26.0\% & 22.5\% & 21.3\% & 14.2\% & 17.1\% & 31.3\% & 33.4\% & 33.0\% \\
\%neg  & 50.0\% & 50.0\% & 50.0\% & 50.0\% & 50.0\% & 50.0\% & 50.0\% & 50.0\% & 50.0\% \\
\midrule
\multicolumn{10}{c}{NELL-QAC} \\
\midrule
queries & 500 & 500 & 500 & 500 & 500 & 500 & 300 & 300 & 300 \\
answers & 9,708 & 9,702 & 9,478 & 9,694 & 9,698 & 9,888 & 2,174 & 2,186 & 1,922 \\
\%easy & 23.6\% & 22.6\% & 25.2\% & 23.6\% & 35.8\% & 32.8\% & 15.9\% & 14.4\% & 13.7\% \\
\%hard & 26.4\% & 27.4\% & 24.8\% & 26.4\% & 14.2\% & 17.2\% & 34.1\% & 35.6\% & 36.3\% \\
\%neg  & 50.0\% & 50.0\% & 50.0\% & 50.0\% & 50.0\% & 50.0\% & 50.0\% & 50.0\% & 50.0\% \\
\bottomrule
\end{tabular}%
}
\end{table}

\clearpage

\section{Implementation and Training Details of VASIL}
\label{app:implement}

\ours is implemented using a pre-LN architecture~\citep{preln} with
6 layers, a hidden dimension of 64, and a dropout rate of 0.1. Both
entity and relation multi-head attention~\citep{attn} use 8 heads.
The feed-forward networks use GELU~\citep{gelu} activations, and all
linear projections include bias terms. For all benchmarks, we set the
negation hyperparameters to $\tau=0.5$ and $\beta=4$.

We select the pre-training hyperparameters through grid search, with
model selection based on the validation queries of
FB15k-237-BetaE~\citep{betae}. We train for 300 epochs, with 500 steps
per epoch, a batch size of 1, and gradient accumulation over 16 steps.
We use AdamW~\citep{adamw} with a weight decay of 0.01, excluding bias
terms from weight decay. The learning rate is fixed at
$2\times10^{-4}$ for the first 200 epochs and then decayed to
$1\times10^{-5}$ over the final 100 epochs using a cosine
schedule~\citep{cosine}.

To expose the model to diverse KG environments, we first select a KG $G$ from the pre-training KGs and operate the dynamic query synthesizer (\S~\ref{sec:synthesis}) on randomly sampled subgraphs of $G$. For each query, we sample a triplet-retention probability uniformly from $[0.3,0.7]$ and construct a subgraph by independently retaining each triplet in $G$ with that probability. To further simulate incomplete graph observations, we independently remove each edge appearing in the generated query from $G$ with probability $0.5$ before labeling $G$. This reduces the model's reliance on queried edges being explicitly present in $G$ and encourages it to infer missing knowledge.

All experiments are conducted with Python 3.11.13,
PyTorch 2.6.0, and CUDA 11.8 on a single NVIDIA RTX A6000 GPU.

\section{Scalability Analysis}
\label{app:scale}
\begin{table}[t]
\centering
\caption{Computational cost comparison between \ours and UltraQuery~\citep{ultraquery} on a single NVIDIA A6000 GPU. For training, we report the time per 1,000 steps (Time, s) and the total GPU hours required for each training phase (GPU-h). For inference, we report the per-query inference time (ms) averaged across all query types and datasets. Memory denotes peak GPU memory usage. UltraQuery requires pre-training the Ultra backbone~\citep{ultra} followed by fine-tuning for complex query answering, so we report the total training cost across both phases. In contrast, \ours is trained end-to-end in a single phase.
}
\label{tab:cost}
\small
\setlength{\tabcolsep}{4pt}
\begin{tabular}{llrrrrr}
\toprule
 & & \multicolumn{3}{c}{Training} & \multicolumn{2}{c}{Inference} \\
\cmidrule(lr){3-5} \cmidrule(l){6-7}
 & & Time (s) & GPU-h & Memory (GB) & Time (ms) & Memory (GB) \\
\midrule
\multirow{3}{*}{UltraQuery}
  & Ultra pretrain  & 483.9 & 53.8 & 45.1 & \multirow{3}{*}{69.0} & \multirow{3}{*}{5.1} \\
  & UltraQuery fine-tune    & 610.8 & 6.8  & 13.6 & & \\
  \cmidrule(l){2-5}
  & Total           & --    & 60.6 & -- & & \\
\midrule
\ours & End-to-end (single phase)  & 353.3 & 14.7 & 5.0 & 77.1 & 4.9 \\
\bottomrule
\end{tabular}
\end{table}

Table~\ref{tab:cost} compares the training and inference costs of \ours and UltraQuery~\citep{ultraquery}. All measurements are obtained on a single NVIDIA A6000 GPU, with UltraQuery evaluated under its default configuration. Since UltraQuery fine-tunes a pretrained Ultra model~\citep{ultra}, its overall training cost includes both Ultra pretraining and UltraQuery fine-tuning, whereas \ours is trained end-to-end in a single phase. As shown in Table~\ref{tab:cost}, \ours substantially reduces both training time and memory requirements while maintaining comparable inference efficiency. This efficiency is achieved while consistently outperforming UltraQuery across the evaluated settings as shown in Section \ref{sec:canonical} and Section \ref{sec:extended}.

We further compare the time complexity of UltraQuery and \ours.
Consider a query with $|\mathcal{A}|$ atoms and a KG with $|\mathcal{V}|$ entities,
$|\mathcal{R}|$ relations, and $|\mathcal{E}|$ triplets.
Both models use $L$ GNN layers on the whole KG with hidden dimension $D$,
while UltraQuery additionally employs $L'$ GNN layers on a relation graph with $|\mathcal{E}_R|$ edges following the methodology of Ultra~\citep{ultra}.
The time complexity of UltraQuery is
$O\big(|\mathcal{A}| \cdot \big(L'\cdot (|\mathcal{R}| D^2 + |\mathcal{E}_R| D)
+ L \cdot (|\mathcal{V}| D^2 + |\mathcal{E}| D)\big)\big)$,
and the time complexity of \ours is $O\big(|\mathcal{A}| \cdot L \cdot(|\mathcal{V}| D^2 + |\mathcal{R}| D^2 + |\mathcal{E}| D)\big)$.  Since the relation graph size is bounded by the KG size, the two models have the same asymptotic time complexity for a fixed number of layers. UltraQuery fine-tune is slightly faster in practice, partly due to optimized implementations. Our implementation leaves room for further low-level optimization, suggesting that implementation differences contribute to the observed runtime gap.

\section{Detailed Results on Tree-Shaped Queries}
\label{app:canonic}
We report detailed results for all baselines on tree-shaped queries,
broken down by query type (\S~\ref{sec:canonical}). The baselines include
GQE~\citep{gqe}, Query2Box~\citep{q2b}, BetaE~\citep{betae},
CQD-CO~\citep{cqd}, CQD-Beam~\citep{cqd}, FuzzQE~\citep{fuzzqe},
ConE~\citep{cone}, GNN-QE~\citep{gnnqe}, QTO~\citep{qto},
LMPNN~\citep{lmpnn}, CLMPT~\citep{clmpt}, FIT~\citep{fit},
UltraQuery~\citep{ultraquery}, SAQE~\citep{saqe},
CQD-Hybrid~\citep{realcomplex}, Edge-type Heuristic~\citep{npqe},
NPQE~\citep{npqe}, and NPQE w/ GNN~\citep{npqe}.

Following the standard practice~\citep{ultraquery}, we report MRR (\%) for the Transductive, Transductive+H, and Fully-Inductive benchmarks, and Hits@10 (\%) for the Semi-Inductive benchmarks. \ours is trained exclusively on four pre-training KGs:
FB15k-237~\citep{fb15k-237}, NELL995~\citep{nell},
CoDEx-M~\citep{codex-m}, and WN18RR~\citep{wn18rr}. Thus, \ours uses only the inference graph of each evaluation benchmark, without access to each training graph. avg$_\text{p}$ and avg$_\text{n}$ denote the macro-averages over the corresponding positive and negative query types, respectively. The best results are shown in \textbf{bold}, and the second-best
results are \underline{underlined}.

\subsection{Results on Transductive Benchmarks}
Tables~\ref{tab:trans-p} and~\ref{tab:trans-n} report results on two Transductive benchmarks~\citep{betae}: FB15k-237-BetaE and NELL995-BetaE. Despite using a single pre-trained model, \ours remains competitive with methods trained separately on each benchmark.

\begin{table*}[t]
\centering
\small
\setlength{\tabcolsep}{5pt}
\caption{MRR(\%) results on positive queries across two Transductive benchmarks~\citep{betae}.
}
\label{tab:trans-p}
\begin{tabular}{ll c ccccccccc}
\toprule
 &  & avg$_\text{p}$ & 1p & 2p & 3p & 2i & 3i & pi & ip & 2u & up \\
\midrule
\multirow{15}{*}{FB15k-237-BetaE}
 & GQE                 & 16.3 & 35.0 & 7.2 & 5.3 & 23.3 & 34.6 & 16.5 & 10.7 & 8.2 & 5.7 \\
 & Query2Box           & 20.1 & 40.6 & 9.4 & 6.8 & 29.5 & 42.3 & 21.2 & 12.6 & 11.3 & 7.6 \\
 & BetaE               & 20.9 & 39.0 & 10.9 & 10.0 & 28.8 & 42.5 & 22.4 & 12.6 & 12.4 & 9.7 \\
 & CQD-CO              & 21.8 & 46.7 & 9.5 & 6.3 & 31.2 & 40.6 & 23.6 & 16.0 & 14.5 & 8.2 \\
 & CQD-Beam            & 22.3 & 46.7 & 11.6 & 8.0 & 31.2 & 40.6 & 21.2 & 18.7 & 14.6 & 8.4 \\
 & FuzzQE              & 24.2 & 42.2 & 13.3 & 10.2 & 33.0 & 47.3 & 26.2 & 18.9 & 14.6 & 10.8 \\
 & ConE                & 23.4 & 41.8 & 12.8 & 11.0 & 32.6 & 47.3 & 25.5 & 14.0 & 14.5 & 10.8 \\
 & GNN-QE              & 26.8 & 42.8 & 14.7 & 11.8 & 38.3 & 54.1 & 31.1 & 18.9 & 16.2 & 13.4 \\
 & QTO                 & \underline{33.5} & \underline{49.0} & \underline{21.4} & \underline{21.2} & \textbf{43.1} & \textbf{56.8} & \underline{38.1} & \underline{28.0} & \underline{22.7} & \underline{21.4} \\
 & LMPNN               & 24.1 & 45.9 & 13.1 & 10.3 & 34.8 & 48.9 & 22.7 & 17.6 & 13.5 & 10.3 \\
 & CLMPT               & 25.9 & 45.7 & 13.7 & 11.3 & 37.4 & 52.0 & 28.2 & 19.0 & 14.3 & 11.1 \\
 & FIT                 & 27.4 & 46.7 & 14.6 & 12.8 & 37.5 & 51.6 & 30.1 & 21.9 & 18.0 & 13.1 \\
 & UltraQuery & 24.4 & 40.6 & 11.5 & 8.9 & 35.7 & 51.0 & 29.6 & 18.6 & 13.2 & 10.2 \\
 & SAQE                & \textbf{34.6} & \textbf{50.1} & \textbf{22.8} & \textbf{23.7} & \underline{42.9} & \underline{56.4} & \textbf{39.6} & \textbf{29.6} & \textbf{24.1} & \textbf{22.3} \\
 & \ours{}      & 29.6 & 46.4 & 17.4 & 15.7 & 40.1 & 54.0 & 33.9 & 24.8 & 18.6 & 15.9 \\
 \cmidrule(l){1-12}
\multirow{15}{*}{NELL995-BetaE}
 & GQE                 & 18.6 & 32.8 & 11.9 & 9.6 & 27.5 & 35.2 & 18.4 & 14.4 & 8.5 & 8.8 \\
 & Query2Box           & 22.9 & 42.2 & 14.0 & 11.2 & 33.3 & 44.5 & 22.4 & 16.8 & 11.3 & 10.3 \\
 & BetaE               & 24.6 & 53.0 & 13.0 & 11.4 & 37.6 & 47.5 & 24.1 & 14.3 & 12.2 & 8.5 \\
 & CQD-CO              & 28.8 & 60.4 & 17.8 & 12.7 & 39.3 & 46.6 & 30.1 & 22.0 & 17.3 & 13.2 \\
 & CQD-Beam            & 28.6 & 60.4 & 20.6 & 11.6 & 39.3 & 46.6 & 25.4 & 23.9 & 17.5 & 12.2 \\
 & FuzzQE              & 29.3 & 58.1 & 19.3 & 15.7 & 39.8 & 50.3 & 28.1 & 21.8 & 17.3 & 13.7 \\
 & ConE                & 27.2 & 53.1 & 16.1 & 13.9 & 40.0 & 50.8 & 26.3 & 17.5 & 15.3 & 11.3 \\
 & GNN-QE              & 28.9 & 53.3 & 18.9 & 14.9 & 42.4 & 52.5 & 30.8 & 18.9 & 15.9 & 12.6 \\
 & QTO                 & 32.9 & 60.7 & \underline{24.1} & \underline{21.6} & 42.5 & 50.6 & 31.3 & 26.5 & \underline{20.4} & \underline{17.9} \\
 & LMPNN               & 30.8 & 60.6 & 22.1 & 17.5 & 40.1 & 50.3 & 28.4 & 24.9 & 17.2 & 15.7 \\
 & CLMPT               & 31.2 & 58.9 & 22.1 & 18.4 & 41.8 & 51.9 & 28.8 & 24.4 & 18.6 & 16.2 \\
 & FIT                 & \underline{33.4} & 60.8 & 23.8 & 21.2 & \underline{44.3} & \underline{54.1} & \underline{31.7} & 26.6 & 20.3 & 17.6 \\
 & UltraQuery & 22.6 & 38.9 & 11.2 & 9.7 & 36.3 & 47.7 & 25.1 & 16.0 & 10.2 & 8.4 \\
 & SAQE                & \textbf{33.9} & \underline{61.9} & \textbf{25.7} & \textbf{22.5} & 43.6 & 51.8 & 31.2 & \textbf{27.6} & \textbf{21.9} & \textbf{18.8} \\
 & \ours{}           & \textbf{33.9} & \textbf{62.9} & 22.9 & 20.9 & \textbf{45.5} & \textbf{55.5} & \textbf{32.9} & \underline{27.5} & 20.2 & 16.5 \\
\bottomrule
\end{tabular}
\end{table*}
\begin{table*}[t]
\centering
\small
\setlength{\tabcolsep}{5pt}
\caption{MRR(\%) results on negative queries across two Transductive benchmarks~\citep{betae}.}
\label{tab:trans-n}
\begin{tabular}{ll c ccccc}
\toprule
 &  & avg$_\text{n}$ & 2in & 3in & inp & pin & pni \\
\midrule
\multirow{11}{*}{FB15k-237-BetaE}
 & BetaE               & 5.4 & 5.1 & 7.9 & 7.4 & 3.6 & 3.4 \\
 & FuzzQE              & 8.5 & 9.7 & 12.6 & 7.8 & 5.8 & 6.6 \\
 & ConE                & 5.9 & 5.4 & 8.6 & 7.8 & 4.0 & 3.6 \\
 & GNN-QE              & 10.2 & 10.0 & 16.8 & 9.3 & 7.2 & \underline{7.8} \\
 & QTO                 & \underline{15.5} & \underline{16.8} & \underline{26.7} & \underline{15.1} & \underline{13.6} & 5.4 \\
 & LMPNN               & 7.8 & 8.7 & 12.9 & 7.7 & 4.6 & 5.2 \\
 & CLMPT               & 7.9 & 7.7 & 13.7 & 8.0 & 5.0 & 5.1 \\
 & FIT                 & - & 14.0 & 20.0 & 10.2 & 9.5 & -- \\
 & UltraQuery & 8.2 & 8.1 & 15.0 & 7.0 & 5.3 & 5.8 \\
 & SAQE                & \textbf{16.7} & \textbf{17.2} & \textbf{27.6} & \textbf{16.8} & \textbf{14.1} & 7.6 \\
 & \ours{}               & 13.2 & 12.5 & 22.0 & 12.9 & 9.7 & \textbf{9.0} \\
\cmidrule(l){1-8}
\multirow{11}{*}{NELL995-BetaE}
 & BetaE               & 5.9 & 5.1 & 7.8 & 10.0 & 3.1 & 3.5 \\
 & FuzzQE              & 8.0 & 8.3 & 10.2 & 11.5 & 4.6 & 5.4 \\
 & ConE                & 6.4 & 5.7 & 8.1 & 10.8 & 3.5 & 3.9 \\
 & GNN-QE              & 9.7 & 9.9 & 14.6 & 11.4 & 6.3 & \underline{6.3} \\
 & QTO                 & \underline{12.9} & \underline{13.8} & \textbf{17.9} & \underline{16.9} & \underline{9.9} & 5.9 \\
 & LMPNN               & 8.0 & 8.5 & 10.8 & 12.2 & 3.9 & 4.8 \\
 & CLMPT               & 7.0 & 6.6 & 8.1 & 11.8 & 3.8 & 4.5 \\
 & FIT                 & -- & 12.6 & 16.4 & 15.3 & 8.3 & -- \\
 & UltraQuery & 7.2 & 6.4 & 11.6 & 9.7 & 4.4 & 4.1 \\
 & SAQE                & \textbf{13.4} & \textbf{15.2} & \underline{17.7} & \textbf{17.3} & \textbf{10.8} & 6.2 \\
 & \ours{}               & 12.6 & 13.0 & \underline{17.7} & 16.8 & 8.4 & \textbf{7.3} \\
\bottomrule
\end{tabular}
\end{table*}

\subsection{Results on Transductive+H Benchmarks}
Tables~\ref{tab:newtrans-p} and~\ref{tab:newtrans-n} report results on
three Transductive+H benchmarks~\citep{realcomplex}: FB15k-237+H,
NELL995+H, and ICEWS18+H. These benchmarks exclude queries that can be
answered by solving simpler subqueries alone, thus mitigating the bias
present in the Transductive benchmarks. They also include longer-path
($\mathrm{4p}$) and larger-intersection ($\mathrm{4i}$) query types to
increase both difficulty and structural diversity. Since reasoning over simpler subqueries is insufficient on these benchmarks, the strong performance of \ours demonstrates its ability
to leverage the constraints imposed by the full query structure.

\begin{table*}[t]
\centering
\small
\setlength{\tabcolsep}{3pt}
\caption{MRR(\%) results on positive queries across three Transductive+H benchmarks~\citep{realcomplex}.}
\label{tab:newtrans-p}
\begin{tabular}{ll c ccccccccccc}
\toprule
 &  & avg$_\text{p}$ & 1p & 2p & 3p & 2i & 3i & pi & ip & 2u & up & 4p & 4i \\
\midrule
\multirow{8}{*}{FB15k-237+H}
 & GNN-QE              & 13.6 & 42.8 & 5.2 & \underline{4.0} & 6.0 & 8.8 & 5.6 & 9.9 & 32.5 & 10.0 & \underline{4.3} & 20.0 \\
 & UltraQuery & 12.2 & 40.6 & 4.5 & 3.5 & 5.2 & 7.2 & 5.3 & 10.1 & 29.4 & 8.3 & 3.8 & 16.4 \\
 & CQD-Beam            & \underline{15.5} & \textbf{46.7} & 4.4 & 2.4 & \textbf{11.3} & \underline{12.8} & 6.0 & 11.5 & \underline{40.1} & 10.6 & 1.1 & 23.8 \\
 & CQD-Hybrid          & 14.7 & \textbf{46.7} & 4.8 & 3.1 & 6.0 & 8.6 & 5.5 & 12.9 & \textbf{42.2} & \underline{12.0} & 2.4 & 17.4 \\
 & ConE                & 12.2 & 41.8 & 4.6 & 3.9 & 9.1 & 10.3 & 3.8 & 7.9 & 22.8 & 6.0 & 3.5 & 20.3 \\
 & QTO                 & 14.5 & \textbf{46.7} & 4.9 & 3.7 & 8.7 & 10.1 & \underline{6.1} & \underline{13.5} & 30.6 & 11.2 & 3.9 & 20.2 \\
 & CLMPT               & \textbf{15.9} & 45.3 & \underline{5.3} & \textbf{4.7} & 10.2 & 12.2 & 5.6 & \textbf{14.9} & 33.6 & \textbf{14.2} & \textbf{4.5} & \underline{24.0} \\
 & \ours{}               & 15.0 & \underline{46.4} & \textbf{6.0} & \underline{4.0} & \underline{10.7} & \textbf{13.1} & \textbf{7.0} & 13.3 & 25.1 & 10.4 & 3.8 & \textbf{25.4} \\
\cmidrule(l){1-14}
\multirow{8}{*}{NELL995+H}
 & GNN-QE              & 18.4 & 53.6 & 8.0 & 6.0 & 10.7 & 13.3 & 16.0 & 13.5 & 47.5 & 9.8 & 4.7 & 19.4 \\
 & UltraQuery & 13.6 & 38.9 & 6.1 & 4.1 & 7.9 & 10.2 & 15.8 & 9.3 & 28.1 & 9.5 & 4.2 & 15.6 \\
 & CQD-Beam            & 22.3 & \underline{60.4} & 9.6 & 4.2 & 18.5 & 19.6 & \underline{18.9} & 22.6 & 46.3 & 18.5 & 2.0 & 24.8 \\
 & CQD-Hybrid          & 20.9 & \underline{60.4} & 9.0 & 6.1 & 12.1 & 14.4 & 17.4 & 21.2 & 46.4 & \underline{19.3} & 3.5 & 20.4 \\
 & ConE                & 20.1 & 53.1 & 7.9 & 6.7 & 21.8 & 23.6 & 14.9 & 11.8 & 39.9 & 8.8 & 5.2 & 27.6 \\
 & QTO                 & 22.1 & 60.3 & 9.8 & \underline{8.0} & 14.6 & 15.8 & 17.6 & 21.1 & \underline{49.1} & 18.9 & \underline{7.0} & 20.9 \\
 & CLMPT               & \underline{24.9} & 58.1 & \underline{10.1} & 7.8 & \underline{22.7} & \underline{25.0} & 17.2 & \textbf{24.4} & \textbf{50.0} & \textbf{22.0} & \textbf{7.2} & \underline{29.1} \\
 & \ours{}               & \textbf{25.1} & \textbf{62.9} & \textbf{10.9} & \textbf{8.3} & \textbf{24.7} & \textbf{25.9} & \textbf{20.8} & \underline{22.8} & 44.9 & 18.4 & \textbf{7.2} & \textbf{29.8} \\
\cmidrule(l){1-14}
\multirow{8}{*}{ICEWS18+H}
 & GNN-QE              & 11.1 & 12.2 & 0.9 & 0.5 & \underline{16.1} & \textbf{26.5} & \underline{19.1} & 3.5 & \textbf{7.6} & 1.1 & 0.4 & \textbf{34.0} \\
 & UltraQuery & 5.3 & 6.3 & 1.2 & 1.2 & 7.0 & 11.7 & 8.8 & 1.3 & 3.3 & 1.2 & 0.8 & 15.9 \\
 & CQD-Beam            & 10.4 & \textbf{16.6} & 2.5 & \textbf{1.5} & 13.0 & 19.5 & 17.1 & \underline{6.7} & \underline{6.8} & \textbf{5.9} & \underline{1.1} & 24.0 \\
 & CQD-Hybrid          & \underline{11.9} & \textbf{16.6} & \underline{2.6} & \textbf{1.5} & 15.0 & \underline{25.5} & 17.5 & 5.8 & \underline{6.8} & \underline{5.6} & 0.9 & \underline{33.2} \\
 & ConE                & 1.2 & 3.5 & 0.9 & 0.9 & 1.2 & 0.5 & 1.2 & 1.6 & 1.1 & 0.9 & 0.6 & 0.3 \\
 & QTO                 & 11.8 & \textbf{16.6} & \underline{2.6} & \underline{1.4} & 15.7 & 25.0 & 18.4 & 6.2 & 6.7 & 4.9 & \underline{1.1} & 31.5 \\
 & CLMPT               & 8.0 & 4.7 & 0.8 & 0.1 & 12.0 & 23.0 & 9.7 & 2.1 & 2.7 & 2.2 & 0.1 & 31.0 \\
 & \ours               & \textbf{12.2} & \underline{16.1} & \textbf{2.9} & 1.3 & \textbf{16.4} & 25.2 & \textbf{20.2} & \textbf{6.9} & 6.3 & \underline{5.6} & \textbf{1.2} & 31.7 \\
\bottomrule
\end{tabular}
\end{table*}
\begin{table*}[t]
\centering
\small
\setlength{\tabcolsep}{5pt}
\caption{MRR(\%) results on negative queries across three Transductive+H benchmarks~\citep{realcomplex}.}
\label{tab:newtrans-n}
\begin{tabular}{ll c ccccc}
\toprule
 &  & avg$_\text{n}$ & 2in & 3in & inp & pin & pni \\
\midrule
\multirow{8}{*}{FB15k-237+H}
 & GNN-QE              & \underline{5.1} & 6.8 & \textbf{6.5} & \underline{3.3} & \textbf{3.7} & 5.0 \\
 & UltraQuery & 3.9 & 5.3 & \underline{5.5} & 2.2 & 2.6 & 3.7 \\
 & CQD-Beam            & 2.5 & 3.3 & 2.6 & 1.2 & 0.6 & 4.9 \\
 & CQD-Hybrid          & 2.4 & 4.7 & 1.6 & 1.3 & 1.0 & 3.2 \\
 & ConE                & 4.0 & 5.1 & 4.9 & \textbf{3.6} & \underline{2.9} & 3.3 \\
 & QTO                 & 4.5 & \underline{10.6} & 3.1 & 1.5 & 2.0 & \underline{5.3} \\
 & CLMPT               & 3.6 & 6.8 & 2.3 & 2.5 & 1.6 & 4.8 \\
 & \ours               & \textbf{6.2} & \textbf{12.5} & 5.4 & 2.1 & 2.1 & \textbf{9.0} \\
\cmidrule(l){1-8}
\multirow{8}{*}{NELL995+H}
 & GNN-QE              & 5.1 & 5.5 & \textbf{6.4} & 4.4 & \textbf{5.8} & 3.3 \\
 & UltraQuery & 4.2 & 4.5 & 5.9 & 3.6 & \underline{4.3} & 2.7 \\
 & CQD-Beam            & 2.9 & 4.2 & 1.5 & 2.6 & 1.5 & 4.9 \\
 & CQD-Hybrid          & 2.9 & 5.1 & 1.2 & 2.4 & 1.4 & 4.3 \\
 & ConE                & 4.7 & 4.6 & \underline{6.0} & \textbf{6.4} & 3.7 & 2.7 \\
 & QTO                 & \underline{5.3} & \underline{10.2} & 2.3 & 2.4 & 3.1 & \textbf{8.4} \\
 & CLMPT               & 4.0 & 6.5 & 2.4 & \underline{4.5} & 4.1 & 2.3 \\
 & \ours               & \textbf{6.4} & \textbf{13.0} & 4.6 & 3.8 & 3.3 & \underline{7.3} \\
\cmidrule(l){1-8}
\multirow{8}{*}{ICEWS18+H}
 & GNN-QE              & 3.3 & \underline{4.5} & 6.9 & 0.8 & 0.9 & \textbf{3.5} \\
 & UltraQuery & 2.4 & 2.3 & 4.8 & \textbf{1.6} & \underline{1.2} & 2.2 \\
 & CQD-Beam            & 1.6 & 1.5 & 2.9 & 0.9 & 0.2 & 2.7 \\
 & CQD-Hybrid          & 1.9 & 1.7 & 4.0 & 1.1 & 0.3 & 2.2 \\
 & ConE                & 1.6 & 1.7 & 2.9 & \underline{1.3} & 1.1 & 0.9 \\
 & QTO                 & \textbf{3.7} & \textbf{4.9} & \textbf{8.7} & 0.9 & \underline{1.2} & \underline{3.0} \\
 & CLMPT               & 0.9 & 1.2 & 2.1 & 0.2 & 0.1 & 1.0 \\
 & \ours               & \underline{3.5} & 4.1 & \underline{8.1} & \underline{1.3} & \textbf{1.3} & 2.9 \\
\bottomrule
\end{tabular}
\end{table*}

\subsection{Results on Semi-Inductive Benchmarks}
Tables~\ref{tab:semi-p} and~\ref{tab:semi-n} report results on nine
Semi-Inductive benchmarks~\citep{npqe}:
106\%, 113\%, 121\%, 133\%, 150\%, 175\%, 217\%, 300\%, and 550\%. The ratio measures the number of entities in the inference KG as a percentage of that in the
training KG. Since \ours is applied zero-shot, its performance remains relatively stable across different ratios.

\begin{table*}[t!]
\centering
\footnotesize
\setlength{\tabcolsep}{5pt}
\caption{Hits@10(\%) results on positive queries across 9 semi-inductive datasets~\citep{npqe}.}
\label{tab:semi-p}
\resizebox*{!}{0.95\textheight}{%
\begin{tabular}{ll c ccccccccc}
\toprule
 &  & avg$_\text{p}$ & 1p & 2p & 3p & 2i & 3i & pi & ip & 2u & up \\
\midrule
\multirow{7}{*}{550\%}
 & Edge-type Heuristic & 11.7 & 15.8 & 10.4 & 11.5 & 13.4 & 16.4 & 12.2 & 9.7 & 6.3 & 9.2 \\
 & NPQE        & 9.6 & 16.3 & 8.4 & 8.8 & 10.8 & 11.5 & 8.8 & 7.7 & 6.8 & 7.0 \\
 & NPQE w/ GNN & 11.1 & 20.1 & 8.3 & 6.2 & 14.0 & 15.5 & 10.5 & 8.7 & 10.3 & 6.6 \\
 & GNN-QE              & 33.1 & 37.7 & 23.4 & 17.0 & 50.7 & 74.9 & 43.3 & 20.4 & 15.1 & 15.4 \\
 & UltraQuery & \underline{53.6} & \underline{70.3} & \underline{40.7} & \underline{28.9} & \underline{79.7} & \underline{90.7} & \underline{63.4} & \underline{48.2} & \underline{33.6} & \underline{26.5} \\
 & SAQE                & 37.9 & 42.7 & 25.2 & 17.8 & 63.7 & 82.0 & 49.2 & 26.5 & 18.3 & 16.4 \\
 & \ours               & \textbf{61.4} & \textbf{77.3} & \textbf{50.7} & \textbf{42.1} & \textbf{83.8} & \textbf{92.5} & \textbf{70.6} & \textbf{56.2} & \textbf{39.5} & \textbf{39.7} \\
\cmidrule(l){1-12}
\multirow{7}{*}{300\%}
 & Edge-type Heuristic & 12.2 & 20.9 & 10.9 & 11.6 & 12.1 & 14.8 & 11.6 & 10.8 & 6.4 & 10.3 \\
 & NPQE        & 10.7 & 19.6 & 9.5 & 9.5 & 11.0 & 12.0 & 9.7 & 9.5 & 7.5 & 8.3 \\
 & NPQE w/ GNN & 17.9 & 31.5 & 13.7 & 8.2 & 24.3 & 27.0 & 18.0 & 13.7 & 13.8 & 10.6 \\
 & GNN-QE              & 42.6 & 50.9 & 32.1 & 26.4 & 65.4 & 78.1 & 49.5 & 35.7 & 21.7 & 23.4 \\
 & UltraQuery & \underline{52.6} & \underline{72.6} & \underline{40.0} & \underline{29.3} & \underline{76.8} & \underline{85.3} & 46.5 & \textbf{59.6} & \underline{33.0} & \underline{29.9} \\
 & SAQE                & 44.7 & 60.3 & 32.0 & 25.9 & 68.6 & 79.8 & \underline{51.1} & 37.4 & 24.0 & 22.8 \\
 & \ours               & \textbf{58.6} & \textbf{79.1} & \textbf{47.4} & \textbf{39.9} & \textbf{81.0} & \textbf{87.8} & \textbf{64.7} & \underline{52.2} & \textbf{38.2} & \textbf{37.2} \\
\cmidrule(l){1-12}
\multirow{7}{*}{217\%}
 & Edge-type Heuristic & 11.4 & 18.8 & 9.9 & 10.2 & 12.1 & 16.1 & 11.9 & 9.8 & 4.8 & 9.4 \\
 & NPQE        & 11.7 & 22.3 & 9.3 & 8.8 & 12.9 & 15.5 & 11.5 & 10.0 & 7.1 & 7.8 \\
 & NPQE w/ GNN & 23.5 & 41.0 & 16.0 & 10.4 & 32.5 & 40.8 & 23.7 & 17.7 & 16.9 & 12.6 \\
 & GNN-QE              & 49.2 & 61.3 & 36.1 & \underline{29.8} & 72.6 & 86.8 & 58.4 & 42.5 & 29.3 & 25.8 \\
 & UltraQuery & \underline{53.7} & \underline{72.7} & \underline{40.4} & 29.0 & \underline{78.2} & \underline{89.2} & \underline{62.4} & \underline{47.9} & \underline{33.5} & \underline{29.9} \\
 & SAQE                & 49.4 & 63.2 & 36.7 & 29.4 & 73.2 & 86.7 & 58.4 & 42.8 & 28.3 & 25.9 \\
 & \ours               & \textbf{59.5} & \textbf{78.7} & \textbf{47.1} & \textbf{39.6} & \textbf{82.1} & \textbf{91.2} & \textbf{68.0} & \textbf{52.7} & \textbf{38.9} & \textbf{37.3} \\
\cmidrule(l){1-12}
\multirow{7}{*}{175\%}
 & Edge-type Heuristic & 10.1 & 17.7 & 8.2 & 9.9 & 10.7 & 13.0 & 9.8 & 8.2 & 5.3 & 8.5 \\
 & NPQE        & 11.2 & 25.5 & 8.2 & 8.4 & 12.4 & 13.9 & 9.9 & 8.7 & 7.0 & 6.8 \\
 & NPQE w/ GNN & 28.6 & 45.9 & 19.2 & 11.5 & 39.9 & 48.8 & 29.4 & 22.6 & 25.3 & 14.6 \\
 & GNN-QE              & 50.7 & 65.4 & 36.3 & 31.6 & 73.8 & 84.3 & 56.5 & 41.5 & \underline{39.3} & 28.0 \\
 & UltraQuery & 50.0 & \underline{72.3} & 35.6 & 25.7 & \underline{74.9} & \underline{84.5} & 57.2 & 42.3 & 32.5 & 25.3 \\
 & SAQE                & \underline{51.8} & 65.9 & \underline{37.9} & \underline{32.4} & 73.7 & 83.9 & \underline{58.7} & \underline{43.9} & \textbf{40.3} & \underline{29.9} \\
 & \ours               & \textbf{55.8} & \textbf{77.9} & \textbf{42.3} & \textbf{35.4} & \textbf{78.8} & \textbf{87.7} & \textbf{63.5} & \textbf{46.9} & 35.9 & \textbf{33.5} \\
\cmidrule(l){1-12}
\multirow{7}{*}{150\%}
 & Edge-type Heuristic & 9.6 & 17.4 & 7.9 & 8.7 & 10.4 & 12.7 & 9.0 & 7.7 & 4.5 & 8.0 \\
 & NPQE        & 10.8 & 22.8 & 8.9 & 8.5 & 11.7 & 12.9 & 9.1 & 9.1 & 6.3 & 7.7 \\
 & NPQE w/ GNN & 25.9 & 48.9 & 17.2 & 9.1 & 36.6 & 43.1 & 25.1 & 19.7 & 21.1 & 12.2 \\
 & GNN-QE              & \underline{49.3} & 69.1 & 35.7 & 29.7 & \underline{73.1} & 81.3 & \underline{52.9} & 38.7 & \textbf{34.3} & \underline{28.7} \\
 & UltraQuery & 47.4 & \underline{72.6} & 32.9 & 23.8 & 73.0 & \underline{81.6} & 52.5 & 37.0 & 28.0 & 25.0 \\
 & SAQE                & 49.1 & 67.2 & \underline{36.8} & \underline{31.0} & 72.1 & 80.6 & 52.1 & \underline{40.0} & \underline{34.0} & 27.9 \\
 & \ours               & \textbf{52.9} & \textbf{78.3} & \textbf{39.0} & \textbf{32.4} & \textbf{77.0} & \textbf{84.1} & \textbf{57.8} & \textbf{42.3} & 33.2 & \textbf{31.6} \\
\cmidrule(l){1-12}
\multirow{7}{*}{133\%}
 & Edge-type Heuristic & 9.0 & 17.7 & 7.3 & 7.1 & 10.1 & 11.8 & 8.0 & 7.5 & 4.3 & 7.0 \\
 & NPQE        & 10.2 & 24.8 & 9.3 & 7.7 & 10.1 & 9.9 & 7.4 & 9.3 & 5.6 & 7.5 \\
 & NPQE w/ GNN & 29.7 & 52.1 & 20.6 & 9.4 & 42.3 & 49.2 & 29.3 & 24.3 & 25.5 & 14.2 \\
 & GNN-QE              & \textbf{51.4} & 69.2 & \textbf{38.7} & \textbf{31.1} & \underline{73.4} & \textbf{79.9} & \underline{53.8} & \textbf{43.7} & \textbf{42.2} & \underline{30.4} \\
 & UltraQuery & 45.1 & \underline{70.5} & 31.7 & 20.8 & 70.3 & 76.4 & 48.9 & 36.0 & 27.6 & 23.4 \\
 & SAQE                & -- & -- & -- & -- & -- & -- & -- & -- & -- & -- \\
 & \ours               & \underline{50.9} & \textbf{76.4} & \underline{38.5} & \underline{30.4} & \textbf{74.9} & \underline{79.8} & \textbf{54.5} & \underline{41.3} & \underline{31.7} & \textbf{30.5} \\
\cmidrule(l){1-12}
\multirow{7}{*}{121\%}
 & Edge-type Heuristic & 8.6 & 23.3 & 6.5 & 6.9 & 7.6 & 9.5 & 6.7 & 6.4 & 3.7 & 6.9 \\
 & NPQE        & 9.6 & 28.0 & 6.5 & 6.1 & 9.2 & 10.7 & 7.8 & 7.1 & 4.9 & 6.0 \\
 & NPQE w/ GNN & 28.0 & 53.6 & 17.1 & 8.4 & 38.0 & 45.9 & 26.7 & 21.9 & 26.1 & 13.9 \\
 & GNN-QE              & \underline{46.2} & \underline{74.2} & \underline{31.1} & \underline{27.2} & 63.4 & 70.5 & \underline{48.1} & \textbf{37.3} & \textbf{38.3} & \underline{25.4} \\
 & UltraQuery & 43.0 & 73.7 & 26.6 & 20.8 & \underline{65.2} & \underline{74.2} & 46.1 & \underline{32.6} & 25.8 & 22.1 \\
 & SAQE                & -- & -- & -- & -- & -- & -- & -- & -- & -- & -- \\
 & \ours               & \textbf{48.3} & \textbf{78.4} & \textbf{32.7} & \textbf{28.5} & \textbf{69.9} & \textbf{78.7} & \textbf{52.3} & \textbf{37.3} & \underline{28.4} & \textbf{28.8} \\
\cmidrule(l){1-12}
\multirow{7}{*}{113\%}
 & Edge-type Heuristic & 7.0 & 15.2 & 4.3 & 5.5 & 8.2 & 10.4 & 6.4 & 4.4 & 3.4 & 5.1 \\
 & NPQE        & 8.1 & 21.5 & 6.4 & 6.4 & 7.8 & 8.6 & 5.9 & 5.9 & 3.8 & 6.3 \\
 & NPQE w/ GNN & 27.2 & 53.6 & 16.0 & 7.3 & 39.2 & 46.7 & 26.2 & 21.1 & 24.0 & 11.0 \\
 & GNN-QE              & \textbf{49.4} & \underline{71.7} & \textbf{34.9} & \textbf{31.3} & \textbf{67.5} & \textbf{74.7} & \textbf{50.7} & \textbf{38.9} & \textbf{44.3} & \textbf{30.9} \\
 & UltraQuery & 38.7 & 68.8 & 22.8 & 17.3 & 60.7 & 68.3 & 39.8 & 27.9 & 23.5 & 19.2 \\
 & SAQE                & -- & -- & -- & -- & -- & -- & -- & -- & -- & -- \\
 & \ours               & \underline{44.0} & \textbf{75.3} & \underline{29.7} & \underline{25.4} & \underline{64.6} & \underline{70.6} & \underline{45.3} & \underline{33.3} & \underline{25.4} & \underline{26.7} \\
\cmidrule(l){1-12}
\multirow{7}{*}{106\%}
 & Edge-type Heuristic & 6.4 & 14.5 & 4.3 & 4.4 & 8.1 & 9.7 & 4.8 & 3.7 & 3.1 & 4.7 \\
 & NPQE        & 7.7 & 19.2 & 5.9 & 7.6 & 8.1 & 9.2 & 4.3 & 4.5 & 4.1 & 6.1 \\
 & NPQE w/ GNN & 31.6 & 54.3 & 21.6 & 7.8 & 44.2 & 51.6 & 28.4 & 27.7 & 35.2 & 14.0 \\
 & GNN-QE              & \textbf{50.4} & \underline{71.9} & \textbf{37.0} & \textbf{32.4} & \textbf{67.9} & \textbf{73.7} & \textbf{48.2} & \textbf{41.8} & \textbf{48.0} & \underline{32.7} \\
 & UltraQuery & 37.0 & 67.9 & 23.2 & 16.6 & 59.3 & 64.3 & 34.2 & 24.5 & 24.3 & 19.1 \\
 & SAQE                & \underline{49.9} & 71.6 & \textbf{37.0} & \underline{32.1} & \underline{67.0} & \underline{73.4} & \underline{47.5} & \underline{41.1} & \underline{46.4} & \textbf{33.2} \\
 & \ours               & 41.0 & \textbf{73.4} & \underline{26.4} & 22.7 & 63.7 & 68.8 & 40.9 & 26.9 & 23.0 & 23.1 \\
\bottomrule
\end{tabular}%
}
\end{table*}

\begin{table*}[t!]
\centering
\footnotesize
\setlength{\tabcolsep}{5pt}
\caption{Hits@10(\%) results on negative queries across 9 semi-inductive datasets~\citep{npqe}.}
\label{tab:semi-n}
\begin{tabular}{ll c ccccc}
\toprule
 &  & avg$_\text{n}$ & 2in & 3in & inp & pin & pni \\
\midrule
\multirow{5}{*}{550\%}
 & Edge-type Heuristic & 5.1 & 3.4 & 3.7 & 11.2 & 3.9 & 3.4 \\
 & GNN-QE              & 15.8 & 13.4 & 26.3 & 17.2 & 13.7 & 8.6 \\
 & UltraQuery & \underline{33.3} & \underline{32.7} & \underline{56.2} & \underline{29.3} & \underline{23.9} & \underline{24.3} \\
 & SAQE                & 17.7 & 15.7 & 32.1 & 17.6 & 13.8 & 11.0 \\
 & \ours               & \textbf{40.6} & \textbf{38.5} & \textbf{61.4} & \textbf{41.5} & \textbf{35.9} & \textbf{25.7} \\
\cmidrule(l){1-8}
\multirow{5}{*}{300\%}
 & Edge-type Heuristic & 5.8 & 3.6 & 4.1 & 11.2 & 5.1 & 5.0 \\
 & GNN-QE              & 22.4 & 19.3 & 33.1 & 24.6 & 21.3 & 13.7 \\
 & UltraQuery & \underline{31.2} & \underline{31.5} & \underline{46.7} & \underline{28.1} & \underline{25.0} & \textbf{24.5} \\
 & SAQE                & 21.6 & 18.5 & 33.8 & 24.7 & 18.0 & 12.9 \\
 & \ours               & \textbf{34.8} & \textbf{35.2} & \textbf{49.0} & \textbf{37.9} & \textbf{30.3} & \underline{21.5} \\
\cmidrule(l){1-8}
\multirow{5}{*}{217\%}
 & Edge-type Heuristic & 5.4 & 2.9 & 4.7 & 10.2 & 4.5 & 4.6 \\
 & GNN-QE              & 30.1 & 26.7 & 47.4 & \underline{30.3} & 22.7 & 23.3 \\
 & UltraQuery & \underline{33.7} & \underline{32.5} & \underline{52.4} & 29.7 & \underline{27.6} & \textbf{26.1} \\
 & SAQE                & 29.5 & 26.4 & 46.9 & 29.2 & 22.9 & 22.3 \\
 & \ours               & \textbf{38.4} & \textbf{37.8} & \textbf{58.4} & \textbf{39.1} & \textbf{32.9} & \underline{23.9} \\
\cmidrule(l){1-8}
\multirow{5}{*}{175\%}
 & Edge-type Heuristic & 4.1 & 2.6 & 2.9 & 8.4 & 3.8 & 2.7 \\
 & GNN-QE              & \underline{33.6} & \underline{33.3} & 46.4 & 29.2 & \underline{24.9} & \textbf{34.0} \\
 & UltraQuery & 29.7 & 30.4 & 46.2 & 25.2 & 23.3 & 23.6 \\
 & SAQE                & \textbf{34.8} & \textbf{34.7} & \underline{47.2} & \underline{30.1} & \textbf{28.7} & \underline{33.4} \\
 & \ours               & 33.4 & 32.5 & \textbf{51.9} & \textbf{33.6} & \textbf{28.7} & 20.5 \\
\cmidrule(l){1-8}
\multirow{5}{*}{150\%}
 & Edge-type Heuristic & 4.4 & 2.8 & 3.6 & 8.7 & 4.2 & 2.5 \\
 & GNN-QE              & \underline{30.5} & 28.3 & \underline{40.1} & \underline{27.8} & \textbf{27.7} & \underline{27.7} \\
 & UltraQuery & 25.6 & 25.1 & 39.3 & 24.2 & 20.7 & 18.6 \\
 & SAQE                & \textbf{31.3} & \textbf{29.4} & 39.1 & \underline{27.8} & \underline{27.4} & \textbf{28.7} \\
 & \ours               & 29.1 & \underline{29.0} & \textbf{40.8} & \textbf{31.9} & 25.3 & 18.4 \\
\cmidrule(l){1-8}
\multirow{5}{*}{133\%}
 & Edge-type Heuristic & 3.8 & 2.6 & 2.9 & 7.4 & 3.8 & 2.5 \\
 & GNN-QE              & \textbf{34.1} & \textbf{35.6} & \textbf{40.3} & \textbf{27.8} & \textbf{28.6} & \textbf{38.1} \\
 & UltraQuery & 23.7 & 24.5 & \underline{33.6} & 20.8 & 21.4 & \underline{18.4} \\
 & SAQE                & -- & -- & -- & -- & -- & -- \\
 & \ours               & \underline{24.4} & \underline{25.6} & 30.4 & \underline{27.0} & \underline{22.1} & 16.7 \\
\cmidrule(l){1-8}
\multirow{5}{*}{121\%}
 & Edge-type Heuristic & 3.7 & 2.2 & 2.4 & 7.2 & 3.5 & 3.0 \\
 & GNN-QE              & \textbf{29.1} & \textbf{30.5} & 35.2 & \underline{25.5} & \textbf{21.8} & \textbf{32.6} \\
 & UltraQuery & 23.2 & 22.9 & \textbf{36.5} & 20.4 & 18.7 & \underline{17.5} \\
 & SAQE                & -- & -- & -- & -- & -- & -- \\
 & \ours               & \underline{24.6} & \underline{23.7} & \underline{36.2} & \textbf{27.6} & \underline{20.5} & 15.0 \\
\cmidrule(l){1-8}
\multirow{5}{*}{113\%}
 & Edge-type Heuristic & 2.4 & 1.1 & 2.4 & 4.2 & 2.9 & 1.6 \\
 & GNN-QE              & \textbf{33.9} & \textbf{36.8} & \textbf{39.5} & \textbf{23.7} & \textbf{29.6} & \textbf{39.8} \\
 & UltraQuery & \underline{19.2} & \underline{20.3} & \underline{29.7} & 14.0 & 17.5 & \underline{14.5} \\
 & SAQE                & -- & -- & -- & -- & -- & -- \\
 & \ours               & 19.1 & 19.4 & 22.6 & \underline{20.3} & \underline{19.8} & 13.4 \\
\cmidrule(l){1-8}
\multirow{5}{*}{106\%}
 & Edge-type Heuristic & 3.0 & 2.8 & 2.2 & 4.4 & 2.6 & 2.9 \\
 & GNN-QE              & \underline{37.7} & \underline{39.6} & \textbf{43.2} & \textbf{25.3} & \underline{31.1} & \textbf{49.4} \\
 & UltraQuery & 16.3 & 18.9 & 22.0 & 13.1 & 14.5 & 12.8 \\
 & SAQE                & \textbf{37.8} & \textbf{39.8} & \underline{42.8} & \underline{23.9} & \textbf{33.6} & \underline{48.8} \\
 & \ours               & 17.1 & 16.4 & 21.0 & 16.9 & 16.2 & 14.8 \\
\bottomrule
\end{tabular}
\end{table*}

\subsection{Results on Fully-Inductive Benchmarks}
Tables~\ref{tab:fully-p} and~\ref{tab:fully-n} report results on all 11
fully-inductive benchmarks~\citep{ultraquery}: Art, Award, Education,
Health, Infrastructure, Location, Organization, People, Science, Sport,
and Taxonomy. \ours's consistent gains over UltraQuery~\citep{ultraquery}
across these benchmarks demonstrate effective zero-shot transfer to KGs
with entirely different entities and relations.

\begin{table*}[t]
\centering
\small
\setlength{\tabcolsep}{5pt}
\caption{MRR(\%) results on positive queries across 11 fully-inductive datasets~\citep{ultraquery}.}
\label{tab:fully-p}
\begin{tabular}{ll c ccccccccc}
\toprule
 &  & avg$_\text{p}$ & 1p & 2p & 3p & 2i & 3i & pi & ip & 2u & up \\
\midrule
\multirow{2}{*}{Art}
 & UltraQuery & \underline{24.8} & \underline{23.5} & \underline{5.9} & \underline{5.7} & \underline{51.3} & \underline{72.6} & \underline{38.3} & \underline{17.2} & \underline{4.7} & \underline{4.2} \\
 & \ours               & \textbf{35.8} & \textbf{35.3} & \textbf{17.7} & \textbf{17.9} & \textbf{60.5} & \textbf{78.5} & \textbf{48.2} & \textbf{34.3} & \textbf{14.3} & \textbf{15.9} \\
\cmidrule(l){1-12}
\multirow{2}{*}{Award}
 & UltraQuery & \underline{22.4} & \underline{13.8} & \underline{6.4} & \underline{3.1} & \underline{46.0} & \textbf{72.1} & \underline{31.9} & \underline{17.2} & \underline{7.7} & \underline{3.3} \\
 & \ours               & \textbf{32.6} & \textbf{30.9} & \textbf{21.0} & \textbf{16.0} & \textbf{50.4} & \underline{69.6} & \textbf{36.4} & \textbf{31.1} & \textbf{22.3} & \textbf{15.3} \\
\cmidrule(l){1-12}
\multirow{2}{*}{Education}
 & UltraQuery & \underline{24.0} & \underline{16.5} & \underline{8.8} & \underline{6.2} & \underline{51.8} & \underline{85.0} & \underline{27.2} & \underline{10.4} & \underline{5.3} & \underline{5.1} \\
 & \ours               & \textbf{30.0} & \textbf{24.4} & \textbf{17.1} & \textbf{15.8} & \textbf{56.4} & \textbf{86.2} & \textbf{29.0} & \textbf{22.6} & \textbf{11.0} & \textbf{7.8} \\
\cmidrule(l){1-12}
\multirow{2}{*}{Health}
 & UltraQuery & \underline{42.1} & \underline{65.3} & \underline{18.3} & \underline{23.0} & \underline{77.3} & \underline{87.8} & \underline{32.4} & \underline{19.2} & \underline{48.3} & \underline{7.0} \\
 & \ours               & \textbf{51.1} & \textbf{70.9} & \textbf{32.2} & \textbf{43.4} & \textbf{82.4} & \textbf{89.6} & \textbf{37.6} & \textbf{28.1} & \textbf{53.6} & \textbf{22.2} \\
\cmidrule(l){1-12}
\multirow{2}{*}{Infrastructure}
 & UltraQuery & \underline{39.1} & \underline{53.0} & \underline{20.8} & \underline{18.0} & \underline{66.5} & \underline{83.0} & \underline{45.5} & \underline{26.0} & \underline{24.5} & \underline{15.0} \\
 & \ours               & \textbf{59.9} & \textbf{72.2} & \textbf{50.6} & \textbf{47.1} & \textbf{80.4} & \textbf{89.6} & \textbf{60.8} & \textbf{54.2} & \textbf{44.9} & \textbf{39.6} \\
\cmidrule(l){1-12}
\multirow{2}{*}{Location}
 & UltraQuery & \underline{56.6} & \underline{89.7} & \underline{39.4} & \underline{13.3} & \underline{84.8} & \textbf{87.2} & \underline{67.8} & \underline{46.5} & \underline{57.0} & \underline{24.0} \\
 & \ours               & \textbf{69.7} & \textbf{92.0} & \textbf{57.2} & \textbf{45.3} & \textbf{86.1} & \underline{86.6} & \textbf{73.6} & \textbf{65.2} & \textbf{78.4} & \textbf{43.1} \\
\cmidrule(l){1-12}
\multirow{2}{*}{Organization}
 & UltraQuery & \underline{19.4} & \underline{10.3} & \underline{4.9} & \underline{2.2} & \underline{35.5} & \textbf{76.5} & \underline{27.5} & \underline{11.3} & \underline{5.1} & \underline{1.5} \\
 & \ours               & \textbf{24.2} & \textbf{16.3} & \textbf{12.8} & \textbf{9.3} & \textbf{38.2} & \underline{69.1} & \textbf{30.9} & \textbf{20.7} & \textbf{11.7} & \textbf{8.6} \\
\cmidrule(l){1-12}
\multirow{2}{*}{People}
 & UltraQuery & \underline{37.1} & \underline{58.1} & \underline{12.6} & \underline{5.7} & \underline{73.6} & \underline{87.1} & \underline{53.4} & \underline{19.3} & \underline{14.8} & \underline{9.1} \\
 & \ours               & \textbf{54.6} & \textbf{75.8} & \textbf{35.9} & \textbf{31.9} & \textbf{85.9} & \textbf{94.1} & \textbf{68.6} & \textbf{51.0} & \textbf{23.1} & \textbf{25.4} \\
\cmidrule(l){1-12}
\multirow{2}{*}{Science}
 & UltraQuery & \underline{23.8} & \underline{24.3} & \underline{9.2} & \underline{13.8} & \underline{53.5} & \underline{69.1} & \underline{21.4} & \underline{10.3} & \underline{9.5} & \underline{3.3} \\
 & \ours               & \textbf{31.4} & \textbf{40.4} & \textbf{17.3} & \textbf{22.1} & \textbf{60.0} & \textbf{69.7} & \textbf{25.8} & \textbf{19.8} & \textbf{18.3} & \textbf{9.2} \\
\cmidrule(l){1-12}
\multirow{2}{*}{Sport}
 & UltraQuery & \underline{25.4} & \underline{29.4} & \underline{8.4} & \underline{12.9} & \underline{44.5} & \underline{56.5} & \underline{35.4} & \underline{18.9} & \underline{10.0} & \underline{12.3} \\
 & \ours               & \textbf{29.6} & \textbf{33.8} & \textbf{13.5} & \textbf{15.3} & \textbf{48.8} & \textbf{60.3} & \textbf{40.0} & \textbf{27.4} & \textbf{14.8} & \textbf{12.6} \\
\cmidrule(l){1-12}
\multirow{2}{*}{Taxonomy}
 & UltraQuery & \underline{29.0} & \underline{37.7} & \underline{9.6} & \underline{11.4} & \underline{55.8} & \textbf{76.6} & \underline{36.0} & \underline{15.6} & \underline{11.3} & \underline{7.3} \\
 & \ours               & \textbf{36.0} & \textbf{43.0} & \textbf{16.9} & \textbf{23.9} & \textbf{59.1} & \underline{76.5} & \textbf{44.8} & \textbf{24.3} & \textbf{18.6} & \textbf{16.8} \\
\bottomrule
\end{tabular}
\end{table*}
\begin{table*}[t]
\centering
\small
\setlength{\tabcolsep}{5pt}
\caption{MRR(\%) results on queries containing negation across 11 fully-inductive datasets~\citep{ultraquery}.}
\label{tab:fully-n}
\begin{tabular}{ll c ccccc}
\toprule
 &  & avg$_\text{n}$ & 2in & 3in & inp & pin & pni \\
\midrule
\multirow{2}{*}{Art}
 & UltraQuery & \underline{8.4} & \underline{3.4} & \underline{28.4} & \underline{4.2} & \underline{3.0} & \underline{2.9} \\
 & \ours               & \textbf{19.0} & \textbf{13.2} & \textbf{42.7} & \textbf{14.2} & \textbf{12.7} & \textbf{12.2} \\
\cmidrule(l){1-8}
\multirow{2}{*}{Award}
 & UltraQuery & \underline{14.9} & \underline{13.5} & \underline{45.1} & \underline{4.1} & \underline{3.2} & \underline{8.4} \\
 & \ours               & \textbf{24.5} & \textbf{24.2} & \textbf{48.7} & \textbf{16.5} & \textbf{17.1} & \textbf{15.8} \\
\cmidrule(l){1-8}
\multirow{2}{*}{Education}
 & UltraQuery & \underline{15.1} & \underline{6.3} & \underline{54.2} & \underline{6.2} & \underline{4.4} & \underline{4.4} \\
 & \ours               & \textbf{20.5} & \textbf{13.1} & \textbf{60.7} & \textbf{8.9} & \textbf{9.2} & \textbf{10.5} \\
\cmidrule(l){1-8}
\multirow{2}{*}{Health}
 & UltraQuery & \underline{47.2} & \underline{54.7} & \underline{79.2} & \underline{40.2} & \underline{30.5} & \underline{31.6} \\
 & \ours               & \textbf{55.3} & \textbf{59.5} & \textbf{84.8} & \textbf{50.2} & \textbf{44.4} & \textbf{37.8} \\
\cmidrule(l){1-8}
\multirow{2}{*}{Infrastructure}
 & UltraQuery & \underline{26.0} & \underline{20.0} & \underline{52.1} & \underline{24.5} & \underline{18.4} & \underline{14.9} \\
 & \ours               & \textbf{47.1} & \textbf{43.5} & \textbf{67.3} & \textbf{45.7} & \textbf{41.5} & \textbf{37.5} \\
\cmidrule(l){1-8}
\multirow{2}{*}{Location}
 & UltraQuery & \underline{38.6} & \underline{50.4} & \underline{48.6} & \underline{35.3} & \underline{27.3} & \underline{31.6} \\
 & \ours               & \textbf{54.7} & \textbf{71.5} & \textbf{60.3} & \textbf{50.3} & \textbf{43.3} & \textbf{47.9} \\
\cmidrule(l){1-8}
\multirow{2}{*}{Organization}
 & UltraQuery & \underline{10.7} & \underline{7.7} & \underline{35.0} & \underline{2.8} & \underline{3.5} & \underline{4.3} \\
 & \ours               & \textbf{16.7} & \textbf{14.0} & \textbf{41.7} & \textbf{8.2} & \textbf{10.4} & \textbf{9.0} \\
\cmidrule(l){1-8}
\multirow{2}{*}{People}
 & UltraQuery & \underline{21.5} & \underline{15.6} & \underline{59.2} & \underline{14.0} & \underline{7.5} & \underline{11.1} \\
 & \ours               & \textbf{37.9} & \textbf{25.7} & \textbf{82.5} & \textbf{37.4} & \textbf{24.7} & \textbf{19.2} \\
\cmidrule(l){1-8}
\multirow{2}{*}{Science}
 & UltraQuery & \underline{9.6} & \underline{8.3} & \underline{21.0} & \underline{9.1} & \underline{4.6} & \underline{5.1} \\
 & \ours               & \textbf{16.9} & \textbf{15.5} & \textbf{28.8} & \textbf{17.5} & \textbf{13.9} & \textbf{8.8} \\
\cmidrule(l){1-8}
\multirow{2}{*}{Sport}
 & UltraQuery & \underline{18.5} & \underline{12.6} & \underline{50.1} & \underline{10.1} & \underline{11.6} & \underline{8.2} \\
 & \ours               & \textbf{20.9} & \textbf{16.3} & \textbf{53.2} & \textbf{11.7} & \textbf{11.7} & \textbf{11.5} \\
\cmidrule(l){1-8}
\multirow{2}{*}{Taxonomy}
 & UltraQuery & \underline{18.4} & \underline{12.2} & \underline{39.4} & \underline{13.4} & \underline{17.7} & \underline{9.5} \\
 & \ours               & \textbf{29.6} & \textbf{19.6} & \textbf{50.6} & \textbf{19.0} & \textbf{30.0} & \textbf{28.8} \\
\bottomrule
\end{tabular}
\end{table*}

\clearpage

\section{Detailed Results on Diverse Query Structures}
\label{app:extend}

We report detailed results on diverse query structures
(\S~\ref{sec:extended}), including additional baselines and results
broken down by query type. The baselines include
Query2Box~\citep{q2b}, BetaE~\citep{betae}, ConE~\citep{cone},
CQD-Beam~\citep{cqd}, CQD-CO~\citep{cqd}, BiQE~\citep{biqe},
LogicE~\citep{logice}, LMPNN~\citep{lmpnn}, FIT~\citep{fit},
NS3(M)~\citep{ns3}, NS3(J)~\citep{ns3},
UltraQuery~\citep{ultraquery}, Query2Box (DAGE)~\citep{dage},
BetaE (DAGE)~\citep{dage}, and ConE (DAGE)~\citep{dage}.

Following the standard practice, we report MRR (\%) for the DAG benchmarks~\citep{dage} and
EFO$_\text{k}$-CQA queries with one free variable~\citep{efok}, and
Hits@10 (\%) for the EFO$_3$-Small benchmarks~\citep{ns3} and
EFO$_\text{k}$-CQA queries with two free variables. For queries with multiple free variables, we rank candidate tuples by the sum of the log probabilities assigned to their constituent values across free variables. ``--'' denotes an unavailable result.

\paragraph{Path Decomposition for UltraQuery.} All UltraQuery results in these experimental settings use path decomposition ($^\ddagger$). For each free variable, we enumerate all simple paths from the anchor entities to that
variable in the original query and evaluate each path independently
using UltraQuery. Predictions from multiple paths are then combined
using UltraQuery's original intersection operator.

\subsection{Results on DAG Benchmarks}
Table~\ref{tab:dag-easy} reports results on four DAG benchmarks~\citep{dage}:
FB15k-237-DAG-Easy, NELL-DAG-Easy, FB15k-237-DAG-Hard, and
NELL-DAG-Hard. \ours achieves the highest average performance in all
four settings, demonstrating its ability to model dependencies between
intermediate variables without decomposing the query into independent paths.

\begin{table*}[t]
\centering
\small
\setlength{\tabcolsep}{3pt}
\renewcommand{\arraystretch}{1.0}
\caption{MRR(\%) results on four DAG benchmarks~\citep{dage}. avg. averages all six query types, while avg$_\text{p}$ averages the five positive types. $^\ddagger$ indicates that the path decomposition is applied.}
\label{tab:dag-easy}
\label{tab:dag-hard}
\begin{tabular}{@{}lcccccccc@{}}
\toprule
Model & avg & avg$_\text{p}$ & p2s & p3s & p2sp & i2s & u2s & in2s \\
\midrule
\multicolumn{9}{@{}l}{\textit{NELL-DAG-Easy}} \\
\addlinespace[2pt]
Query2Box & - & 21.2 & 20.5 & 34.0 & 0.1 & 23.3 & 28.2 & - \\
Query2Box (DAGE) & - & \underline{42.4} & \underline{37.6} & 49.4 & \underline{41.7} & \underline{40.6} & \underline{42.8} & - \\
BetaE & 19.8 & 18.3 & 15.3 & 28.8 & 13.1 & 17.7 & 16.7 & 27.3 \\
BetaE (DAGE) & \underline{40.2} & 41.3 & 36.9 & 57.1 & 35.0 & 39.9 & 37.8 & \underline{34.7} \\
ConE & 26.7 & 26.5 & 23.6 & 39.4 & 19.5 & 25.3 & 25.0 & 27.7 \\
ConE (DAGE) & 39.1 & 40.2 & 33.5 & \underline{57.4} & 38.4 & 37.9 & 33.7 & 33.9 \\
CQD-Beam & - & 22.3 & 22.6 & 44.8 & 17.5 & 24.9 & 1.6 & - \\
BiQE & - & - & 20.7 & 45.4 & 20.8 & 28.4 & - & - \\
UltraQuery$^\ddagger$ & 37.6 & 38.8 & 35.3 & 56.7 & 24.2 & 39.1 & 38.6 & 31.8 \\
\ours & \textbf{51.1} & \textbf{52.1} & \textbf{46.0} & \textbf{61.3} & \textbf{55.2} & \textbf{52.4} & \textbf{45.6} & \textbf{46.2} \\
\midrule
\multicolumn{9}{@{}l}{\textit{NELL-DAG-Hard}} \\
\addlinespace[2pt]
Query2Box & - & 6.7 & 7.5 & 5.2 & 0.1 & 8.5 & 12.3 & - \\
Query2Box (DAGE) & - & 24.2 & 25.4 & 20.1 & 21.3 & 24.9 & 29.2 & - \\
BetaE & 15.5 & 13.0 & 14.4 & 16.2 & 8.0 & 13.3 & 13.0 & 28.2 \\
BetaE (DAGE) & 27.5 & 26.3 & 27.7 & 32.3 & 16.4 & 26.1 & 29.2 & 33.6 \\
ConE & 20.4 & 18.6 & 20.3 & 18.9 & 12.0 & 19.6 & 22.3 & 29.5 \\
ConE (DAGE) & \underline{31.2} & \underline{30.7} & \underline{30.7} & \textbf{38.4} & \underline{24.8} & \underline{28.4} & \underline{31.1} & \underline{34.1} \\
CQD-Beam & - & 11.9 & 12.3 & 21.7 & 10.8 & 12.7 & 2.2 & - \\
BiQE & - & - & 13.6 & 19.5 & 12.0 & 15.4 & - & - \\
UltraQuery$^\ddagger$ & 27.1 & 27.0 & 27.5 & 34.7 & 15.9 & 27.4 & 29.7 & 27.3 \\
\ours & \textbf{36.9} & \textbf{34.9} & \textbf{34.5} & \underline{36.8} & \textbf{32.1} & \textbf{36.2} & \textbf{35.0} & \textbf{46.7} \\
\midrule
\multicolumn{9}{@{}l}{\textit{FB15k-237-DAG-Easy}} \\
\addlinespace[2pt]
Query2Box & - & 7.8 & 6.8 & 11.6 & 9.3 & 6.5 & 4.6 & - \\
Query2Box (DAGE) & - & \underline{8.5} & \textbf{7.4} & 12.6 & 10.1 & \underline{7.3} & \textbf{5.0} & - \\
BetaE & 5.5 & 5.6 & 4.8 & 8.2 & 7.5 & 5.0 & 2.7 & 4.5 \\
BetaE (DAGE) & 7.6 & 7.8 & 6.3 & 12.1 & 9.6 & 6.7 & 4.1 & \underline{6.6} \\
ConE & 6.1 & 6.3 & 4.9 & 9.2 & 8.9 & 5.5 & 3.1 & 4.8 \\
ConE (DAGE) & \underline{8.1} & \underline{8.5} & \underline{6.9} & 11.7 & \underline{12.4} & 6.9 & \underline{4.8} & 6.1 \\
CQD-Beam & - & 4.5 & 4.3 & 8.7 & 5.6 & 3.7 & 0.1 & - \\
BiQE & - & - & 2.1 & 2.7 & 4.1 & 5.7 & - & - \\
UltraQuery$^\ddagger$ & 7.2 & 7.6 & 5.3 & \underline{13.2} & 10.9 & 5.8 & 2.8 & 5.1 \\
\ours & \textbf{8.5} & \textbf{8.6} & 6.1 & \textbf{13.9} & \textbf{12.9} & \textbf{7.8} & 2.5 & \textbf{7.6} \\
\midrule
\multicolumn{9}{@{}l}{\textit{FB15k-237-DAG-Hard}} \\
\addlinespace[2pt]
Query2Box & - & 4.5 & 4.3 & 2.6 & 7.2 & 4.6 & 3.6 & - \\
Query2Box (DAGE) & - & 5.0 & 4.8 & 2.8 & 7.9 & 5.3 & \textbf{4.4} & - \\
BetaE & 3.7 & 3.6 & 3.6 & 1.6 & 6.4 & 3.9 & 2.4 & 4.3 \\
BetaE (DAGE) & 4.9 & 4.6 & 4.9 & 1.7 & 8.3 & 4.8 & 3.5 & \underline{6.1} \\
ConE & 4.2 & 4.1 & 3.5 & 2.3 & 7.4 & 4.2 & 2.9 & 4.7 \\
ConE (DAGE) & 5.1 & 5.1 & 4.8 & 2.1 & 9.7 & 4.8 & \underline{4.2} & 5.3 \\
CQD-Beam & - & 2.3 & 2.7 & 1.6 & 4.6 & 2.4 & 0.1 & - \\
BiQE & - & - & 3.1 & 2.0 & 3.4 & 1.9 & - & - \\
UltraQuery$^\ddagger$ & \underline{7.9} & \underline{8.3} & \underline{5.5} & \underline{15.9} & \underline{11.3} & \underline{6.0} & 2.8 & 5.7 \\
\ours & \textbf{9.4} & \textbf{9.6} & \textbf{6.1} & \textbf{18.1} & \textbf{13.1} & \textbf{8.2} & 2.5 & \textbf{8.3} \\
\bottomrule
\end{tabular}
\end{table*}

\subsection{Results on EFO$_\text{k}$-CQA Benchmarks}
Tables~\ref{tab:fb15k-237-efok-1} and~\ref{tab:nell-efok-1} report
single-free-variable results, while Table~\ref{tab:fb15k-237-efok-2}
reports two-free-variable results on the EFO$_\text{k}$-CQA
benchmarks~\citep{efok}: FB15k-237-EFO$_\text{k}$-CQA and
NELL-EFO$_\text{k}$-CQA. Following prior work, the Avg score is
computed as a micro average across query counts.  The grouped columns further distinguish $e$, the number of existential variables, and three query-graph structures. SDAG denotes a simple directed acyclic graph, Multi denotes a multi-edge structure in which multiple
relation edges can connect the same pair of terms, and Cyclic denotes a
query graph containing a cycle.

\ours{} achieves the highest overall average on both benchmarks, demonstrating its ability to handle queries with multiple edges and cycles while preserving dependencies between variables.

\begin{table*}[t]
\centering
\caption{MRR(\%) results of queries with one free variable on FB15k-237-EFO$_\text{k}$-CQA~\citep{efok}. We denote $e$ as the number of existential variables and $c$ as the number of constant entities. SDAG represents the Simple Directed Acyclic Graph, Multi for multigraph, and Cyclic for the cyclic graph. $\mathrm{Avg}$(c) and $\mathrm{Avg}$(e) are the average scores of queries with the number of constant entities / existential variables
fixed. $^\ddagger$ indicates that the path decomposition is applied.}
\label{tab:fb15k-237-efok-1}
\resizebox{\linewidth}{!}{%
\begin{tabular}{llcccccccc}
\toprule
\multirow{2}{*}{Model} & \multirow{2}{*}{$c$} & $e{=}0$ & \multicolumn{2}{c}{$e{=}1$} & \multicolumn{3}{c}{$e{=}2$} & \multirow{2}{*}{$\mathrm{Avg}(c)$} & \multirow{2}{*}{$\mathrm{Avg}$} \\
\cmidrule(lr){3-3} \cmidrule(lr){4-5} \cmidrule(lr){6-8}
 & & SDAG & SDAG & Multi & SDAG & Multi & Cyclic & & \\
\midrule
\multirow{4}{*}{BetaE}
 & 1 & 16.2 & 17.9 & 10.9 & 10.6 & 8.5 & 16.5 & 11.1 & \multirow{4}{*}{20.7} \\
 & 2 & 35.6 & 20.2 & 19.1 & 15.7 & 15.7 & 27.1 & 17.8 & \\
 & 3 & 53.3 & 32.4 & 33.1 & 21.7 & 21.6 & 37.4 & 24.8 & \\
\cmidrule(lr){2-9}
 & $\mathrm{Avg}(e)$ & 37.4 & 25.7 & 23.5 & 18.8 & 18.1 & 30.5 & & \\
\midrule
\multirow{4}{*}{LogicE}
 & 1 & 17.4 & 19.0 & 11.5 & 11.0 & 8.5 & 16.8 & 11.5 & \multirow{4}{*}{21.3} \\
 & 2 & 36.7 & 21.2 & 19.8 & 16.5 & 16.1 & 27.3 & 18.4 & \\
 & 3 & 55.5 & 34.6 & 34.5 & 22.3 & 22.0 & 37.5 & 25.4 & \\
\cmidrule(lr){2-9}
 & $\mathrm{Avg}(e)$ & 38.9 & 27.3 & 24.5 & 19.4 & 18.5 & 30.6 & & \\
\midrule
\multirow{4}{*}{ConE}
 & 1 & 18.6 & 19.9 & 11.8 & 11.4 & 9.3 & 18.7 & 12.3 & \multirow{4}{*}{23.1} \\
 & 2 & 39.1 & 22.4 & 20.8 & 18.1 & 17.6 & 30.7 & 20.1 & \\
 & 3 & 58.8 & 36.4 & 37.0 & 24.6 & 23.8 & 41.7 & 27.6 & \\
\cmidrule(lr){2-9}
 & $\mathrm{Avg}(e)$ & 41.4 & 28.7 & 26.0 & 21.3 & 20.1 & 34.2 & & \\
\midrule
\multirow{4}{*}{CQD-CO}
 & 1 & \textbf{22.2} & 19.5 & 9.0 & 9.2 & 6.4 & 15.6 & 10.0 & \multirow{4}{*}{21.9} \\
 & 2 & 35.3 & 20.1 & 19.1 & 16.4 & 16.2 & 27.6 & 18.4 & \\
 & 3 & 40.3 & 32.9 & 34.3 & 24.4 & 24.0 & 40.2 & 26.8 & \\
\cmidrule(lr){2-9}
 & $\mathrm{Avg}(e)$ & 33.9 & 26.2 & 23.7 & 20.5 & 19.4 & 31.9 & & \\
\midrule
\multirow{4}{*}{LMPNN}
 & 1 & 20.5 & 21.4 & 11.2 & 11.6 & 8.7 & 17.0 & 11.9 & \multirow{4}{*}{20.5} \\
 & 2 & 42.0 & 22.6 & 18.5 & 16.5 & 14.9 & 26.5 & 17.9 & \\
 & 3 & 62.3 & 35.9 & 31.6 & 22.1 & 19.8 & 35.5 & 24.0 & \\
\cmidrule(lr){2-9}
 & $\mathrm{Avg}(e)$ & 44.2 & 28.8 & 22.7 & 19.4 & 16.9 & 29.4 & & \\
\midrule
\multirow{4}{*}{FIT}
 & 1 & \textbf{22.2} & \underline{25.0} & \textbf{17.4} & \underline{13.9} & \underline{11.7} & \underline{23.3} & \underline{15.6} & \multirow{4}{*}{\underline{30.3}} \\
 & 2 & \underline{45.3} & \underline{29.6} & \underline{28.5} & \underline{23.8} & \underline{24.3} & 35.5 & \underline{26.5} & \\
 & 3 & 64.5 & \underline{44.8} & \underline{45.4} & \underline{33.3} & \underline{33.5} & 44.4 & \underline{36.2} & \\
\cmidrule(lr){2-9}
 & $\mathrm{Avg}(e)$ & \underline{46.7} & \underline{36.2} & \underline{33.6} & \underline{28.6} & \underline{27.9} & 37.9 & & \\
\midrule
\multirow{4}{*}{UltraQuery$^\ddagger$}
 & 1 & 16.4 & 18.2 & 9.4 & 11.0 & 9.1 & 20.5 & 11.8 & \multirow{4}{*}{27.2} \\
 & 2 & 42.7 & 24.8 & 23.2 & 19.8 & 20.6 & \underline{36.1} & 23.0 & \\
 & 3 & \underline{66.5} & 40.0 & 43.7 & 29.3 & 30.3 & \underline{48.9} & 33.5 & \\
\cmidrule(lr){2-9}
 & $\mathrm{Avg}(e)$ & 45.1 & 31.0 & 29.2 & 24.6 & 24.6 & \underline{39.9} & & \\
\midrule
\multirow{4}{*}{\ours}
 & 1 & \underline{22.1} & \textbf{26.5} & \underline{16.9} & \textbf{16.9} & \textbf{13.6} & \textbf{25.2} & \textbf{17.3} & \multirow{4}{*}{\textbf{33.0}} \\
 & 2 & \textbf{46.6} & \textbf{31.3} & \textbf{30.0} & \textbf{26.0} & \textbf{26.1} & \textbf{40.2} & \textbf{28.6} & \\
 & 3 & \textbf{69.1} & \textbf{47.1} & \textbf{48.7} & \textbf{36.1} & \textbf{35.9} & \textbf{54.1} & \textbf{39.4} & \\
\cmidrule(lr){2-9}
 & $\mathrm{Avg}(e)$ & \textbf{48.9} & \textbf{38.1} & \textbf{35.4} & \textbf{31.1} & \textbf{30.1} & \textbf{44.7} & & \\
\bottomrule
\end{tabular}%
}
\end{table*}
\begin{table*}[t]
\centering
\caption{MRR(\%) results of queries with one free variable on NELL995-EFO$_\text{k}$-CQA~\citep{efok}. The notation of $e$, $c$, SDAG, Multi, Cyclic, $\mathrm{Avg}(c)$ and $\mathrm{Avg}(e)$ are the same as Table~\ref{tab:fb15k-237-efok-1}. $^\ddagger$ indicates that the path decomposition is applied.}
\label{tab:nell-efok-1}
\resizebox{\linewidth}{!}{%
\begin{tabular}{llcccccccc}
\toprule
\multirow{2}{*}{Model} & \multirow{2}{*}{$c$} & $e{=}0$ & \multicolumn{2}{c}{$e{=}1$} & \multicolumn{3}{c}{$e{=}2$} & \multirow{2}{*}{$\mathrm{Avg}(c)$} & \multirow{2}{*}{$\mathrm{Avg}$} \\
\cmidrule(lr){3-3} \cmidrule(lr){4-5} \cmidrule(lr){6-8}
 & & SDAG & SDAG & Multi & SDAG & Multi & Cyclic & & \\
\midrule
\multirow{4}{*}{BetaE}
 & 1 & 13.9 & 26.4 & 35.0 & 8.6 & 14.9 & 19.1 & 17.5 & \multirow{4}{*}{33.6} \\
 & 2 & 58.8 & 31.5 & 43.8 & 22.4 & 30.6 & 34.7 & 30.7 & \\
 & 3 & 78.8 & 48.6 & 58.3 & 29.6 & 39.0 & 47.0 & 39.5 & \\
\cmidrule(lr){2-9}
 & $\mathrm{Avg}(e)$ & 53.1 & 38.5 & 48.3 & 25.2 & 33.3 & 38.2 & & \\
\midrule
\multirow{4}{*}{LogicE}
 & 1 & 18.3 & 29.2 & \underline{39.6} & 12.1 & \underline{19.0} & 20.4 & \underline{21.1} & \multirow{4}{*}{36.9} \\
 & 2 & \underline{63.5} & 34.4 & \underline{47.3} & 26.4 & 34.0 & 37.6 & 34.2 & \\
 & 3 & 79.6 & \underline{51.2} & 59.3 & 33.1 & 42.2 & 50.1 & 42.6 & \\
\cmidrule(lr){2-9}
 & $\mathrm{Avg}(e)$ & 56.3 & 41.3 & \underline{50.9} & 28.8 & 36.7 & 41.0 & & \\
\midrule
\multirow{4}{*}{ConE}
 & 1 & 16.7 & 26.9 & 36.6 & 11.1 & 16.9 & \underline{22.3} & 19.6 & \multirow{4}{*}{36.6} \\
 & 2 & 60.5 & 33.6 & 46.6 & 25.3 & 33.1 & 40.1 & 33.6 & \\
 & 3 & 79.9 & 50.6 & 59.2 & 33.2 & 42.2 & \underline{52.6} & 42.8 & \\
\cmidrule(lr){2-9}
 & $\mathrm{Avg}(e)$ & 54.9 & 40.3 & 50.0 & 28.4 & 36.2 & \underline{43.4} & & \\
\midrule
\multirow{4}{*}{CQD-CO}
 & 1 & \underline{22.3} & \underline{30.6} & 37.3 & 13.3 & 17.9 & 20.7 & 20.9 & \multirow{4}{*}{\underline{38.2}} \\
 & 2 & 59.8 & 34.0 & 45.2 & \underline{28.8} & \underline{35.4} & 38.9 & \underline{35.3} & \\
 & 3 & 62.7 & 48.8 & \underline{59.9} & \underline{36.4} & \underline{44.1} & \underline{52.6} & \underline{44.3} & \\
\cmidrule(lr){2-9}
 & $\mathrm{Avg}(e)$ & 50.1 & 40.2 & 49.9 & \underline{31.6} & \underline{38.1} & 42.7 & & \\
\midrule
\multirow{4}{*}{LMPNN}
 & 1 & 20.7 & 29.8 & 33.3 & \underline{13.4} & 16.5 & 21.8 & 19.8 & \multirow{4}{*}{35.1} \\
 & 2 & \underline{63.5} & \underline{35.4} & 43.3 & 27.0 & 30.2 & 37.6 & 32.3 & \\
 & 3 & \underline{80.8} & 50.7 & 56.0 & 33.6 & 39.2 & 47.6 & 40.7 & \\
\cmidrule(lr){2-9}
 & $\mathrm{Avg}(e)$ & \underline{57.4} & \underline{41.5} & 46.7 & 29.4 & 33.6 & 40.0 & & \\
\midrule
\multirow{4}{*}{FIT}
 & 1 & -- & -- & -- & -- & -- & -- & -- & \multirow{4}{*}{--} \\
 & 2 & -- & -- & -- & -- & -- & -- & -- & \\
 & 3 & -- & -- & -- & -- & -- & -- & -- & \\
\cmidrule(lr){2-9}
 & $\mathrm{Avg}(e)$ & -- & -- & -- & -- & -- & -- & & \\
\midrule
\multirow{4}{*}{UltraQuery$^\ddagger$}
 & 1 & 12.6 & 21.9 & 31.6 & 9.7 & 17.0 & 20.0 & 17.9 & \multirow{4}{*}{35.6} \\
 & 2 & 57.9 & 30.8 & 43.0 & 24.0 & 32.9 & \underline{40.3} & 32.6 & \\
 & 3 & 78.8 & 47.3 & 58.2 & 32.5 & 41.4 & 52.1 & 41.9 & \\
\cmidrule(lr){2-9}
 & $\mathrm{Avg}(e)$ & 52.4 & 36.8 & 47.2 & 27.4 & 35.7 & 42.8 & & \\
\midrule

\multirow{4}{*}{\ours}
 & 1 & \textbf{24.3} & \textbf{36.7} & \textbf{42.9} & \textbf{19.1} & \textbf{24.8} & \textbf{27.1} & \textbf{27.1} & \multirow{4}{*}{\textbf{44.9}} \\
 & 2 & \textbf{67.5} & \textbf{42.0} & \textbf{51.4} & \textbf{35.3} & \textbf{42.1} & \textbf{47.4} & \textbf{42.3} & \\
 & 3 & \textbf{83.3} & \textbf{56.9} & \textbf{64.6} & \textbf{42.5} & \textbf{50.5} & \textbf{60.7} & \textbf{50.9} & \\
\cmidrule(lr){2-9}
 & $\mathrm{Avg}(e)$ & \textbf{60.8} & \textbf{47.9} & \textbf{55.4} & \textbf{37.8} & \textbf{44.7} & \textbf{50.7} & & \\
\bottomrule
\end{tabular}%
}
\end{table*}
\begin{table*}[t]
\centering
\small
\setlength{\tabcolsep}{4pt}
\caption{Joint Hits@10(\%) for EFO$_\text{k}$-CQA queries with two free variables~\citep{efok}. For NELL, the number of constants is fixed at two, while for FB15k-237, results are averaged across different numbers of constants. The notation follows Table~\ref{tab:fb15k-237-efok-1}. $^\ddagger$ indicates that the path decomposition is applied.}
\label{tab:fb15k-237-efok-2}
\label{tab:nell_two_free_vars}
\begin{tabular}{lccccccccc}
\toprule
\multirow{2}{*}{Model}
& \multicolumn{2}{c}{$e=0$} & \multicolumn{3}{c}{$e=1$} & \multicolumn{3}{c}{$e=2$} & \multirow{2}{*}{$\mathrm{Avg}$} \\
\cmidrule(lr){2-3} \cmidrule(lr){4-6} \cmidrule(lr){7-9}
 & SDAG & Multi & SDAG & Multi & Cyclic & SDAG & Multi & Cyclic & \\

\midrule
\multicolumn{10}{l}{\textit{FB15k-237-EFO$_\text{k}$-CQA}} \\
BetaE      & 5.9 & 5.7 & 5.1 & 4.9 & 12.3 & 2.2 & 2.1 & 6.6 & 4.6 \\
LogicE     & 6.4 & 6.3 & 5.7 & 5.4 & 13.6 & 2.6 & 2.3 & 7.0 & 5.0 \\
ConE       & 6.7 & 7.2 & 6.0 & 5.8 & 14.2 & 2.7 & 2.4 & 7.6 & 5.4 \\
CQD-CO        & 6.4 & 6.9 & 6.3 & 6.4 & 13.9 & 3.0 & 2.7 & 7.6 & 5.6 \\
LMPNN      & 6.8 & 7.5 & 5.9 & 5.6 & 13.1 & 2.6 & 2.3 & 6.4 & 5.0 \\
FIT        & 6.7 & 7.0 & 7.1 & 7.2 & 11.7 & 3.2 & 3.4 & 7.1 & 5.9 \\
NS3(M)     & 6.9 & 7.6 & 7.4 & 7.7 & 14.6 & 3.3 & 3.3 & 9.0 & 6.6 \\
NS3(J)     & -- & -- & -- & -- & -- & -- & -- & -- & -- \\
UltraQuery$^\ddagger$ & \underline{15.7} & \underline{16.9} & \underline{14.9} & \underline{16.2} & \underline{25.0} & \underline{4.9} & \underline{5.2} & \underline{15.6} & \underline{12.2} \\
\ours{} & \textbf{22.9} & \textbf{22.0} & \textbf{22.0} & \textbf{22.7} & \textbf{31.0} & \textbf{8.1} & \textbf{8.4} & \textbf{20.9} & \textbf{17.3} \\
\midrule
\multicolumn{10}{l}{\textit{NELL-EFO$_\text{k}$-CQA (c=2)}} \\
BetaE  & 19.2 & 31.8 & 21.2 & 26.5 & 21.7 & 13.8 & 17.5 & 18.5 & 18.8 \\
LogicE & 21.1 & 32.8 & 25.4 & 30.5 & 23.3 & 18.0 & 21.5 & 20.5 & 22.3 \\
ConE   & 17.0 & 30.9 & 19.3 & 25.0 & 24.9 & 12.9 & 17.2 & 20.3 & 18.8 \\
CQD-CO    & 23.0 & \underline{38.0} & \underline{29.7} & \underline{34.2} & \underline{26.4} & \underline{21.4} & \underline{25.4} & 24.0 & \underline{26.0} \\
LMPNN  & \underline{23.4} & 36.4 & 25.5 & 29.4 & 24.0 & 16.6 & 19.7 & 21.5 & 21.5 \\
FIT        & -- & -- & -- & -- & -- & -- & -- & -- & -- \\
NS3(M)     & -- & -- & -- & -- & -- & -- & -- & -- & -- \\
NS3(J)     & -- & -- & -- & -- & -- & -- & -- & -- & -- \\
UltraQuery$^\ddagger$        & 23.1 & \underline{38.0} & 22.9 & 34.0 & 25.5 & 16.3 & 23.5 & \underline{26.8} & 24.8 \\
\ours{}     & \textbf{40.8} & \textbf{53.7} & \textbf{40.6} & \textbf{48.4} & \textbf{37.3} & \textbf{31.2} & \textbf{38.6} & \textbf{39.3} & \textbf{39.4} \\
\bottomrule
\end{tabular}
\end{table*}

\subsection{Results on EFO$_3$-Small Benchmarks}
Table~\ref{tab:efo3-2} reports results on two EFO$_3$-Small
benchmarks~\citep{ns3}: FB15k-237-EFO$_3$ and NELL-EFO$_3$.
\ours{} remains competitive with NS3(J) on queries with two free
variables and achieves the highest average performance on queries with
three free variables for both KGs. These results suggest that \ours{} can effectively reason over queries with multiple free variables by accounting for dependencies among them.

\begin{table*}[t]
\centering
\small
\setlength{\tabcolsep}{3pt}
\renewcommand{\arraystretch}{1.0}
\caption{Hits@10(\%) results on EFO$_3$-Small~\citep{ns3}, grouped by dataset and the number $k$ of free variables.  $\mathrm{Avg}$ is the macro average across query types. $^\ddagger$ indicates that the path decomposition is applied.}
\label{tab:efo3-2}
\label{tab:efo3-3}
\begin{tabular}{@{}lcccccccc@{}}
\toprule
Model & fpn & fp & fpm & fd & fdm & fcn & fc & $\mathrm{Avg}.$ \\
\midrule
\multicolumn{9}{@{}l}{\textit{FB15k-237-EFO$_3$, $k=2$}} \\
\addlinespace[2pt]
BetaE & 4.1 & 9.0 & 6.7 & 3.7 & 2.2 & 17.4 & 3.9 & 6.7 \\
LogicE & 3.3 & 9.5 & 7.0 & 5.8 & 2.8 & 18.0 & 3.7 & 7.2 \\
ConE & 4.4 & 9.3 & 7.6 & 5.3 & 2.8 & 17.7 & 9.2 & 8.0 \\
LMPNN & 2.6 & 9.7 & 8.1 & 4.0 & 1.9 & 15.3 & 6.9 & 6.9 \\
CQD-CO & 1.8 & 9.5 & 9.2 & 4.1 & 2.2 & 16.1 & 4.0 & 6.7 \\
FIT & 3.3 & 9.7 & 7.7 & 5.7 & 3.2 & 14.9 & 10.1 & 7.8 \\
NS3 (M) & 4.5 & 14.4 & 14.1 & 6.0 & 3.9 & 13.7 & 6.0 & 8.9 \\
NS3 (J) & \textbf{11.4} & \textbf{28.5} & \textbf{28.3} & \textbf{16.2} & \textbf{10.0} & \textbf{36.5} & 19.2 & \textbf{21.4} \\
UltraQuery$^\ddagger$ & 2.8 & 21.6 & 15.5 & 9.5 & 4.9 & 16.6 & \underline{31.3} & 14.6 \\
\ours{} & \underline{9.9} & \textbf{28.5} & \underline{20.0} & \underline{14.8} & \underline{8.8} & \underline{20.5} & \textbf{39.2} & \underline{20.3} \\
\midrule
\multicolumn{9}{@{}l}{\textit{FB15k-237-EFO$_3$, $k=3$}} \\
\addlinespace[2pt]
BetaE & 1.9 & 4.0 & 4.4 & 2.4 & 2.3 & 1.6 & 0.3 & 2.4 \\
LogicE & 1.9 & 5.2 & 5.5 & 2.6 & 2.3 & 1.2 & 0.5 & 2.7 \\
ConE & 2.6 & 5.4 & 5.4 & 2.7 & 2.7 & 0.5 & 0.3 & 2.8 \\
LMPNN & 1.7 & 6.0 & 7.3 & 2.2 & 2.5 & 7.3 & 1.9 & 4.1 \\
CQD-CO & 0.7 & 8.3 & 8.6 & 2.2 & 2.3 & 9.9 & 0.0 & 4.6 \\
FIT & 2.9 & 8.5 & 6.7 & 3.1 & 4.2 & 5.9 & 3.5 & 5.0 \\
NS3 (M) & \underline{5.2} & 14.9 & 17.9 & 3.7 & 5.2 & 7.3 & 3.1 & 8.2 \\
NS3 (J) & \textbf{8.4} & \underline{19.4} & \textbf{26.2} & \underline{8.0} & \underline{8.4} & \textbf{17.0} & 8.9 & \underline{13.8} \\
UltraQuery$^\ddagger$ & 1.6 & 17.9 & 18.3 & 5.5 & 6.0 & 7.8 & \underline{15.2} & 10.3 \\
\ours{} & 5.0 & \textbf{25.8} & \underline{22.8} & \textbf{9.5} & \textbf{8.9} & \underline{10.4} & \textbf{20.6} & \textbf{14.7} \\
\midrule
\multicolumn{9}{@{}l}{\textit{NELL-EFO$_3$, $k=2$}} \\
\addlinespace[2pt]
BetaE & 6.6 & 10.0 & 22.2 & 11.8 & 9.8 & 0.6 & 30.6 & 13.1 \\
LogicE & 6.8 & 10.0 & 21.5 & 16.8 & 11.2 & 0.7 & 31.9 & 14.1 \\
ConE & 6.8 & 9.4 & 21.5 & 12.6 & 11.1 & 12.0 & 32.4 & 15.1 \\
LMPNN & 4.4 & 10.7 & 17.6 & 12.1 & 8.9 & 14.6 & 33.3 & 14.5 \\
CQD-CO & 4.2 & 9.0 & 26.4 & 11.5 & 8.7 & 8.7 & 21.8 & 12.9 \\
FIT & 8.8 & 11.9 & 24.0 & 17.1 & 11.6 & 12.9 & 29.1 & 16.6 \\
NS3 (M) & 9.5 & 13.8 & 30.5 & 16.9 & 13.5 & 8.5 & 24.4 & 16.7 \\
NS3 (J) & \textbf{15.8} & \textbf{32.8} & \textbf{53.9} & \textbf{26.9} & \textbf{21.9} & \underline{24.2} & \underline{50.2} & \textbf{32.2} \\
UltraQuery$^\ddagger$ & 3.6 & 24.0 & 43.4 & 6.8 & 12.5 & 21.7 & 38.6 & 21.5 \\
\ours{} & \textbf{15.8} & \underline{31.4} & \underline{51.1} & \underline{24.1} & \underline{21.0} & \textbf{27.4} & \textbf{52.7} & \underline{31.9} \\
\midrule
\multicolumn{9}{@{}l}{\textit{NELL-EFO$_3$, $k=3$}} \\
\addlinespace[2pt]
BetaE & 4.4 & 12.0 & 23.9 & 12.5 & 21.3 & 0.4 & 3.0 & 11.1 \\
LogicE & 5.1 & 13.3 & 25.3 & 17.5 & 28.1 & 1.7 & 2.8 & 13.4 \\
ConE & 4.8 & 11.6 & 23.2 & 12.1 & 20.9 & 7.7 & 2.6 & 11.8 \\
LMPNN & 4.6 & 13.9 & 22.1 & 12.3 & 19.6 & 5.7 & 12.2 & 12.9 \\
CQD-CO & 0.1 & 16.3 & 27.9 & 14.1 & 24.3 & 0.0 & 12.4 & 13.6 \\
FIT & 5.7 & 16.4 & 27.2 & 18.6 & 31.2 & 7.7 & 9.5 & 16.5 \\
NS3 (M) & \underline{8.9} & 20.1 & 34.4 & 19.5 & 30.9 & 4.8 & 8.4 & 18.1 \\
NS3 (J) & \textbf{14.7} & \underline{25.3} & \underline{41.0} & \underline{21.4} & \underline{31.6} & \underline{11.7} & \underline{21.0} & \underline{23.8} \\
UltraQuery$^\ddagger$ & 2.7 & 19.5 & 36.0 & 9.2 & 16.7 & 8.9 & 16.3 & 15.6 \\
\ours{} & 8.8 & \textbf{32.0} & \textbf{49.4} & \textbf{24.3} & \textbf{36.7} & \textbf{13.2} & \textbf{25.8} & \textbf{27.2} \\
\bottomrule
\end{tabular}
\end{table*}
\clearpage

\section{Detailed Results on Query Answer Classification}
\label{app:qac}
We report detailed results on four QAC benchmarks~\citep{anycq},
FB15k-237-QAC-Small, FB15k-237-QAC-Large, NELL-QAC-Small, and
NELL-QAC-Large (\S~\ref{subsec:qac}). The \textit{Small} benchmarks
comprise 2p, 3p, pi, ip, inp, and pin queries, while the \textit{Large}
benchmarks comprise 3-hub, 4-hub, and 5-hub queries. The baselines
include SQL~\citep{anycq}, QTO~\citep{qto}, FIT~\citep{fit},
GNN-QE~\citep{gnnqe}, UltraQuery~\citep{ultraquery}, and
AnyCQ~\citep{anycq}.

Because \ours{} assigns a score to each candidate entity, we select a
decision threshold on the validation set and apply the same threshold to
the test set. For the Large queries, we evaluate UltraQuery using the
path-decomposition procedure described in Appendix~\ref{app:extend}. We then
select its decision threshold on the validation set and apply the same
threshold at test time. As shown in Table~\ref{tab:qac}, although \ours{} is not trained
specifically for the QAC task, it achieves the best F1-score on most
query types. The gains are particularly pronounced on the Large queries,
where \ours{} consistently outperforms the baselines across the 3-hub,
4-hub, and 5-hub structures.

\begin{table}[t]
\centering
\caption{Average F1-scores of baseline methods on two QAC benchmarks~\citep{anycq}: FB15k-237-QAC and NELL-QAC. $^\ddagger$ indicates that the path decomposition is applied.}
\label{tab:qac}
\resizebox{\textwidth}{!}{%
\begin{tabular}{llccccccccc}
\toprule
 & & \multicolumn{6}{c}{\textbf{Small}} & \multicolumn{3}{c}{\textbf{Large}} \\
\cmidrule(lr){3-8} \cmidrule(lr){9-11}
&  & \textbf{2p} & \textbf{3p} & \textbf{pi} & \textbf{ip} & \textbf{inp} & \textbf{pin} & \textbf{3-hub} & \textbf{4-hub} & \textbf{5-hub} \\
\midrule
\multirow{7}{*}{\textbf{FB15k-237-QAC}}
 & SQL             & 66.0 & 61.7 & 70.0 & 67.0 & 78.1 & 74.8 & 37.0 & 32.2 & 35.3 \\
 & QTO             & 67.1 & 64.4 & 70.8 & 67.7 & 78.5 & 75.9 & --   & --   & --   \\
 & FIT             & 68.0 & 65.1 & 71.4 & 67.8 & \underline{78.6} & 76.7 & --   & --   & --   \\
 & GNN-QE          & \underline{77.1} & \underline{73.5} & 80.1 & \underline{81.2} & \textbf{79.0} & 77.0 & -- & -- & -- \\
 & UltraQuery & 75.2 & 68.9 & 79.8 & 76.8 & 75.9 & \underline{78.6} & \underline{63.6}$^\ddagger$ & \underline{63.2}$^\ddagger$ & \underline{62.0}$^\ddagger$ \\
 & AnyCQ  & 75.8 & 71.3 & \underline{82.1} & 78.8 & 76.7 & 75.7 & 52.4 & 49.9 & 51.9 \\
 & \ours   & \textbf{77.3} & \textbf{74.1} & \textbf{83.8} & \textbf{82.7} & 78.4 & \textbf{78.7} & \textbf{73.6} & \textbf{73.9} & \textbf{76.1} \\
\midrule
\multirow{7}{*}{\textbf{NELL-QAC}}
 & SQL             & 60.9 & 58.8 & 63.3 & 59.6 & \textbf{76.7} & 74.9 & 33.9 & 31.4 & 27.0 \\
 & QTO             & 63.9 & 64.1 & 68.2 & 61.7 & 74.5 & 75.3 & --   & --   & --   \\
 & FIT             & 63.9 & 64.6 & 68.4 & 61.7 & 73.6 & \underline{75.7} & --   & --   & --   \\
 & GNN-QE          & 70.4 & 69.7 & 71.2 & 72.1 & 72.2 & 74.9 & --   & --   & --   \\
 & UltraQuery & 66.3 & 65.6 & 73.2 & 71.1 & 73.2 & 73.4 & \underline{57.7}$^\ddagger$ & \underline{56.6}$^\ddagger$ & 53.5$^\ddagger$ \\
 & AnyCQ  & \textbf{76.2} & \textbf{72.3} & \underline{79.0} & \underline{75.4} & \textbf{76.7} & 75.3 & 57.2 & 52.6 & \underline{58.2} \\
 & \ours   & \underline{73.9} & \underline{70.6} & \textbf{79.7} & \textbf{78.2} & \underline{76.3} & \textbf{75.8} & \textbf{63.6} & \textbf{62.8} & \textbf{66.7} \\
\bottomrule
\end{tabular}%
}
\end{table}

\end{document}

%% file: math_commands.tex
\usepackage{amsmath,amsfonts,bm}

\def\eqref#1{equation~\ref{#1}}

\def\1{\bm{1}}

\DeclareMathAlphabet{\mathsfit}{\encodingdefault}{\sfdefault}{m}{sl}
\SetMathAlphabet{\mathsfit}{bold}{\encodingdefault}{\sfdefault}{bx}{n}



%% file: iclr2027_conference.bib
@inproceedings{attn,
  title = {Attention is All you Need},
  author = {Vaswani, Ashish and Shazeer, Noam and Parmar, Niki and Uszkoreit, Jakob and Jones, Llion and Gomez, Aidan N and Kaiser, {\L}ukasz and Polosukhin, Illia},
  booktitle = {Proceedings of the 31st Conference on Neural Information Processing Systems},
  year = {2017},
  pages={5998--6008}
}

@inproceedings{betae,
 author = {Ren, Hongyu and Leskovec, Jure},
 booktitle = {Proceedings of the 34th Conference on Neural Information Processing Systems},
 pages = {19716--19726},
 title = {Beta Embeddings for Multi-Hop Logical Reasoning in Knowledge Graphs},
 year = {2020},
}

@inproceedings{cqd,
title={Complex Query Answering with Neural Link Predictors},
author={Erik Arakelyan and Daniel Daza and Pasquale Minervini and Michael Cochez},
booktitle={Proceedings of the 9th International Conference on Learning Representations},
year={2021},
pages={}
}

@inproceedings{cone,
 author = {Zhang, Zhanqiu and Wang, Jie and Chen, Jiajun and Ji, Shuiwang and Wu, Feng},
 booktitle = {Proceedings of the 35th Conference on Neural Information Processing Systems},
 pages = {19172--19183},
 title = {Con{E}: Cone Embeddings for Multi-Hop Reasoning over Knowledge Graphs},
 year = {2021}
}

@InProceedings{gnnqe,
  title = 	 {Neural-Symbolic Models for Logical Queries on Knowledge Graphs},
  author =       {Zhu, Zhaocheng and Galkin, Mikhail and Zhang, Zuobai and Tang, Jian},
  booktitle = 	 {Proceedings of the 39th International Conference on Machine Learning},
  pages = 	 {27454--27478},
  year = 	 {2022},
}

@InProceedings{qto,
  title = 	 {Answering Complex Logical Queries on Knowledge Graphs via Query Computation Tree Optimization},
  author =       {Bai, Yushi and Lv, Xin and Li, Juanzi and Hou, Lei},
  booktitle = 	 {Proceedings of the 40th International Conference on Machine Learning},
  pages = 	 {1472--1491},
  year = 	 {2023},
}

@inproceedings{clmpt,
author = {Zhang, Chongzhi and Peng, Zhiping and Zheng, Junhao and Ma, Qianli},
title = {Conditional Logical Message Passing Transformer for Complex Query Answering},
year = {2024},
booktitle = {Proceedings of the 30th ACM SIGKDD Conference on Knowledge Discovery and Data Mining},
pages = {4119--4130},
}

@inproceedings{
fit,
title={Rethinking Complex Queries on Knowledge Graphs with Neural Link Predictors},
author={Hang Yin and Zihao Wang and Yangqiu Song},
booktitle={Proceedings of the 12th International Conference on Learning Representations},
year={2024},
pages={},
}

@inproceedings{ultraquery,
 author = {Galkin, Mikhail and Zhou, Jincheng and Ribeiro, Bruno and Tang, Jian and Zhu, Zhaocheng},
 booktitle = {Proceedings of the 38th Conference on Neural Information Processing Systems},
 pages = {54137--54160},
 title = {A Foundation Model for Zero-shot Logical Query Reasoning},
 year = {2024}
}

@ARTICLE{saqe,
  author={Cao, Zongsheng and Xu, Qianqian and Yang, Zhiyong and He, Yuan and Cao, Xiaochun and Huang, Qingming},
  journal={IEEE Transactions on Knowledge and Data Engineering}, 
  title={{SAQE}: Complex Logical Query Answering via Semantic-Aware Representation Learning}, 
  year={2025},
  volume={37},
  number={11},
  pages={6651--6665},
  }

@inproceedings{gqe,
 author = {Hamilton, Will and Bajaj, Payal and Zitnik, Marinka and Jurafsky, Dan and Leskovec, Jure},
 booktitle = {Proceedings of the 32nd Conference on Neural Information Processing Systems},
 pages = {2026--2037},
 title = {Embedding Logical Queries on Knowledge Graphs},
 year = {2018}
}

@inproceedings{q2b,
title={Query2box: Reasoning over Knowledge Graphs in Vector Space Using Box Embeddings},
author={Hongyu Ren and Weihua Hu and Jure Leskovec},
booktitle={Proceedings of the 8th International Conference on Learning Representations},
year={2020},
pages={},
}

@inproceedings{lmpnn,
title={Logical Message Passing Networks with One-hop Inference on Atomic Formulas},
author={Zihao Wang and Yangqiu Song and Ginny Wong and Simon See},
booktitle={Proceedings of the 11th International Conference on Learning Representations},
year={2023},
pages={},
}

@inproceedings{npqe,
 author = {Galkin, Michael and Zhu, Zhaocheng and Ren, Hongyu and Tang, Jian},
 booktitle = {Proceedings of the 36th Conference on Neural Information Processing Systems},
 pages = {15230--15243},
 title = {Inductive Logical Query Answering in Knowledge Graphs},
 year = {2022}
}

@inproceedings{hype,
author = {Choudhary, Nurendra and Rao, Nikhil and Katariya, Sumeet and Subbian, Karthik and Reddy, Chandan K.},
title = {Self-Supervised Hyperboloid Representations from Logical Queries over Knowledge Graphs},
year = {2021},
booktitle = {Proceedings of the Web Conference 2021},
pages = {1373--1384},
}

@inproceedings{gammae,
    title = "{G}amma{E}: Gamma Embeddings for Logical Queries on Knowledge Graphs",
    author = "Yang, Dong  and
      Qing, Peijun  and
      Li, Yang  and
      Lu, Haonan  and
      Lin, Xiaodong",
    booktitle = "Proceedings of the 2022 Conference on Empirical Methods in Natural Language Processing",
    year = "2022",
    pages = "745--760",
}

@inproceedings{fuzzqe,
author = {Xuelu Chen and Ziniu Hu and Yizhou Sun},
title = {Fuzzy Logic Based Logical Query Answering on Knowledge Graphs},
year = {2022},
booktitle = {Proceedings of the 36th AAAI Conference on Artificial Intelligence},
pages = {3939--3948},
}

@inproceedings{
ultra,
title={Towards Foundation Models for Knowledge Graph Reasoning},
author={Mikhail Galkin and Xinyu Yuan and Hesham Mostafa and Jian Tang and Zhaocheng Zhu},
booktitle={Proceedings of the 12th International Conference on Learning Representations},
year={2024},
pages={},
}

@inproceedings{ns3,
author = {Fei, Weizhi and Yin, Hang and Wang, Zihao and Zhao, Shukai and Zhang, Wei and Song, Yangqiu},
title = {Neural Scalable Symbolic Search Framework for Complex Logical Queries with Multiple Free Variables},
year = {2026},
booktitle = {Proceedings of the 32nd ACM SIGKDD Conference on Knowledge Discovery and Data Mining V.2},
pages = {1096--1107},
}

@inproceedings{
  anycq,
  title={One Model, Any Conjunctive Query: Graph Neural Networks for Answering  Queries over Incomplete Knowledge Graphs},
  author={Krzysztof Olejniczak and Xingyue Huang and Mikhail Galkin and Ismail Ilkan Ceylan},
  booktitle={Proceedings of the 4th Learning on Graphs Conference},
  year={2025},
  pages={},
}

@inproceedings{efok,
author = {Yin, Hang and Wang, Zihao and Fei, Weizhi and Song, Yangqiu},
title = {{EFOk-CQA}: Towards Knowledge Graph Complex Query Answering beyond Set Operation},
year = {2025},
booktitle = {Proceedings of the 31st ACM SIGKDD Conference on Knowledge Discovery and Data Mining V.2},
pages = {5876–5887},
}

@inproceedings{dage,
author = {He, Yunjie and Xiong, Bo and Hern{\'a}ndez, Daniel and Zhu, Yuqicheng and Kharlamov, Evgeny and Staab, Steffen},
title = {{DAGE}: {DAG} Query Answering via Relational Combinator with Logical Constraints},
year = {2025},
booktitle = {Proceedings of the ACM on Web Conference 2025},
pages = {2514–2529},

}

@inproceedings{biqe,
  title     = {Answering Complex Queries in Knowledge Graphs with Bidirectional Sequence Encoders},
  author    = {Kotnis, Bhushan and Lawrence, Carolin and Niepert, Mathias},
  booktitle = {Proceedings of the 35th AAAI Conference on Artificial Intelligence},
  pages     = {4968--4977},
  year      = {2021},
}

@InProceedings{realcomplex,
  title = 	 {Is Complex Query Answering Really Complex?},
  author =       {Gregucci, Cosimo and Xiong, Bo and Hern\'{a}ndez, Daniel and Loconte, Lorenzo and Minervini, Pasquale and Staab, Steffen and Vergari, Antonio},
  booktitle = 	 {Proceedings of the 42nd International Conference on Machine Learning},
  pages = 	 {20399--20428},
  year = 	 {2025},
}

@InProceedings{preln,
  title = 	 {On Layer Normalization in the Transformer Architecture},
  author =       {Xiong, Ruibin and Yang, Yunchang and He, Di and Zheng, Kai and Zheng, Shuxin and Xing, Chen and Zhang, Huishuai and Lan, Yanyan and Wang, Liwei and Liu, Tieyan},
  booktitle = 	 {Proceedings of the 37th International Conference on Machine Learning},
  pages = 	 {10524--10533},
  year = 	 {2020},
}

@misc{gelu,
title={Gaussian Error Linear Units {(GELUs)}}, 
author={Dan Hendrycks and Kevin Gimpel},
year={2016},
url={https://arxiv.org/abs/1606.08415}, 
}

@inproceedings{
adamw,
title={Decoupled Weight Decay Regularization},
author={Ilya Loshchilov and Frank Hutter},
booktitle={Proceedings of the 7th International Conference on Learning Representations},
year={2019},
pages={},
}

@inproceedings{cosine,
  author={Ilya Loshchilov and Frank Hutter},
  title={{SGDR}: Stochastic Gradient Descent with Warm Restarts},
  year={2017},
  booktitle={Proceedings of the 5th International Conference on Learning Representations},
  pages={},
}

@inproceedings{fb15k-237,
    title = "Observed versus latent features for knowledge base and text inference",
    author = "Toutanova, Kristina  and
      Chen, Danqi",
    booktitle = "Proceedings of the 3rd Workshop on Continuous Vector Space Models and their Compositionality",
    year = "2015",
    pages = "57--66"
}

@inproceedings{codex-m,
    title = "{C}o{DE}x: A {C}omprehensive {K}nowledge {G}raph {C}ompletion {B}enchmark",
    author = "Safavi, Tara  and
      Koutra, Danai",
    booktitle = "Proceedings of the 2020 Conference on Empirical Methods in Natural Language Processing",
    year = "2020",
    pages = "8328--8350",
}

@inproceedings{nell,
    title = "{D}eep{P}ath: A Reinforcement Learning Method for Knowledge Graph Reasoning",
    author = "Xiong, Wenhan  and
      Hoang, Thien  and
      Wang, William Yang",
    booktitle = "Proceedings of the 2017 Conference on Empirical Methods in Natural Language Processing",
    year = "2017",
    pages = "564--573",
}

@inproceedings{wn18rr,
  title     = {Convolutional {2D} Knowledge Graph Embeddings},
  author    = {Dettmers, Tim and Minervini, Pasquale and Stenetorp, Pontus and Riedel, Sebastian},
  booktitle = {Proceedings of the 32nd AAAI Conference on Artificial Intelligence},
  pages     = {1811--1818},
  year      = {2018},
}

@article{logice,
      title={Logic Embeddings for Complex Query Answering}, 
      author={Francois Luus and Prithviraj Sen and Pavan Kapanipathi and Ryan Riegel and Ndivhuwo Makondo and Thabang Lebese and Alexander Gray},
      journal={arXiv preprint arXiv:2103.00418},
      year={2021}
}

@InProceedings{unravl,
  title = 	 {Un{R}av{L}: A Neuro-Symbolic Framework for Answering Graph Pattern Queries in Knowledge Graphs},
  author =       {Cucumides, Tamara and Daza, Daniel and Barcelo, Pablo and Cochez, Michael and Geerts, Floris and Reutter, Juan L and Orth, Miguel Romero},
  booktitle = 	 {Proceedings of the Third Learning on Graphs Conference},
  year = 	 {2025},
    pages={},
}

@inproceedings{mpqe,
    title={Message Passing Query Embedding},
    booktitle = {{ICML Workshop - Graph Representation Learning and Beyond}},
    author={Daza, Daniel and Cochez, Michael},
    year = {2020},
    pages = {},
}
